\documentclass{article}

\usepackage{microtype}
\usepackage{graphicx}
\usepackage{booktabs}
\usepackage{tikz}
\usetikzlibrary{decorations.pathreplacing}
\usepackage{hyperref}

\usepackage[preprint]{icml2027}

\usepackage{amsmath}
\usepackage{amssymb}
\usepackage{mathtools}
\usepackage{amsthm}
\usepackage[capitalize,noabbrev]{cleveref}
\crefname{claim}{Claim}{Claims}

\theoremstyle{plain}
\newtheorem{theorem}{Theorem}[section]
\newtheorem{proposition}[theorem]{Proposition}
\newtheorem{lemma}[theorem]{Lemma}
\newtheorem{corollary}[theorem]{Corollary}
\newtheorem{claim}[theorem]{Claim}
\theoremstyle{definition}
\newtheorem{definition}[theorem]{Definition}

\theoremstyle{remark}

\newcommand{\E}{\mathbb{E}}
\newcommand{\PP}{\mathbb{P}}
\newcommand{\ind}{\mathbb{I}}
\newcommand{\Fcal}{\mathcal{F}}
\newcommand{\Pcal}{\mathcal{P}}
\newcommand{\Gcal}{\mathcal{G}}
\newcommand{\Ccal}{\mathcal{C}}
\newcommand{\Dcal}{\mathcal{D}}
\newcommand{\Mcal}{\mathcal{M}}
\newcommand{\Zcal}{\mathcal{Z}}
\newcommand{\Ucal}{\mathcal{U}}
\newcommand{\Ical}{\mathcal{I}}

\newcommand{\Pst}{P^\star}
\newcommand{\fst}{f^\star}
\newcommand{\pist}{\pi^\star}
\newcommand{\Phat}{\widehat{P}}
\newcommand{\fhat}{\widehat{f}}
\newcommand{\Qhat}{\widehat{Q}}
\newcommand{\Vhat}{\widehat{V}}
\newcommand{\Ptil}{\widetilde{P}}
\newcommand{\Dh}{D_H^2}
\newcommand{\TV}{\mathrm{TV}}
\newcommand{\Otil}{\widetilde{O}}
\newcommand{\Omtil}{\widetilde{\Omega}}
\newcommand{\traj}[2]{\mathbb{P}^{#1,#2}}
\newcommand{\LF}{\Lambda_{\Fcal}}
\newcommand{\LP}{\Lambda_{\Pcal}}
\newcommand{\bl}{b_{\ell}}
\newcommand{\bp}{b_{P}}
\newcommand{\blc}[1]{b^{#1}_{\ell,c}}
\newcommand{\bpc}[1]{b^{#1}_{P,c}}
\newcommand{\lhat}{\widehat{\ell}}
\newcommand{\Rbar}{\overline{R}}
\newcommand{\EP}{\mathcal{E}_{P}}
\newcommand{\El}{\mathcal{E}_{\ell}}
\newcommand{\abs}[1]{\lvert #1\rvert}
\newcommand{\norm}[1]{\lVert #1\rVert}
\newcommand{\brk}[1]{\left(#1\right)}
\newcommand{\brks}[1]{\left[#1\right]}
\newcommand{\ibrk}[1]{\big(#1\big)}
\newcommand{\brc}[1]{\left\{#1\right\}}
\DeclareMathOperator*{\argmin}{arg\,min}
\DeclareMathOperator*{\argmax}{arg\,max}

\DeclareMathOperator{\Ber}{Ber}
\DeclareMathOperator{\KL}{KL}

\icmltitlerunning{}

\begin{document}

\twocolumn[
  \icmltitle{Towards Minimax Optimal Regret Bounds for Stochastic Contextual MDPs}

  \icmlsetsymbol{equal}{*}

  \begin{icmlauthorlist}
    \icmlauthor{Orin Levy}{yyy,comp,equal}
    \icmlauthor{Aviv Rosenberg}{comp,equal}
    \icmlauthor{Alon Cohen}{comp,sch}
    \icmlauthor{Yishay Mansour}{yyy,comp}
  \end{icmlauthorlist}

  \icmlaffiliation{yyy}{School of Computer Science and AI, Tel Aviv University}
  \icmlaffiliation{comp}{Google Research}
  \icmlaffiliation{sch}{School of Electrical Engineering, Tel Aviv University}

  \icmlcorrespondingauthor{Orin Levy}{orinlevy96@gmail.com}
  \icmlcorrespondingauthor{Aviv Rosenberg}{avivros007@gmail.com}
  \icmlcorrespondingauthor{Alon Cohen}{alonco@tauex.tau.ac.il}
  \icmlcorrespondingauthor{Yishay Mansour}{mansour.yishay@gmail.com}

  \icmlkeywords{Reinforcement Learning, Adversarial MDPs, Policy Optimization, Bandit Feedback, Linear MDPs, ICML}

  \vskip 0.3in
]

\printAffiliationsAndNotice{}

\begin{abstract}
We study regret minimization in stochastic Contextual Markov Decision Processes (CMDPs), where the learner accesses finite realizable function classes $\Fcal$ and $\Pcal$ through offline regression oracles for the squared loss and the log loss.
In this setting, the best known regret bound that is tight in the numbers of states $\abs{S}$ and actions $\abs{A}$ scales as $H^4$ in the horizon $H$, while the best known lower bound assumes known dynamics and scales as $\sqrt{H}$.
We present OVI-CMDP, an optimistic value-iteration algorithm with counterfactual occupancy bonuses, and prove a regret bound of $\Otil\ibrk{H\sqrt{T\abs{S}\abs{A}\log\abs{\Pcal}} + \sqrt{TH\abs{S}\abs{A}\log\abs{\Fcal}}}$ over $T$ episodes.
Our analysis measures the error of the estimated dynamics by the squared Hellinger distance between trajectory distributions, and proves a trajectory-level confidence bound, which saves horizon factors and may be of independent interest.
The same tools improve the regret bound of the policy optimization algorithm OPO-CMDP \citep{levy2026near} from $H^4$ to $H^{3/2}$; only the values of its tuning parameters change.
We also prove a lower bound of $\Omtil\ibrk{H\sqrt{T\abs{S}\abs{A}\log\abs{\Pcal}} + \sqrt{T\abs{S}\abs{A}\log\abs{\Fcal}}}$ that accounts for the unknown dynamics; it matches our upper bound up to logarithmic factors in the dynamics term, and as a whole whenever $\abs{\Fcal}\le\abs{\Pcal}^{H}$.
\end{abstract}

\section{Introduction}
\label{sec:intro}

A Contextual Markov Decision Process (CMDP) \citep{hallak2015contextual} is a family of MDPs that is indexed by a context.
In every episode the learner is shown a context, and this context fixes the transition dynamics and the losses of the MDP that is played for the next $H$ steps.
We study the stochastic setting, where the contexts of the $T$ episodes are drawn i.i.d.\ from an unknown distribution.
The regret of the learner compares its cumulative loss with that of a policy that acts optimally for every context.

The context space is typically huge, and the learner must generalize across contexts so that its regret does not scale with the size of the context space.
A common way to make this possible is offline function approximation \citep{levy2022learning,levy2023optimism,levy2024eluder,qian2024offline,levy2026near}.
The learner is given finite classes $\Fcal$ and $\Pcal$ that contain the true loss function and the true dynamics, and it may use them only by calling offline regression oracles on the trajectories collected so far.
The resulting regret bounds depend on $\log\abs{\Fcal}$ and $\log\abs{\Pcal}$ and do not involve the context space.

The best known guarantee in this framework is due to OPO-CMDP \citep{levy2026near}, a policy optimization algorithm with regret $\Otil\ibrk{H^4\sqrt{T\abs{S}\abs{A}\log(\abs{\Fcal}\abs{\Pcal})}}$, where $\abs{S}$ and $\abs{A}$ are the numbers of states and actions, and $\Otil(\cdot)$, like $\widetilde{\Theta}(\cdot)$ and $\Omtil(\cdot)$ below, hides polylogarithmic factors.
This bound is tight in $\abs{S}$ and $\abs{A}$.
In the horizon $H$, however, it is a factor of $H^{7/2}$ above the lower bound $\Omega\ibrk{\sqrt{TH\abs{S}\abs{A}\log\abs{\Gcal}/\log\abs{A}}}$ of \citet{levy2023optimism}, which is stated for loss classes of the product form $\Fcal=\Gcal^{S}$ for a base class $\Gcal$.
Both bounds contribute to this gap.
On the upper bound side, the analysis of \citet{levy2026near} loses powers of $H$ each time it moves between the true dynamics and the estimated dynamics.
On the lower bound side, the construction of \citet{levy2023optimism} assumes that the dynamics are known and context independent, so it only captures the regret caused by the unknown losses.
For tabular MDPs it is known that unknown dynamics are strictly harder: in our layered notation, where $\abs{S}$ counts the states of all layers, the minimax regret is of order $H\sqrt{T\abs{S}\abs{A}}$ \citep{domingues2021episodic}.

We determine the horizon dependence of the regret caused by the unknown dynamics, and narrow the gap for the unknown losses.

\begin{table*}[t]
\caption{Regret bounds for stochastic CMDPs with offline oracles. The upper bounds hold with probability at least $1-\delta$. LOLIPOP is analyzed in a different model, in which all steps share one state space and the dynamics depend on the step, so its dependence on $H$ is not directly comparable with the other rows. It also uses a single class of size $\abs{\Fcal}\abs{\Pcal}$ for both the losses and the dynamics. In the lower bound of \citet{levy2023optimism}, the loss class is a product $\Fcal=\Gcal^{S}$ of a base class $\Gcal$ over the states. In \cref{thm:lb}, $\Omtil$ hides logarithmic factors, and the factor $\abs{A}+H$ holds for loss classes with $\log\abs{\Fcal}\gtrsim\log(T\abs{S})$; for smaller loss classes it is replaced by $\abs{A}$.}
\label{tab:comparison}
\centering
\small
\begin{tabular}{lll}
\toprule
\textbf{Upper bounds} & Assumption & Regret \\
\midrule
RM-UCDD \citep{levy2023optimism} & Minimum reachability $p_{\min}$ & $\Otil\ibrk{(H+p_{\min}^{-1})H\abs{S}^{3/2}\sqrt{T\abs{A}\log(\abs{\Fcal}\abs{\Pcal}/\delta)}}$ \\
E-UC$^3$RL \citep{levy2024eluder} & Eluder dimension $d$ & $\Otil\ibrk{H^{3}\sqrt{dT\abs{S}\abs{A}\log(\abs{\Fcal}\abs{\Pcal}/\delta)}}$ \\
LOLIPOP \citep{qian2024offline} & None & $\Otil\ibrk{H^{7/2}\abs{S}^{2}\abs{A}^{3/2}\sqrt{T\log(\abs{\Fcal}\abs{\Pcal}/\delta)}}$ \\
OPO-CMDP \citep{levy2026near} & None & $\Otil\ibrk{H^{4}\sqrt{T\abs{S}\abs{A}\log(\abs{\Fcal}\abs{\Pcal}/\delta)}}$ \\
OPO-CMDP, our analysis (\cref{thm:po}) & None & $\Otil\ibrk{H^{3/2}\sqrt{T\abs{S}\abs{A}\log\abs{\Pcal}} + \sqrt{TH\abs{S}\abs{A}\log\abs{\Fcal}}}$ \\
\textbf{OVI-CMDP} (\cref{thm:ovi}) & None & $\Otil\ibrk{H\sqrt{T\abs{S}\abs{A}\log\abs{\Pcal}} + \sqrt{TH\abs{S}\abs{A}\log\abs{\Fcal}}}$ \\
\midrule
\textbf{Lower bounds} & Setting & Regret \\
\midrule
\citet{levy2023optimism} & Known dynamics, $\Fcal=\Gcal^{S}$ & $\Omega\ibrk{\sqrt{TH\abs{S}\abs{A}\log\abs{\Gcal}/\log\abs{A}}}$ \\
\textbf{\cref{thm:lb}} & Unknown dynamics & $\Omtil\ibrk{H\sqrt{T\abs{S}\abs{A}\log\abs{\Pcal}} + \sqrt{T\abs{S}(\abs{A}+H)\log\abs{\Fcal}}}$ \\
\bottomrule
\end{tabular}
\end{table*}

\paragraph{Our results.}
We make four contributions.
\begin{itemize}
    \item \textbf{Upper bound.} We present OVI-CMDP (\cref{alg:ovi}), an optimistic value-iteration algorithm that uses offline oracles. We prove that its regret is $\Otil\ibrk{H\sqrt{T\abs{S}\abs{A}\log\abs{\Pcal}} + \sqrt{TH\abs{S}\abs{A}\log\abs{\Fcal}}}$ (\cref{thm:ovi}), an improvement of $H^3$ in the leading term over the best known bound.
    \item \textbf{Trajectory-level analysis.} The improvement comes from analyzing whole trajectories instead of single steps. Following the framework of \citet{foster2021statistical}, we measure the error of the estimated dynamics by the squared Hellinger distance between \emph{trajectory distributions}. The inequalities that we use for this distance are known (\cref{sec:tools}). Our technical contribution is to combine them with counterfactual bonuses and offline oracles. We observe that greedy planning makes both terms of the regret decomposition compare one fixed policy under the true and the estimated dynamics. For such comparisons we prove a trajectory confidence bound (\cref{lem:conf}), which also holds for trajectories that are stopped at a random time, and which pays for the estimation error once per trajectory and not once per step. It rests on a pointwise bound (\cref{eq:pointwise}): the error of the estimated dynamics at a state-action pair is inversely proportional to its counterfactual count, with a budget that does not depend on $H$.
    \item \textbf{Policy optimization.} The same analysis improves the regret bound of OPO-CMDP from $H^4$ to $H^{3/2}$ in the leading term (\cref{thm:po}). The algorithm is that of \citet{levy2026near}, and only the values of its tuning parameters change. We also explain why the remaining $\sqrt{H}$ is not removed by our technique.
    \item \textbf{Lower bound.} For given budgets $N_\Fcal$ and $N_\Pcal$ on the cardinalities of the classes, we construct classes with $\abs{\Fcal}\le N_\Fcal$ and $\abs{\Pcal}\le N_\Pcal$ on which every algorithm has regret $\Omega\ibrk{H\sqrt{T\abs{S}\abs{A}\log N_\Pcal/\log(\abs{S}\abs{A})} + \sqrt{T\abs{S}\abs{A}\log N_\Fcal/\log(\abs{S}\abs{A})}}$ (\cref{thm:lb}). The first term is caused by the unknown dynamics and the second by the unknown losses, and in every hard instance the two sources of regret add up. For large budgets, $N_\Fcal\ge\sqrt{8T\abs{S}}$, the loss term improves to $\Omega\ibrk{\sqrt{T\abs{S}(\abs{A}+H)\log N_\Fcal/\log(T\abs{S}\abs{A})}}$. Its dependence on $H$ comes from a new construction with deterministic losses and known dynamics, a contextual variant of apple tasting, which may be of independent interest. Our lower bound is stronger than that of \citet{levy2023optimism}. Their bound is proved for known dynamics, so it contains no term for learning the dynamics, and this is the term that grows linearly with $H$. On our family of instances, their bound for product classes holds in addition to the dynamics term (\cref{prop:product}).
\end{itemize}
Together, \cref{thm:ovi,thm:lb} show that the regret caused by the unknown dynamics is $\widetilde{\Theta}\ibrk{H\sqrt{T\abs{S}\abs{A}\log\abs{\Pcal}}}$, and that the regret bound of OVI-CMDP is tight up to logarithmic factors whenever $\abs{\Fcal}\le\abs{\Pcal}^{H}$ (\cref{cor:tight}).
In the remaining case, $\abs{\Fcal}>\abs{\Pcal}^{H}$, the loss terms of the two bounds differ, up to logarithmic factors, by a factor of at most $\sqrt{\min\{H,\abs{A}\}}$ for large budgets $N_\Fcal\ge\sqrt{8T\abs{S}}$, and of $\sqrt{H}$ otherwise.
\Cref{tab:comparison} compares our bounds with prior work.

\subsection{Related Work}

\paragraph{Stochastic CMDPs with offline oracles.}
The line of work closest to ours begins with \citet{levy2022learning}, who reduce learning in CMDPs to offline supervised learning and prove sample complexity bounds.
The first $\sqrt{T}$ regret bounds needed an extra assumption.
\citet{levy2023optimism} assume minimum reachability, which means that every policy visits every state with probability at least $p_{\min}$, and \citet{levy2024eluder} assume a finite Eluder dimension.
\citet{qian2024offline} need neither assumption.
Their algorithm explores the layers one by one, and its bound is far from tight in $\abs{S}$ and $\abs{A}$.
\citet{levy2026near} obtained a bound that is tight in $\abs{S}$ and $\abs{A}$ with a policy optimization algorithm, and left the dependence on the horizon open.
OVI-CMDP combines the optimistic planning of \citet{levy2023optimism} with the bonuses of \citet{levy2026near}, and both go back to the contextual bandit algorithm of \citet{xu2020upper}.

\paragraph{Online estimation oracles.}
A parallel line of work assumes \emph{online} estimation oracles, which must predict well on arbitrary sequences of contexts and policies, and therefore also handle adversarial contexts.
For finite state and action spaces, the contextual E2D algorithm of \citet[Section 8.3]{foster2021statistical} has regret $O\ibrk{\sqrt{H^3SAT\cdot\mathrm{Est}}}$, where the return of an episode lies in $[0,1]$, every step has $S$ states and $A$ actions, and $\mathrm{Est}$ is the cumulative estimation error of the oracle.
In our notation, for layers of equal size, this reads $H^2\sqrt{T\abs{S}\abs{A}\cdot\mathrm{Est}}$.
Their posterior-sampling bound on the decision-estimation coefficient of tabular MDPs (their Proposition 5.4) gives $H^{3/2}$ in place of $H^2$, without an efficient algorithm.
OMG-CMDP! \citep{levy2023efficient} uses online least squares and log-loss oracles, and for finite classes its regret is $\Otil\ibrk{H^{5/2}\sqrt{T\abs{S}\abs{A}(\log(\abs{\Fcal}\abs{\Pcal})+H)}}$.
For finite classes of models an online oracle with $\mathrm{Est}=O(\log(\abs{\Fcal}\abs{\Pcal}))$ exists, namely exponential weights, but it is not an offline oracle.
\citet{foster2024online} study when offline oracles can be converted into online ones.
The conversion is possible information-theoretically, without computational efficiency and with an additional factor of the logarithm of the class size in the estimation error (their Corollary 5.1).
Under a coverability condition the outputs of an offline oracle are themselves online estimates, with an estimation error that grows as $\sqrt{T}$ (their Corollary 5.2), and their Corollary 5.3 then gives regret of order $T^{3/4}$.
In comparison, our upper bound uses offline oracles, with one call to each per episode, is linear in $H$, and separates $\log\abs{\Pcal}$ from $\log\abs{\Fcal}$.
Our lower bound is information-theoretic, so the linear dependence on $H$ cannot be improved by online oracles.

\paragraph{Other models of contextual RL.}
\citet{hallak2015contextual} introduced CMDPs and studied the case of a few hidden contexts.
Later work assumes that the MDP depends on the context through a linear or a generalized linear model \citep{modi2018markov,modi2020no}, or gives sample complexity bounds for contextual decision processes with a low Bellman rank \citep{jiang2017contextual} or a low witness rank \citep{sun2019model}.

\paragraph{Hellinger distance in interactive decision making.}
\citet{foster2021statistical} measure the error of an estimated model by the squared Hellinger distance between the distributions of whole observations, which in reinforcement learning are trajectories.
They apply a multiplicative change of measure and a data processing inequality to trajectory distributions (their Lemmas A.11, A.9 and 5.2), and \citet{chen2022unified} state both with the constants that we use.
These are the tools of \cref{sec:tools}, written for values and occupancy measures.
The analyses of \citet{levy2024eluder,levy2026near} use instead a value change of measure in which the error is a sum of per-step squared Hellinger distances.
The subadditivity of the squared Hellinger distance over a sequence of conditional distributions was proved with a logarithmic factor by \citet{foster2021statistical} and with a universal constant by \citet{foster2024online}.
We use it to move from trajectory distributions back to the per-step quantities that the bonuses control.

\paragraph{Policy optimization.}
Optimistic policy optimization for tabular MDPs with unknown dynamics was introduced by \citet{shani2020optimistic} and extended to adversarial losses with bandit feedback by \citet{luo2021policy}.
The regret of these algorithms is suboptimal in the horizon.
To our knowledge, the only policy optimization algorithm with the minimax leading term for tabular MDPs is that of \citet{wu2022nearly}, which requires a dedicated reference-based update and a stability guarantee for its value estimates.
For contextual bandits, policy optimization with offline oracles was studied by \citet{levy2025optimal}.

\paragraph{Lower bounds.}
The lower bound of \citet{levy2023optimism} embeds an independent contextual bandit instance of \citet{agarwal2012contextual} in every state of an MDP with known dynamics.
For tabular MDPs, \citet{domingues2021episodic} construct hard instances in which the learner must find a single state-action pair whose transition is slightly biased towards a rewarding absorbing state.
Our construction for the dynamics term lifts this idea to the contextual setting.
For large loss classes, the loss term of our bound comes from a contextual variant of apple tasting \citep{helmbold2000apple}, in which a test reveals the loss of a chain of states.

\section{Problem Setting}
\label{sec:prelim}

\paragraph{Notation.}
We write $[n]=\{1,\ldots,n\}$, $\Delta_X$ for the set of probability distributions over a finite set $X$, and $\ind[\cdot]$ for the indicator of an event.
For two functions $u,v$ over a finite set, $\langle u,v\rangle$ is their inner product.
All logarithms are natural.
The notations $\Otil(\cdot)$, $\Omtil(\cdot)$ and $\widetilde{\Theta}(\cdot)$ hide polylogarithmic factors in $T$, $H$, $\abs{S}$, $\abs{A}$ and $1/\delta$, where $\delta$ is the confidence parameter of a bound, and $\lesssim$ hides numeric constants.

\subsection{Contextual MDPs and Regret}

\paragraph{Layered MDPs.}
We work with finite-horizon MDPs $(S,A,P,\ell,s_1,H)$.
The sets $S$ and $A$ of states and actions are finite, every episode starts at $s_1\in S$ and lasts $H$ steps, $P:S\times A\to\Delta_S$ gives the distribution of the next state, and $\ell:S\times A\to[0,1]$ gives the mean loss.
In step $h$ the learner is in a state $s_h$ and plays an action $a_h$.
It incurs a random loss in $[0,1]$ that is drawn independently with mean $\ell(s_h,a_h)$, and the next state is $s_{h+1}\sim P(\cdot\mid s_h,a_h)$.

We adopt the layered loop-free structure of \citet{levy2026near}.
The state space is partitioned into layers $S_1,\ldots,S_{H+1}$ with $S_1=\{s_1\}$ and $S_{H+1}=\{s_{H+1}\}$, a transition from $S_h$ always leads to $S_{h+1}$, and no loss is incurred at $s_{H+1}$.
A pair $(s,a)$ with $s\in S_h$ can therefore be visited only at step $h$.

\paragraph{Policies and trajectories.}
A policy $\pi:S\to\Delta_A$ plays action $a$ at state $s$ with probability $\pi(a\mid s)$.
If $\pi(\cdot\mid s)$ is a point mass for every $s$, the policy is deterministic, and $\pi(s)$ denotes the action that it plays at $s$.
A trajectory is a sequence $\tau=(s_1,a_1,\ldots,s_H,a_H,s_{H+1})$.
We denote by $\traj{\pi}{P}$ the distribution over trajectories induced by a policy $\pi$ and dynamics $P$, and by $\E_{\pi,P}$ the expectation with respect to it.
The analysis of this paper compares $\traj{\pi}{P}$ and $\traj{\pi}{P'}$ for two dynamics $P,P'$ and the same policy.

\paragraph{Values and occupancy measures.}
Under dynamics $P$ and a loss function $\ell$, the value function of a policy $\pi$ is $V^\pi_{P,\ell,h}(s)=\E_{\pi,P}\brks{\sum_{h'=h}^{H}\ell(s_{h'},a_{h'})\mid s_h=s}$, the expected loss from step $h$ onward.
Its $Q$-function is $Q^\pi_{P,\ell,h}(s,a)=\ell(s,a)+PV^\pi_{P,\ell,h+1}(s,a)$, where $PV(s,a)=\E_{s'\sim P(\cdot\mid s,a)}[V(s')]$ and $V^\pi_{P,\ell,H+1}\equiv 0$.
At the initial state we omit the layer index of every value function and write, for example, $V^\pi_{P,\ell}(s_1)$ for $V^\pi_{P,\ell,1}(s_1)$.
The occupancy measure $q_h(s,a\mid\pi,P)$ is the probability that an episode of $\pi$ under $P$ visits $s\in S_h$ and plays $a$ there.
A forward pass over the layers computes it, and it expresses the value as $V^\pi_{P,\ell}(s_1)=\sum_{h,s,a}q_h(s,a\mid\pi,P)\ell(s,a)$, where $\sum_{h,s,a}$ abbreviates $\sum_{h=1}^{H}\sum_{s\in S_h}\sum_{a\in A}$.

\paragraph{Contexts and interaction.}
A CMDP $(\Ccal,S,A,\Mcal)$ assigns to every context $c$ of a context space $\Ccal$ a layered loop-free MDP $\Mcal(c)=(S,A,\Pst_c,\ell^\star_c,s_1,H)$.
The states, the actions and the layers are common to all contexts, while the dynamics $\Pst_c$ and the mean losses $\ell^\star_c$ may change with the context.
To avoid measure-theoretic details we take $\Ccal$ to be finite.
Its size is arbitrary and appears in none of our bounds.

For every context-dependent object, a subscript $c$ denotes its restriction to the context $c$. In particular, a context-dependent policy $\pi$ specifies a policy $\pi_c$ for every context $c$.
The interaction lasts $T$ episodes.
At the start of episode $t$, a context $c_t$ is drawn from a distribution $\Dcal$ over $\Ccal$, independently of the past, and is revealed to the learner.
The distribution $\Dcal$ is not known to the learner.
The learner commits to a context-dependent policy $\pi^t$, plays $\pi^t_{c_t}$ in $\Mcal(c_t)$, and records the trajectory $\sigma_t=(c_t,s_1^t,a_1^t,\ell_1^t,\ldots,s_{H+1}^t)$, where $\ell^t_h$ is the loss incurred at step $h$.

\paragraph{Regret.}
For a policy $\pi:S\to\Delta_A$ and a context $c$ we write $V^{\pi}_{c,h}=V^{\pi}_{\Pst_c,\ell^\star_c,h}$ for the value function of $\pi$ in $\Mcal(c)$.
The comparator $\pist$ is optimal for every context, that is, $\pist_c\in\argmin_{\pi}V^{\pi}_c(s_1)$ for all $c$.
We denote by $\E_c$ the expectation over a context $c\sim\Dcal$ that is independent of the history.
The regret and the pseudo-regret are
\begin{align*}
    R_T &= \sum_{t=1}^{T}\brk{V^{\pi^t_{c_t}}_{c_t}(s_1)-V^{\pist_{c_t}}_{c_t}(s_1)},
    \\
    \Rbar_T &= \sum_{t=1}^{T}\E_{c}\brks{V^{\pi^t_c}_{c}(s_1)-V^{\pist_c}_{c}(s_1)}.
\end{align*}
The pseudo-regret averages over a fresh context in every episode, so $\Rbar_T$ is a random variable that depends on the history through $\pi^1,\ldots,\pi^T$.
Both quantities are sums of values, that is, of expected losses, and not of the losses that are realized in the episodes.

\subsection{Function Classes and Regression Oracles}

The learner has two finite function classes, $\Fcal\subseteq\Ccal\times S\times A\to[0,1]$ for the losses and $\Pcal\subseteq\Ccal\times S\times A\to\Delta_S$ for the dynamics.
We make the assumptions that are standard for this setting \citep{levy2023optimism,levy2024eluder,qian2024offline,levy2026near}.
For $f\in\Fcal$ and $P\in\Pcal$ we write $f_c=f(c,\cdot,\cdot)$ and $P_c=P(c,\cdot,\cdot)$. The classes are \emph{realizable}: $\Pst\in\Pcal$, and some $\fst\in\Fcal$ satisfies $\fst_c(s,a)=\ell^\star_c(s,a)$ for all $(c,s,a)$.
All members of $\Pcal$ are consistent with the layers.
The learner can use the classes only through two offline oracles, which we call the least squares oracle and the log-loss oracle.
After $t-1$ episodes they return the best fit to the observed losses and the maximum likelihood fit to the observed transitions:
\begin{align}
    \fhat^{t} &\in \argmin_{f\in\Fcal}\sum_{i=1}^{t-1}\sum_{h=1}^{H}\brk{f_{c_i}(s_h^i,a_h^i)-\ell_h^i}^2,
    \label{eq:lsr}
    \\
    \Phat^{t} &\in \argmax_{P\in\Pcal}\sum_{i=1}^{t-1}\sum_{h=1}^{H}\log P_{c_i}(s_{h+1}^i\mid s_h^i,a_h^i),
    \label{eq:llr}
\end{align}
where a fixed rule breaks ties.
The loss estimator has the following guarantee, which we take from prior work.

\begin{corollary}[Corollary 4.2 in \citealp{levy2024eluder}]
\label{cor:lsr}
Let $\delta\in(0,1)$ and let $\fhat^t$ be the output of the oracle of \cref{eq:lsr}. For a policy $\pi$ and a context $c$, let
\[
    \El^{t}(\pi,c)=\E_{\pi,\Pst_c}\Big[\sum_{h=1}^{H}\brk{\fhat^t_c-\fst_c}^2(s_h,a_h)\Big]
\]
be the squared error that $\fhat^t$ makes on average along a trajectory of $\pi$ in $\Mcal(c)$. With probability at least $1-\delta$, every $t\ge 1$ satisfies
\[
    \sum_{i=1}^{t-1}\E_c\brks{\El^{t}(\pi^i_c,c)} \le 68H\log(2T^3\abs{\Fcal}/\delta).
\]
\end{corollary}

The errors of the estimated dynamics are measured by the squared Hellinger distance, which is the distance that log-loss estimators control \citep{foster2021statistical}.

\begin{definition}[Squared Hellinger distance]
\label{def:hellinger}
The squared Hellinger distance between two distributions $\PP,\mathbb{Q}$ on a discrete set $X$ is
\[
    \Dh(\PP,\mathbb{Q})=\sum_{x\in X}\brk{\sqrt{\PP(x)}-\sqrt{\mathbb{Q}(x)}}^2 \in [0,2].
\]
\end{definition}
We write $D_H(\PP,\mathbb{Q})$ for the square root of $\Dh(\PP,\mathbb{Q})$, and $\TV(\PP,\mathbb{Q})=\frac12\norm{\PP-\mathbb{Q}}_1$ for the total variation distance.
We recall that $\frac12\Dh(\PP,\mathbb{Q})\le\TV(\PP,\mathbb{Q})\le D_H(\PP,\mathbb{Q})$.
Prior work \citep{levy2024eluder,levy2026near} bounds the expected sum over the $H$ steps of the squared Hellinger distance between $\Pst_c(\cdot\mid s_h,a_h)$ and $\Phat^t_c(\cdot\mid s_h,a_h)$ by $2H\log(TH\abs{\Pcal}/\delta)$.
In \cref{sec:tools} we replace this per-step guarantee by a guarantee on the distance between trajectory distributions.

\section{A Trajectory-Level Value Change of Measure}
\label{sec:tools}

The analyses of \citet{levy2024eluder,levy2026near} move between the true dynamics $\Pst$ and the estimated dynamics $\Phat$ with a multiplicative \emph{value change of measure}: for every policy $\pi$ and loss function $\ell:S\times A\to[0,1]$,
\begin{equation}
    V^\pi_{\Phat,\ell}(s_1) \le 3V^\pi_{\Pst,\ell}(s_1) + 9H^2\,\E_{\pi,\Pst}\Big[\sum_{h}x(s_h,a_h)\Big],
    \label{eq:old-com}
\end{equation}
where $x(s,a)=\Dh\brk{\Pst(\cdot\mid s,a),\Phat(\cdot\mid s,a)}$ is the squared Hellinger distance between the true and the estimated transition distributions at the pair $(s,a)$.
The expectation on the right-hand side is taken under $\Pst$, so the bound is not symmetric.
Inverting it requires a second application, which gives a coefficient of $O(H^4)$ \citep[Corollary B.3]{levy2026near}.
This inverted form is the one used to compare occupancy measures under $\Pst$ and $\Phat$, and it is responsible for the largest loss in the horizon.
The per-step sum is also costly on the statistical side, since the log-loss oracle only guarantees that it is of order $H\log\abs{\Pcal}$.

We replace the per-step sum by the squared Hellinger distance between trajectory distributions.
This is the error measure of the framework of \citet{foster2021statistical}, in which the observation of an episode is its whole trajectory.
The tools of this section are known in that framework, and we note the source of each.
The new ingredients of our analysis are in \cref{sec:alg}.
The lemmas are stated for general dynamics, and their proofs are in \cref{app:tools}.

\begin{lemma}[Multiplicative change of measure]
\label{lem:com}
Let $\PP,\mathbb{Q}$ be distributions over a finite set $X$ and let $R:X\to[0,R_{\max}]$. Then
\[
    \E_{\mathbb{Q}}[R] \le 3\,\E_{\PP}[R] + 2R_{\max}\,\Dh(\PP,\mathbb{Q}).
\]
Moreover, for every event $\mathcal{A}\subseteq X$, $\mathbb{Q}(\mathcal{A}) \le 2\,\PP(\mathcal{A}) + 2\,\Dh(\PP,\mathbb{Q})$.
\end{lemma}

The first inequality is the multiplicative change of measure of \citet[Lemma A.11]{foster2021statistical}, with the constant of \citet[Lemma B.3]{chen2022unified}.
The second is its analogue for events.
The squared Hellinger distance is symmetric, so both statements hold with the roles of $\PP$ and $\mathbb{Q}$ exchanged.
Applying \cref{lem:com} to trajectory distributions gives the form that we use.

\begin{corollary}[Trajectory-level value change of measure]
\label{cor:valuecom}
Let $\ell:S\times A\to[0,1]$ be a loss function, let $\pi$ be a policy, and let $P,P'$ be two dynamics. Then
\begin{align*}
    V^\pi_{P',\ell}(s_1) &\le 3V^\pi_{P,\ell}(s_1) + 2H\Dh\ibrk{\traj{\pi}{P},\traj{\pi}{P'}},
    \\
    q_h(s,a\mid\pi,P') &\le 2q_h(s,a\mid\pi,P) + 2\Dh\ibrk{\traj{\pi}{P},\traj{\pi}{P'}},
\end{align*}
for every $h\in[H]$ and $(s,a)\in S_h\times A$.
\end{corollary}

To our knowledge, \cref{cor:valuecom} has not been stated in this form, and it differs from the known statements in two ways.
The value change of measure of \cref{eq:old-com} and its counterpart for occupancy measures \citep{levy2024eluder,levy2026near} measure the error by the per-step sum, which is an expectation under one of the two dynamics.
Here the error is the distance between trajectory distributions, which is symmetric: the coefficient $9H^2$ becomes $2H$, and for occupancy measures the coefficient $216H^4$ of the inverted form becomes $2$.
\citet{foster2021statistical} and \citet{chen2022unified} apply \cref{lem:com} to trajectory distributions for other functions of the trajectory: a sum of per-step distances (proof of their Lemma 5.2) and the error of the mean rewards (proof of their Lemma B.6).
Here the functions are the return of a loss function and the indicator of a visit to a pair, so the corollary is an immediate consequence of their inequality.
The price is that the distance is now between trajectory distributions.
The next lemma shows that this distance is at most a universal constant times the per-step sum of \cref{eq:old-com}.

\begin{lemma}[Subadditivity, Lemma D.2 in \citealp{foster2024online}]
\label{lem:subadd}
Let $\pi$ be a policy and let $K,K'$ be two transition kernels that may depend on the history $\tau_h=(s_1,a_1,\ldots,s_h,a_h)$. Let $\mathbb{Q},\mathbb{Q}'$ be the trajectory distributions induced by $\pi$ with $K$ and with $K'$. Then
\[
    \Dh(\mathbb{Q},\mathbb{Q}') \le 7\,\E_{\mathbb{Q}}\Big[\sum_{h=1}^{H}\Dh\brk{K(\cdot\mid\tau_h),K'(\cdot\mid\tau_h)}\Big].
\]
\end{lemma}

\Cref{lem:subadd} removes a logarithmic factor from an earlier bound of \citet[Lemma A.13]{foster2021statistical}.
Combined with \cref{cor:valuecom} it yields $V^\pi_{\Phat,\ell}(s_1)\le 3V^\pi_{\Pst,\ell}(s_1)+14H\,\E_{\pi,\Pst}\brks{\sum_hx(s_h,a_h)}$ in both directions, which already improves \cref{eq:old-com}.
We allow history-dependent kernels because the analysis of \cref{sec:alg} applies the lemma to processes that are stopped at a random time.

The second advantage of the trajectory level is statistical.

\begin{lemma}[Trajectory-level log-loss generalization]
\label{lem:mle}
Suppose that each $\pi^i$ is determined by the history before episode $i$, and let $\Phat^t$ be any maximizer of \cref{eq:llr}. For any $\delta\in(0,1)$, with probability at least $1-\delta$, for all $2\le t\le T$,
\[
    \sum_{i=1}^{t-1}\E_c\brks{\Dh\brk{\traj{\pi^i_c}{\Pst_c},\traj{\pi^i_c}{\Phat^t_c}}} \le 2\log(T\abs{\Pcal}/\delta).
\]
\end{lemma}

\Cref{lem:mle} is the trajectory-level counterpart of the per-step guarantee of \citet[Corollary 4.3]{levy2024eluder}, and it follows from the same log-loss concentration bound of \citet[Lemma A.14]{foster2021statistical}.
For maximum likelihood estimation with policies as covariates and trajectories as outcomes, see also \citet[Lemma C.2]{foster2024online}.
The bound has no dependence on $H$.
The reason is that the log-loss objective of \cref{eq:llr} is exactly the log-likelihood of the observed trajectories, since the policy factors cancel.
The per-step sum can be larger by a factor of $H$: a model that is wrong at all $H$ steps of a path that the data rarely visits has a per-step error of order $H$ times its trajectory error.

Finally, the bonuses of the algorithm depend on individual state-action pairs, so we need to extract from the trajectory distance the error at a single pair.

\begin{lemma}[Layer-wise data processing]
\label{lem:dp}
For every policy $\pi$, dynamics $P,P'$, and layer $h\in[H]$,
\begin{align*}
    \sum_{s\in S_h}\sum_{a\in A} & \max\brc{q_h(s,a\mid\pi,P),q_h(s,a\mid\pi,P')}\,x(s,a)
    \\
    & \le 2\,\Dh\brk{\traj{\pi}{P},\traj{\pi}{P'}},
\end{align*}
where $x(s,a)=\Dh\brk{P(\cdot\mid s,a),P'(\cdot\mid s,a)}$.
\end{lemma}

\Cref{lem:dp} is the data processing inequality for conditional distributions of \citet[Lemma A.9]{foster2021statistical}, with the constant of \citet[Lemma B.4]{chen2022unified}.
Both works apply it layer by layer to trajectory distributions, as we do.

\paragraph{The error budget of a context.}
Fix an episode $t\ge 2$ and a context $c$, and define
\begin{equation}
    \EP^t(c) = 1+\sum_{i=1}^{t-1}\Dh\brk{\traj{\pi^i_c}{\Pst_c},\traj{\pi^i_c}{\Phat^t_c}}.
    \label{eq:budget}
\end{equation}
By \cref{lem:mle}, $\E_c[\EP^t(c)]\le 1+2\log(T\abs{\Pcal}/\delta)$.
Summing \cref{lem:dp} over the past policies shows that every pair $(s,a)\in S_h\times A$ satisfies
\begin{equation}
    \begin{aligned}
    & \Dh\brk{\Pst_c(\cdot\mid s,a),\Phat^t_c(\cdot\mid s,a)}
    \\
    & \quad\cdot\Big(1+\sum_{i=1}^{t-1}q_h(s,a\mid\pi^i_c,\Phat^t_c)\Big) \le 2\,\EP^t(c).
    \end{aligned}
    \label{eq:pointwise}
\end{equation}
The second factor is the counterfactual count that defines the bonuses of \citet{levy2026near}.
\Cref{eq:pointwise} therefore states that the error of the estimated dynamics at a pair is inversely proportional to its counterfactual count, with a budget that is logarithmic in expectation over the context and free of $H$.

\section{Optimistic Value Iteration for CMDPs}
\label{sec:alg}

OVI-CMDP shares two components with OPO-CMDP \citep{levy2026near}: the offline oracles of \cref{eq:lsr,eq:llr}, and the form of the exploration bonuses, which decay with the number of visits that the past policies would make to a state-action pair under the current estimate of the dynamics.
For $(s,a)\in S_h\times A$ and parameters $\beta_\ell,\beta_P>0$, this counterfactual count and the two bonuses are defined, under a context $c$ in episode $t$, by
\begin{align}
    N^t_c(s,a) &= \sum_{i=1}^{t-1}q_h(s,a\mid\pi^i_c,\Phat^t_c),
    \nonumber
    \\
    \blc{t}(s,a) &= \min\brc{1,\frac{\beta_\ell}{1+N^t_c(s,a)}},
    \label{eq:bonus}
    \\
    \bpc{t}(s,a) &= \min\brc{2H,\frac{\beta_P}{1+N^t_c(s,a)}}.
    \nonumber
\end{align}
Up to a rescaling of the parameters, $\blc{t}+\bpc{t}$ is the bonus of OPO-CMDP.
The difference between the two algorithms is the policy: OPO-CMDP updates a stochastic policy by an exponential-weights step with respect to an optimistic $Q$-function, whereas OVI-CMDP plays the greedy policy of an optimistic Bellman backup.
Greedy planning in an optimistic model of the observed context is the scheme of the algorithms of \citet{levy2023optimism}, which extend the contextual bandit algorithm of \citet{xu2020upper}.
Their bonuses use the true dynamics or a minimum reachability parameter, whereas ours use the estimated dynamics, as in OPO-CMDP.
The algorithm is given in \cref{alg:ovi}.

As in \citet{levy2023optimism} and in OPO-CMDP, policies are not maintained for all contexts.
When a context is observed, the algorithm reconstructs the policies that the previous episodes assign to it, since they define the counterfactual counts.
Ties in the $\argmin$ are broken by a fixed rule, so $\pi^i_c$ is a deterministic function of $c$ and of the history before episode $i$.
The backward pass replaces the inner product with the current policy by a minimum over actions, so there is no additional optimization problem to solve.
The algorithm calls each oracle once per episode.
Following the convention of \cref{sec:prelim}, we write $\Vhat^t_c(s_1)$ for $\Vhat^t_{c,1}(s_1)$.

\begin{theorem}
\label{thm:ovi}
Let $\delta\in(0,1)$, $\LF=68H\log(8T^3\abs{\Fcal}/\delta)$ and $\LP=2\log(4T\abs{\Pcal}/\delta)$.
Run OVI-CMDP (\cref{alg:ovi}) with the parameters
\begin{align*}
    \beta_\ell&=\sqrt{\frac{T(\LF+H\LP)}{\abs{S}\abs{A}\log(T+1)}},
    \\
    \beta_P&=H\sqrt{\frac{T(1+\LP)}{\abs{S}\abs{A}\log(T+1)}}.
\end{align*}
Then, with probability at least $1-\delta$,
\begin{align*}
    R_T \le O\Big( & H\sqrt{T\abs{S}\abs{A}\log(T+1)\log(T\abs{\Pcal}/\delta)}
    \\
    & + \sqrt{TH\abs{S}\abs{A}\log(T+1)\log(T\abs{\Fcal}\abs{\Pcal}/\delta)}\Big).
\end{align*}
\end{theorem}

\begin{algorithm}[t]
\caption{OVI-CMDP}
\label{alg:ovi}
\begin{algorithmic}[1]
\STATE {\bfseries Parameters:} $T$, $\beta_\ell$, $\beta_P$.
\STATE Set $\fhat^1$ and $\Phat^1$ by \cref{eq:lsr,eq:llr} with no data.
\FOR{$t=1,\ldots,T$}
    \STATE Receive the context $c_t$ and set $c=c_t$.
    \FOR{$i=1,\ldots,t$}
        \STATE {\bfseries Bonuses:} compute $N^i_c$ by a forward pass of each of $\pi^1_c,\ldots,\pi^{i-1}_c$ under $\Phat^i_c$, and $\blc{i},\bpc{i}$ by \cref{eq:bonus}.
        \STATE Set $\Vhat^i_{c,H+1}(s_{H+1})=0$.
        \FOR{$h=H,\ldots,1$ and $(s,a)\in S_h\times A$}
            \STATE $\Qhat^i_{c,h}(s,a)=\max\big\{0,\ \fhat^i_c(s,a)-\blc{i}(s,a)-\bpc{i}(s,a)+\Phat^i_c\Vhat^i_{c,h+1}(s,a)\big\}$.
            \STATE $\Vhat^i_{c,h}(s)=\min_{a\in A}\Qhat^i_{c,h}(s,a)$, \ $\pi^i_c(s)\in\argmin_{a\in A}\Qhat^i_{c,h}(s,a)$.
        \ENDFOR
    \ENDFOR
    \STATE Play $\pi^t_c$ in $\Mcal(c)$ and record the trajectory $\sigma_t$.
    \STATE Call the oracles to get $\fhat^{t+1}$ and $\Phat^{t+1}$ by \cref{eq:lsr,eq:llr}.
\ENDFOR
\end{algorithmic}
\end{algorithm}

The bound improves the leading term of OPO-CMDP by a factor of $H^3$.
The two terms have different origins.
The first is the price of the unknown dynamics, and by \cref{thm:lb} its dependence on $H$ cannot be improved.
The second is the price of the unknown losses; its factor $\sqrt{H}$ is inherited from the guarantee of the least squares oracle in \cref{cor:lsr}.
By \cref{thm:lb}, for large loss classes the loss term of every algorithm must also grow with $H$, but the lower bound has the factor $\sqrt{\abs{A}+H}$ where our bound has $\sqrt{H\abs{A}}$.
Whether the product $H\abs{A}$ is necessary is open (\cref{sec:lb}).

\paragraph{Computational cost.}
OVI-CMDP makes $2T$ oracle calls and $O(T^3\abs{S}^2\abs{A})$ arithmetic operations, which is the same cost as that of OPO-CMDP \citep{levy2026near}.

\subsection{Overview of the Analysis}
\label{sec:outline}

We analyze the pseudo-regret $\Rbar_T$ episode by episode.
Azuma's inequality then turns the result into a bound on $R_T$ (\cref{lem:azuma}).
Fix an episode $t\ge 2$ and a context $c$.
We decompose
\begin{align*}
    V^{\pi^t_c}_c(s_1)-V^{\pist_c}_c(s_1)
    ={}& \underbrace{V^{\pi^t_c}_c(s_1)-\Vhat^t_c(s_1)}_{\text{approximation}}
    \\
    & + \underbrace{\Vhat^t_c(s_1)-V^{\pist_c}_c(s_1)}_{\text{optimism}}.
\end{align*}
Both terms compare the value of a \emph{fixed policy} under $\Pst_c$ and under $\Phat^t_c$.
This is what allows a trajectory-level argument, and it is the property that the greedy backup provides.
The main tool is the following confidence bound, which holds for an arbitrary policy.

\begin{lemma}[Trajectory confidence bound]
\label{lem:conf}
Fix a context $c$, an episode $t\ge2$ and a policy $\pi$, and let $\PP=\traj{\pi}{\Pst_c}$ and $\widehat{\PP}=\traj{\pi}{\Phat^t_c}$. Then, for both $P\in\{\Pst_c,\Phat^t_c\}$,
\begin{align*}
    H\cdot\TV(\PP,\widehat\PP) \le{}& \sum_{h,s,a}q_h(s,a\mid\pi,P)\,\bpc{t}(s,a)
    \\
    & + \frac{56H^2}{\beta_P}\EP^t(c),
    \\
    H\cdot\Dh(\PP,\widehat\PP) \le{}& 4\sum_{h,s,a}q_h(s,a\mid\pi,\Pst_c)\,\bpc{t}(s,a)
    \\
    & + \frac{175H^2}{\beta_P}\EP^t(c).
\end{align*}
\end{lemma}

The left-hand side of the first inequality bounds the difference between the values of $\pi$ under $\Pst_c$ and $\Phat^t_c$ for every loss whose return lies in $[0,H]$.
The lemma states that this difference is paid by the dynamics bonus collected along the path of $\pi$, under either of the two dynamics, up to a remainder of order $H^2\EP^t(c)/\beta_P$.
The proof splits the pairs into under-explored ones, where the bonus is at its cap $2H$, and well-explored ones.
On the well-explored pairs it combines \cref{lem:subadd} with the pointwise bound of \cref{eq:pointwise}, and applies the AM-GM inequality once to the whole trajectory. With the shorthand $q_h(s,a)=q_h(s,a\mid\pi,P)$, $N=N^t_c$ and $\EP=\EP^t(c)$,
\[
    H\sqrt{\EP\sum_{h,s,a}\frac{q_h(s,a)}{1+N(s,a)}} \le \sum_{h,s,a}\frac{\beta_P\,q_h(s,a)}{1+N(s,a)} + \frac{H^2\EP}{\beta_P}.
\]
A per-step analysis applies the AM-GM inequality to each of the $H$ steps separately and pays the remainder $H$ times.
The lemma also holds for processes that are stopped when they first visit a given set of pairs, which we need to handle the clipping of $\Qhat$ at zero.

The second tool controls the clipping in the opposite direction.

\begin{lemma}[Clipped Bellman recursion]
\label{lem:clip}
Let $\pi$ be a policy, $P$ a dynamics, and $z_h:S_h\times A\to[0,1]$. Suppose that $Y_h:S_h\to[0,1]$ satisfy $Y_{H+1}\equiv0$ and $Y_h(s)\le\E_{a\sim\pi(\cdot\mid s)}\brks{z_h(s,a)+PY_{h+1}(s,a)}$ for all $h$ and $s$. Then
\[
    Y_1(s_1)\le 3\,\E_{\pi,P}\Big[\min\Big\{1,\sum_{h=1}^{H}z_h(s_h,a_h)\Big\}\Big].
\]
\end{lemma}

With these tools we bound the two terms of the decomposition.
Let $\El^t(c)=\sum_{i<t}\El^t(\pi^i_c,c)$ and
\[
    \Delta^t_\ell(c)=\frac{H+3\El^t(c)+2H\EP^t(c)}{4\beta_\ell}.
\]

\begin{lemma}[Optimism]
\label{lem:opt}
For every context $c$ and episode $t\ge2$,
\[
    \Vhat^t_c(s_1)-V^{\pist_c}_c(s_1) \le \Delta^t_\ell(c) + \frac{56H^2}{\beta_P}\EP^t(c).
\]
\end{lemma}

\begin{lemma}[Approximation]
\label{lem:approx}
For every context $c$ and episode $t\ge2$,
\begin{align*}
    & V^{\pi^t_c}_c(s_1)-\Vhat^t_c(s_1)
    \\
    & \quad\le \E_{\pi^t_c,\Pst_c}\Big[\sum_{h=1}^{H}\brk{18\,\blc{t}+34\,\bpc{t}}(s_h,a_h)\Big]
    \\
    & \qquad + 9\Delta^t_\ell(c) + \frac{1106H^2}{\beta_P}\EP^t(c).
\end{align*}
\end{lemma}

In \cref{lem:opt} the bonuses cancel the estimation errors along the path of $\pist_c$ under $\Phat^t_c$, so only the remainders are left.
In \cref{lem:approx} the bonuses appear along the path of the played policy under the true dynamics, which is the quantity that the next lemma controls.
The order of the two steps follows \citet{levy2026near}: the lemma fixes a context, and the average over the contexts is taken afterwards.

\begin{lemma}[Bonus sum]
\label{lem:bonus}
Let $\gamma=\frac14\min\{\beta_\ell,\beta_P/(2H)\}$. For every context $c$ and $\beta\in\{\beta_\ell,\beta_P\}$ with the corresponding bonus $b^t_c\in\{\blc{t},\bpc{t}\}$,
\begin{align*}
    \sum_{t=2}^{T} & \ind\brks{\EP^t(c)\le1+\gamma}\,\E_{\pi^t_c,\Pst_c}\Big[\sum_{h=1}^{H}b^t_c(s_h,a_h)\Big]
    \\
    & \le 8\beta\abs{S}\abs{A}\log(T+1).
\end{align*}
\end{lemma}

The indicator restricts the sum to episodes in which the dynamics of the context $c$ are well approximated.
In these episodes, the second part of \cref{cor:valuecom} implies that the counterfactual counts $N^t_c$ are within a constant factor of the true counts $\sum_{i<t}q_h(s,a\mid\pi^i_c,\Pst_c)$ whenever the latter exceed $4\gamma$.
Because the trajectory-level change of measure for occupancy measures has a coefficient of $2$ instead of $216H^4$, the threshold $\gamma$ is larger by a factor of $H^4$ than in \citet{levy2026near}.
In the remaining episodes we bound the regret by $H$.
By Markov's inequality and \cref{lem:mle}, in every episode the probability over the context $c$ that the indicator vanishes is at most $\LP/\gamma$, so these episodes add at most $TH\LP/\gamma$ to the pseudo-regret.

\paragraph{Proof of \cref{thm:ovi} (sketch).}
Combining \cref{lem:opt,lem:approx,lem:bonus} with \cref{cor:lsr,lem:mle} gives
\begin{align*}
    \Rbar_T \lesssim{}& (\beta_\ell+\beta_P)\abs{S}\abs{A}\log(T+1)
    \\
    & + \frac{T(\LF+H\LP)}{\beta_\ell} + \frac{TH^2(1+\LP)}{\beta_P},
\end{align*}
and the choice of $\beta_\ell,\beta_P$ balances the terms. The full proof is in \cref{app:conf,app:ub}.

\section{Policy Optimization with the Improved Change of Measure}
\label{sec:po}

We now return to the policy optimization algorithm OPO-CMDP of \citet{levy2026near} and show that the tools of \cref{sec:tools} improve its regret bound.
The algorithm itself is not changed; only the values of its tuning parameters are.
OPO-CMDP has the structure of \cref{alg:ovi} with one difference: it maintains a stochastic policy $\pi^i_c$, initialized to the uniform policy, evaluates it by $\Vhat^i_{c,h}(s)=\langle\pi^i_c(\cdot\mid s),\Qhat^i_{c,h}(s,\cdot)\rangle$, and updates it by Online Mirror Descent (OMD) with a learning rate $\eta>0$,
\[
    \pi^{i+1}_c(a\mid s)\propto\pi^i_c(a\mid s)\exp\brk{-\eta\,\Qhat^i_{c,h}(s,a)}.
\]
Algorithm 1 of \citet{levy2026near} has two tuning parameters for its bonus.
When they are set to $2\beta_\ell$ and $\beta_P/H$, in their notation, the bonus is exactly the sum $\blc{i}+\bpc{i}$ of the two bonuses of \cref{eq:bonus}.
The oracles, the form of the bonus and its caps, the clipping of $\Qhat$ at zero, the initial policy and the update are those of their algorithm, so the only change that we make is in the numeric values of the tuning parameters.

\begin{theorem}
\label{thm:po}
Let $\delta\in(0,1)$, let $\LF,\LP$ and $\beta_\ell$ be as in \cref{thm:ovi}, and let
\[
    \beta_P=H^{3/2}\sqrt{\frac{T(1+\LP)}{\abs{S}\abs{A}\log(T+1)}}.
\]
Run OPO-CMDP \citep[Algorithm 1]{levy2026near} with the learning rate $\eta=\sqrt{2\log\abs{A}/(H^2T)}$ and with the tuning parameters $2\beta_\ell$ and $\beta_P/H$, for which its bonus is the sum of the two bonuses of \cref{eq:bonus}.
Then, with probability at least $1-\delta$,
\begin{align*}
    R_T \le O\Big( & H^{3/2}\sqrt{T\abs{S}\abs{A}\log(T+1)\log(T\abs{\Pcal}/\delta)}
    \\
    & + \sqrt{TH\abs{S}\abs{A}\log(T+1)\log(T\abs{\Fcal}\abs{\Pcal}/\delta)}\Big).
\end{align*}
\end{theorem}

Compared with the bound $\Otil\ibrk{H^4\sqrt{T\abs{S}\abs{A}\log(\abs{\Fcal}\abs{\Pcal})}}$ of \citet{levy2026near}, the leading term improves by a factor of $H^{5/2}$.
The proof is in \cref{app:po}; here we explain where each power of $H$ comes from.
\citet{levy2026near} write the pseudo-regret as $\Rbar_T=\text{(i)}+\text{(ii)}$, the approximation term and the optimism term of \cref{sec:outline}, and split the optimism term further into $\text{(ii)}=\text{(iii)}+\text{(iv)}$.
We keep their labels, so
\[
    \Rbar_T = \text{(i)} + \text{(iii)} + \text{(iv)}.
\]
Term (i) is the approximation error $\sum_t\E_c[V^{\pi^t_c}_c(s_1)-\Vhat^t_c(s_1)]$.
It compares the played policy with its own optimistic evaluation, so \cref{lem:approx,lem:bonus} apply to it verbatim and it is of the same order as in \cref{thm:ovi}.
Term (iii) is the regret of OMD, which is at most $H^2\sqrt{2T\log\abs{A}}$ \citep[Lemma A.2]{levy2026near}.
It is always dominated by the first term of the theorem: a layered state space has $\abs{S}>H$ states, so $H^2\sqrt{T\log\abs{A}}\le H^{3/2}\sqrt{T\abs{S}\abs{A}}$.

The remaining $\sqrt{H}$ comes from term (iv), which collects the one-step errors of the optimistic $Q$-function along the path of the comparator,
\begin{gather*}
    \text{(iv)} = \sum_{t}\E_c\,\E_{\pist_c,\Pst_c}\Big[\sum_{h=1}^{H}\xi^t_{c,h}(s_h,a_h)\Big],
    \\
    \xi^t_{c,h}=\Qhat^t_{c,h}-\fst_c-\Pst_c\Vhat^t_{c,h+1}.
\end{gather*}
Its dynamics part is $\sum_h(\Phat^t_c-\Pst_c)\Vhat^t_{c,h+1}(s_h,a_h)$.
In OVI-CMDP the analogous quantity telescopes into the difference between the values of $\pist_c$ under the two dynamics, which \cref{lem:conf} bounds at the trajectory level.
In OPO-CMDP, $\Vhat^t_c$ is the optimistic value of the current policy $\pi^t_c$ and not of $\pist_c$.
The sum therefore does not telescope, and OMD requires that the comparator's state distribution does not change with $t$, which forces the expansion along $\Pst_c$.
We bound each of the $H$ steps by $H\cdot D_H\brk{\Pst_c(\cdot\mid s_h,a_h),\Phat^t_c(\cdot\mid s_h,a_h)}$, use \cref{eq:pointwise}, and apply the AM-GM inequality per step.
Each step leaves a remainder of $H^2\EP^t(c)/(2\beta_P)$, for a total of $H^3\EP^t(c)/(2\beta_P)$ instead of the $H^2\EP^t(c)/\beta_P$ of \cref{lem:conf}.
Balancing against the bonus sum gives $H^{3/2}$.

\paragraph{Policy optimization: advantages and open gaps.}
OVI-CMDP does not make policy optimization redundant, because it is deterministic: its policy is a function of the history and of the context.
This suffices in the stochastic setting, but not in the adversarial settings that real-life applications often require.
When the losses are chosen by an adversary, a deterministic learner can be predicted, and it suffers linear regret in the worst case \citep[see, e.g.,][]{cesa2006prediction}.
The learner must then play a stochastic policy, and the common way to learn one in an MDP is policy optimization \citep{shani2020optimistic,luo2021policy}.
The known algorithms for adversarially chosen contexts are randomized as well \citep{foster2021statistical,levy2023efficient}.
This is why we study policy optimization although a greedy algorithm already attains the optimal dependence on the horizon in the dynamics term, and why the gap of $\sqrt{H}$ between \cref{thm:po,thm:ovi} matters.
We do not know whether it is a property of the algorithm or of the analysis, and the question is delicate already for tabular MDPs.
In the tabular notation, with $S$ states, $A$ actions and $K$ episodes, the optimistic policy optimization of \citet{shani2020optimistic} has regret $\Otil(\sqrt{S^2AH^4K})$, a factor of $\sqrt{SH}$ above the minimax rate.
To our knowledge, the only policy optimization algorithm that attains the minimax leading term is that of \citet{wu2022nearly}, whose regret is $\Otil(\sqrt{SAH^3K}+\sqrt{AH^4K})$.
It replaces the plain exponential-weights update by a reference-based update, and its analysis needs the value estimates to be stable at all states and times.
For the plain update that OPO-CMDP uses, a horizon-optimal bound is not known even in the tabular case.
In our setting such stability is harder to obtain, since consecutive outputs of an offline oracle can differ arbitrarily wherever the data does not determine them.
Whether policy optimization can match \cref{thm:ovi} is an open question.

\section{Lower Bound}
\label{sec:lb}

The lower bound of \citet{levy2023optimism} considers known, context-independent dynamics that move the learner to a uniformly random state of each layer, and places an independent contextual bandit instance of \citet{agarwal2012contextual} in every state.
The loss class is a product $\Fcal=\Gcal^{S}$ of a base class $\Gcal\subseteq\Ccal\times A\to[0,1]$ over the states, and the bound is $\Omega\ibrk{\sqrt{TH\abs{S}\abs{A}\log\abs{\Gcal}/\log\abs{A}}}$.
This bound has two limitations.
Since the dynamics are known, it cannot depend on $\Pcal$.
And it is stated for the base class of a product class, for which $\log\abs{\Fcal}=\abs{S}\log\abs{\Gcal}$, so it does not match an upper bound that is stated in terms of $\abs{\Fcal}$.

We prove a lower bound that is stated directly in terms of the cardinalities of the two classes, and that contains one term for each source of uncertainty.
In every hard instance both sources are present in every episode, and their regrets add up.
The loss term always scales with $\sqrt{\abs{A}}$, and for large loss classes with $\sqrt{\abs{A}+H}$.
The bound is information-theoretic: it holds for every learning algorithm, including algorithms that know the two classes and the distribution of the contexts and that are not restricted to offline oracles.

\begin{theorem}
\label{thm:lb}
Let $H\ge8$ and $\abs{A}\ge2$, and let $W$, $N_\Fcal$, $N_\Pcal$ and $T$ be integers with $H\le W\le\abs{A}^{\lfloor H/8\rfloor}$, $N_\Fcal,N_\Pcal\ge W\abs{A}$ and $T\ge3W\abs{A}\max\{\log N_\Fcal,\log N_\Pcal\}$.
There exist a layered loop-free state space with $W\le\abs{S}\le6W$ states, a context space with the uniform distribution, a loss class $\Fcal$ with $\abs{\Fcal}\le N_\Fcal$, and a dynamics class $\Pcal$ with $\abs{\Pcal}\le N_\Pcal$, such that for every learning algorithm there is a CMDP with $\fst\in\Fcal$ and $\Pst\in\Pcal$ on which
\begin{align*}
    \E[R_T] \ge \frac{1}{450}\Big( & H\sqrt{T\abs{S}\abs{A}\frac{\log N_\Pcal}{\log(\abs{S}\abs{A})}}
    \\
    & + \sqrt{T\abs{S}\,\kappa\,\frac{\log N_\Fcal}{\log(8T\abs{S}\abs{A})}}\Big),
\end{align*}
where $\kappa=\abs{A}+H$ if $N_\Fcal\ge\sqrt{8TW/H}$, and $\kappa=\abs{A}$ otherwise.
In the second case, $\log(8T\abs{S}\abs{A})$ can be replaced by $\log(\abs{S}\abs{A})$.
\end{theorem}

Here $\E$ averages over the contexts, the trajectories and the internal randomness of the algorithm.
The first term is the price of the unknown dynamics and the second that of the unknown losses.
The integers $N_\Fcal$ and $N_\Pcal$ are budgets for the sizes of the classes.
Since $\abs{\Fcal}\le N_\Fcal$ and $\abs{\Pcal}\le N_\Pcal$, the bound also holds with $\log\abs{\Fcal}$ and $\log\abs{\Pcal}$ in place of $\log N_\Fcal$ and $\log N_\Pcal$.

\paragraph{The regime of the theorem.}
The parameter $W$ sets the number of states.
The condition $W\le\abs{A}^{\lfloor H/8\rfloor}$ ensures that every state is reachable with probability one; the same type of condition appears in the tabular lower bound of \citet{domingues2021episodic}.
The range of $W$ is nonempty if and only if $\abs{A}^{\lfloor H/8\rfloor}\ge H$, which holds whenever $H\ge48$ or $\abs{A}\ge H$.
The budgets must be at least $W\abs{A}\ge\abs{S}\abs{A}/6$, and the theorem says nothing about smaller classes.
The condition on $T$ is a burn-in condition; for example, it ensures that the gaps of the hard instances are at most $\frac18$.

The two cases of $\kappa$ differ in how the hard instances depend on $T$.
The state space never depends on $T$.
When $\kappa=\abs{A}$, the context space does not depend on $T$ either, and the classes depend on $T$ only through the size of the gaps.
The case $\kappa=\abs{A}+H$ requires a budget that grows polynomially with $T$, namely $N_\Fcal\ge\sqrt{8TW/H}$; since $W\le\abs{S}$, this holds in particular when $N_\Fcal\ge\sqrt{8T\abs{S}}$.
When in addition $H>\abs{A}$, the context space of the hard instances also grows with $T$.
For a fixed loss class and $T\to\infty$ the theorem therefore gives $\kappa=\abs{A}$, and we do not know whether the loss term must grow with $H$ in this regime.

In the regime in which the dynamics term dominates, \cref{thm:ovi,thm:lb} determine the minimax regret up to logarithmic factors.

\begin{corollary}[Dynamics-dominated regime]
\label{cor:tight}
Let $H$, $\abs{A}$, $W$, $N_\Fcal$, $N_\Pcal$ and $T$ be as in \cref{thm:lb}, and suppose that $N_\Fcal\le N_\Pcal^{H}$.
Let $\mathfrak{M}$ be the set of all problems that consist of a CMDP with horizon $H$, $\abs{A}$ actions and at most $6W$ states, a distribution over its contexts, and realizable classes with $\abs{\Fcal}\le N_\Fcal$ and $\abs{\Pcal}\le N_\Pcal$.
Every learning algorithm has
\[
    \E[R_T]\ge\frac{H}{450}\sqrt{TW\abs{A}\frac{\log N_\Pcal}{\log(W\abs{A})}}
\]
on some member of $\mathfrak{M}$, and OVI-CMDP with $\delta=1/T$ has
\[
    \E[R_T]\le O\Big(H\sqrt{TW\abs{A}\log(T+1)\log(TN_\Pcal)}\Big)
\]
on every member of $\mathfrak{M}$.
The two bounds differ by a factor of $O\ibrk{\log^{3/2}(T+1)}$.
\end{corollary}

When $N_\Fcal>N_\Pcal^{H}$ the loss terms of the two theorems differ.
The upper bound has the factor $\sqrt{H\abs{A}}$ where the lower bound has $\sqrt{\kappa}$.
Up to logarithmic factors, the gap is therefore at most $\sqrt{\min\{H,\abs{A}\}}$ when $\kappa=\abs{A}+H$, and $\sqrt{H}$ when $\kappa=\abs{A}$.

\paragraph{The hard instances.}
The two families of hard instances and the proofs are in \cref{app:lb}.
In every instance, an episode consists of a loss phase with known dynamics, followed by a dynamics phase with known losses.
Every trajectory passes through a single state between the two phases, so the regrets of the two phases add up.
The dynamics phase is the same in both families.
It hides a single biased transition, which affects all the remaining steps of the episode, and this is why the dynamics term is linear in $H$.
The families differ in the loss phase.
In the first family it is a contextual bandit problem over one layer of states, as in \citet{agarwal2012contextual}, and it gives the factor $\sqrt{\abs{A}}$.
The second family is new, and the theorem uses it when $\kappa=\abs{A}+H$ and $H>\abs{A}$.
Its losses are deterministic and its dynamics are known, and the learner faces a contextual variant of apple tasting \citep{helmbold2000apple}: to test whether a path has a small loss under the current context, it must follow the path for order $H$ steps.
Every test therefore costs order $H$, and this gives the factor $\sqrt{H}$.
The construction shows that the horizon can enter the loss term through the cost of a test, even when there is no noise to average out.

\section{Conclusion}
\label{sec:conclusion}

We studied how the horizon enters the regret of stochastic CMDPs that are learned through offline regression oracles.
On the upper bound side, we showed that measuring the error of the estimated dynamics by the squared Hellinger distance between trajectory distributions removes the horizon factors that the step-wise value change of measure loses.
With this tool, optimistic value iteration with counterfactual occupancy bonuses attains a leading term of $H\sqrt{T\abs{S}\abs{A}\log\abs{\Pcal}}$, and the policy optimization algorithm of \citet{levy2026near} improves from $H^4$ to $H^{3/2}$.
On the lower bound side, we showed that unknown context-dependent dynamics add a term of order $H\sqrt{T\abs{S}\abs{A}\log\abs{\Pcal}}$ to the regret, on instances in which the costs of unknown dynamics and of unknown losses add up, and we stated both costs directly in terms of the cardinalities of the classes.
The two bounds match up to logarithmic factors in the dynamics term, and as a whole whenever $\abs{\Fcal}\le\abs{\Pcal}^{H}$.
For large loss classes the cost of the unknown losses is at least of order $\sqrt{T\abs{S}(\abs{A}+H)\log\abs{\Fcal}}$, so the lower bound has the sum $\abs{A}+H$ where the upper bound has the product $H\abs{A}$.

\paragraph{Limitations.}
Our results are for finite state and action spaces and for finite classes that contain the true model.
For infinite classes, the trajectory-level guarantee of \cref{lem:mle} would require a cover of the dynamics class with respect to trajectory distributions.
The parameters of OVI-CMDP depend on $T$, on $\delta$ and on the cardinalities of the classes; an unknown $T$ can be handled by the standard doubling trick, which restarts the algorithm.
The running time is polynomial but cubic in $T$, and the algorithm stores all the oracle outputs (\cref{sec:alg}).
The policy of OVI-CMDP is deterministic, so it is not suited to adversarial losses (\cref{sec:po}).

\paragraph{Open problems.}
The first is whether a policy optimization algorithm can attain the leading term of OVI-CMDP; as discussed in \cref{sec:po}, the difficulty is to control the one-step errors of the value estimates along the path of the comparator.
The second is the loss term when $\abs{\Fcal}>\abs{\Pcal}^{H}$.
The upper and lower bounds differ by a factor of at most $\sqrt{\min\{H,\abs{A}\}}$ for budgets $N_\Fcal\ge\sqrt{8T\abs{S}}$ and of $\sqrt{H}$ for smaller ones, and the upper bound does not exploit the structure of product classes.
In particular, for a fixed loss class and $T\to\infty$ we do not know whether the factor $\sqrt{H}$ of the upper bound is necessary.
Intuitively, this factor reflects that an estimate that errs on a rare context can err in all the $H$ steps of an episode, which \cref{cor:lsr} allows.
The second family of \cref{sec:lb} realizes this scenario, but with a class and a context space that grow with $T$.
The third, raised already by \citet{levy2026near}, is to avoid the computation of counterfactual occupancy measures, which OVI-CMDP inherits, and more generally to reduce the running time and the number of oracle calls.

\section*{AI Disclosure Statement}

Generative AI tools (large language model assistants) were used substantively in this work.
They were used to help develop the trajectory-level analysis, to derive and check the proofs of the upper and lower bounds, to search and summarize the related literature, to write scripts that check the numeric constants, to produce the figures, and to draft and edit substantial parts of the manuscript.
The research question and the approach through a multiplicative value change of measure were set by the authors.
All AI-assisted outputs were reviewed by the authors, who checked the mathematical statements and proofs and verified the cited sources and the claims attributed to them.
The authors take full responsibility for the content of the paper, including all claims, proofs, figures and references.

\section*{Impact Statement}

This paper presents work whose goal is to advance the field of machine learning. There are many potential societal consequences of our work, none of which we feel must be specifically highlighted here.

\section*{Acknowledgment}
This project is supported by the European Research Council (ERC) under the European Union’s
Horizon 2020 research and innovation program (grant agreement No. 882396), by the Israel Science
Foundation (1357/24), the Blavatnik foundation at Tel Aviv University and by a grant from the
Tel Aviv University Center for AI and Data Science (TAD). 
OL is also supported by the Google PhD Fellowship Award
(2025). AC is supported by
the Israel Science Foundation (ISF, grant number 2250/22).

\bibliography{references}
\bibliographystyle{icml2027}

\newpage
\appendix
\crefalias{section}{appendix}
\crefalias{subsection}{appendix}
\onecolumn
\section{Proofs for the Trajectory-Level Value Change of Measure}
\label{app:tools}

This section proves the statements of \cref{sec:tools}, in the order in which they appear there. These statements are known inequalities for the squared Hellinger distance \citep{foster2021statistical,chen2022unified,foster2024online}. We cite the source of each, and we include the short derivations for completeness. The section then proves the trajectory confidence bound of \cref{lem:conf}, which applies these tools to the estimated dynamics.

\subsection{Change of Measure Between Trajectory Distributions}

The first inequality of the next lemma is stated by \citet[Lemma B.3]{chen2022unified}. It follows from Lemma A.11 of \citet{foster2021statistical}, who state it with the constant $4R_{\max}$. The second inequality is the analogue for events, and it follows from the first step of their proof.

\begin{lemma}[Restatement of \cref{lem:com}]
\label{lem:com-re}
Let $\PP,\mathbb{Q}$ be distributions over a finite set $X$ and let $R:X\to[0,R_{\max}]$. Then
\[
    \E_{\mathbb{Q}}[R] \le 3\,\E_{\PP}[R] + 2R_{\max}\,\Dh(\PP,\mathbb{Q}).
\]
Moreover, for every event $\mathcal{A}\subseteq X$, $\mathbb{Q}(\mathcal{A}) \le 2\,\PP(\mathcal{A}) + 2\,\Dh(\PP,\mathbb{Q})$.
\end{lemma}

\begin{proof}
Let $u=\E_{\PP}[R]$, $v=\E_{\mathbb{Q}}[R]$ and $d=D_H(\PP,\mathbb{Q})$. By \citet[Lemma A.11]{foster2021statistical}, which is restated as Lemma B.2 in \citet{levy2024eluder}, $\abs{v-u}\le d\sqrt{2R_{\max}(u+v)}$. By the AM-GM inequality, $d\sqrt{2R_{\max}(u+v)}\le\frac12(u+v)+R_{\max}d^2$. Hence $v-u\le\frac12(u+v)+R_{\max}d^2$, which rearranges to $v\le3u+2R_{\max}d^2$.

For an event $\mathcal{A}$, the Cauchy-Schwarz inequality gives $\sum_{x\in\mathcal{A}}\sqrt{\PP(x)\mathbb{Q}(x)}\le\sqrt{\PP(\mathcal{A})\mathbb{Q}(\mathcal{A})}$, and the same for the complement of $\mathcal{A}$. Therefore
\[
    d^2 = 2-2\sum_{x\in X}\sqrt{\PP(x)\mathbb{Q}(x)} \ge \brk{\sqrt{\PP(\mathcal{A})}-\sqrt{\mathbb{Q}(\mathcal{A})}}^2,
\]
so $\sqrt{\mathbb{Q}(\mathcal{A})}\le\sqrt{\PP(\mathcal{A})}+d$ and $\mathbb{Q}(\mathcal{A})\le2\PP(\mathcal{A})+2d^2$. The displayed inequality is the data processing inequality for the partition of $X$ into $\mathcal{A}$ and its complement, and it is the first step of the proof of \citet[Lemma A.11]{foster2021statistical}.
\end{proof}

The next corollary applies \cref{lem:com-re} to trajectory distributions. \citet{foster2021statistical} apply their Lemma A.11 to trajectory distributions in the same way, to a sum of per-step distances, in the proof of their change of measure lemma for reinforcement learning (their Lemma 5.2). \citet{chen2022unified} apply it to an arbitrary function of the trajectory with values in $[0,2]$, in the proof of their Lemma B.6. The corollary takes the function to be the return of a loss function, with values in $[0,H]$, and the indicator of a visit to a pair. To our knowledge, it has not been stated in this form for values and occupancy measures.

\begin{corollary}[Restatement of \cref{cor:valuecom}]
\label{cor:valuecom-re}
Let $\ell:S\times A\to[0,1]$ be a loss function, let $\pi$ be a policy, and let $P,P'$ be two dynamics. Then
\begin{align*}
    V^\pi_{P',\ell}(s_1) &\le 3V^\pi_{P,\ell}(s_1) + 2H\Dh\ibrk{\traj{\pi}{P},\traj{\pi}{P'}},
    \\
    q_h(s,a\mid\pi,P') &\le 2q_h(s,a\mid\pi,P) + 2\Dh\ibrk{\traj{\pi}{P},\traj{\pi}{P'}},
\end{align*}
for every $h\in[H]$ and $(s,a)\in S_h\times A$.
\end{corollary}

\begin{proof}
Apply \cref{lem:com-re} with $X$ the set of trajectories, $\PP=\traj{\pi}{P}$ and $\mathbb{Q}=\traj{\pi}{P'}$. For the first claim take $R(\tau)=\sum_{h}\ell(s_h,a_h)\in[0,H]$, whose expectations are the two values. For the second claim take the event $\{(s_h,a_h)=(s,a)\}$, whose probabilities are the two occupancy measures.
\end{proof}

\begin{lemma}[Restatement of \cref{lem:subadd}]
\label{lem:subadd-re}
Let $\pi$ be a policy and let $K,K'$ be two transition kernels that may depend on the history $\tau_h=(s_1,a_1,\ldots,s_h,a_h)$. Let $\mathbb{Q},\mathbb{Q}'$ be the trajectory distributions induced by $\pi$ with $K$ and with $K'$. Then
\[
    \Dh(\mathbb{Q},\mathbb{Q}') \le 7\,\E_{\mathbb{Q}}\Big[\sum_{h=1}^{H}\Dh\brk{K(\cdot\mid\tau_h),K'(\cdot\mid\tau_h)}\Big].
\]
\end{lemma}

\begin{proof}
Lemma D.2 of \citet{foster2024online} bounds the squared Hellinger distance between the laws of two sequences of random variables by $7$ times the expected sum of the squared Hellinger distances between their conditional laws, where the expectation is under the first law. We apply it to the sequence $(s_1,a_1,s_2,\ldots,a_H,s_{H+1})$. Under both $\mathbb{Q}$ and $\mathbb{Q}'$ the first state is $s_1$ and the action $a_h$ is drawn from $\pi(\cdot\mid s_h)$, so the conditional laws of these variables coincide and their distance is zero. The conditional laws of $s_{h+1}$ given $\tau_h$ are $K(\cdot\mid\tau_h)$ and $K'(\cdot\mid\tau_h)$, which gives the claim.
\end{proof}

\subsection{Trajectory-Level Guarantees of the Log-Loss Oracle}

The next lemma follows from the concentration bound for log-loss estimation of \citet[Lemma A.14]{foster2021statistical}. \citet{levy2024eluder} apply this bound to every step of an episode, which gives their Corollary 4.3. We apply it once per episode, to the whole trajectory. Without contexts, the resulting bound is, up to constants, the guarantee of maximum likelihood estimation of \citet[Lemma C.2]{foster2024online}, with policies as covariates and trajectories as outcomes.

\begin{lemma}[Restatement of \cref{lem:mle}]
\label{lem:mle-re}
Suppose that each $\pi^i$ is determined by the history before episode $i$, and let $\Phat^t$ be any maximizer of \cref{eq:llr}. For any $\delta\in(0,1)$, with probability at least $1-\delta$, for all $2\le t\le T$,
\[
    \sum_{i=1}^{t-1}\E_c\brks{\Dh\brk{\traj{\pi^i_c}{\Pst_c},\traj{\pi^i_c}{\Phat^t_c}}} \le 2\log(T\abs{\Pcal}/\delta).
\]
\end{lemma}

\begin{proof}
We use Lemma A.14 of \citet{foster2021statistical}, which is restated as Lemma B.7 in \citet{levy2024eluder}, with one observation per episode. The covariate of episode $i$ is $(c_i,\pi^i_{c_i})$, and the observation is $(s^i_1,a^i_1,\ell^i_1,\ldots,s^i_{H+1})$, the trajectory of the episode together with its losses. For $P\in\Pcal$, let $g_P(\cdot\mid c,\pi)$ be the distribution of the observation when a policy $\pi$ is played under the dynamics $P_c$ and the loss distributions of the context $c$. The observation of episode $i$ is drawn from $g_{\Pst}(\cdot\mid c_i,\pi^i_{c_i})$. The distributions $g_P(\cdot\mid c,\pi)$ and $g_{\Pst}(\cdot\mid c,\pi)$ have the same policy factors and the same loss factors, and differ only in the transition factors. Hence their squared Hellinger distance is $\Dh\brk{\traj{\pi}{\Pst_c},\traj{\pi}{P_c}}$, and the logarithm of the likelihood ratio $g_{\Pst}/g_P$ at the observation of episode $i$ is $\sum_{h=1}^{H}\log\brk{\Pst_{c_i}(s^i_{h+1}\mid s^i_h,a^i_h)/P_{c_i}(s^i_{h+1}\mid s^i_h,a^i_h)}$. Moreover, $\pi^i$ is determined by the history before episode $i$, and $c_i$ is drawn from $\Dcal$ independently of this history. The conditional expectation of the distance given the history is therefore $\E_c\brks{\Dh\brk{\traj{\pi^i_c}{\Pst_c},\traj{\pi^i_c}{P_c}}}$.

Fix $P\in\Pcal$ and $t\in\{2,\ldots,T\}$. The lemma, applied to the first $t-1$ episodes with the fixed estimator $g_P$, states that with probability at least $1-\delta/(T\abs{\Pcal})$,
\[
    \sum_{i=1}^{t-1}\E_c\brks{\Dh\brk{\traj{\pi^i_c}{\Pst_c},\traj{\pi^i_c}{P_c}}} \le \sum_{i=1}^{t-1}\sum_{h=1}^{H}\log\frac{\Pst_{c_i}(s^i_{h+1}\mid s^i_h,a^i_h)}{P_{c_i}(s^i_{h+1}\mid s^i_h,a^i_h)}+2\log(T\abs{\Pcal}/\delta).
\]
By a union bound, with probability at least $1-\delta$ this holds for all $t\in\{2,\ldots,T\}$ and $P\in\Pcal$. Since $\Pst\in\Pcal$, for any maximizer $P=\Phat^t$ of \cref{eq:llr} the double sum on the right-hand side is at most zero, which proves the lemma.
\end{proof}

The next lemma is an instance of the data processing inequality for conditional distributions of \citet[Lemma A.9]{foster2021statistical}. Their inequality is stated for a general pair of random variables, and we apply it to the pair $(s_h,a_h)$ and the next state $s_{h+1}$. \citet[Lemma B.4]{chen2022unified} prove the general inequality with the constant $2$, and their proof bounds the sum of the two marginals of the first variable, which here are the two occupancy measures. Both works apply the inequality layer by layer to trajectory distributions. We include a short proof for completeness.

\begin{lemma}[Restatement of \cref{lem:dp}]
\label{lem:dp-re}
For every policy $\pi$, dynamics $P,P'$, and layer $h\in[H]$,
\[
    \sum_{s\in S_h}\sum_{a\in A}\max\brc{q_h(s,a\mid\pi,P),q_h(s,a\mid\pi,P')}\,x(s,a) \le 2\,\Dh\brk{\traj{\pi}{P},\traj{\pi}{P'}},
\]
where $x(s,a)=\Dh\brk{P(\cdot\mid s,a),P'(\cdot\mid s,a)}$.
\end{lemma}

\begin{proof}
Let $p(s,a,s')=q_h(s,a\mid\pi,P)P(s'\mid s,a)$ and $p'(s,a,s')=q_h(s,a\mid\pi,P')P'(s'\mid s,a)$ be the distributions of $(s_h,a_h,s_{h+1})$ under the two trajectory distributions. Grouping the trajectories by the value of $(s_h,a_h,s_{h+1})$ and applying the Cauchy-Schwarz inequality in each group gives $\Dh\brk{\traj{\pi}{P},\traj{\pi}{P'}}\ge\Dh(p,p')$. Fix $(s,a)\in S_h\times A$ and let $u=\sqrt{q_h(s,a\mid\pi,P)}$, $v=\sqrt{q_h(s,a\mid\pi,P')}$ and $x=\Dh\brk{P(\cdot\mid s,a),P'(\cdot\mid s,a)}\in[0,2]$. Since $\sum_{s'}\sqrt{P(s'\mid s,a)P'(s'\mid s,a)}=1-\frac x2$,
\[
    \sum_{s'}\brk{u\sqrt{P(s'\mid s,a)}-v\sqrt{P'(s'\mid s,a)}}^2 = u^2+v^2-2uv\brk{1-\tfrac x2} = \brk{v-\brk{1-\tfrac x2}u}^2+u^2x\brk{1-\tfrac x4} \ge \frac12u^2x,
\]
where the last step uses $x\le2$. By symmetry the same expression is at least $\frac12v^2x$. Summing over $(s,a)\in S_h\times A$ gives $\Dh(p,p')\ge\frac12\sum_{s,a}\max\{u^2,v^2\}x$.
\end{proof}

\begin{corollary}[Restatement of \cref{eq:pointwise}]
\label{cor:pointwise-re}
Fix an episode $t\ge2$ and a context $c$, and let $\EP^t(c)$ be the error budget of \cref{eq:budget}. For every $h\in[H]$ and $(s,a)\in S_h\times A$,
\[
    \Dh\brk{\Pst_c(\cdot\mid s,a),\Phat^t_c(\cdot\mid s,a)}\cdot\Big(1+\sum_{i=1}^{t-1}q_h(s,a\mid\pi^i_c,\Phat^t_c)\Big) \le 2\,\EP^t(c).
\]
\end{corollary}

\begin{proof}
Let $x=\Dh\brk{\Pst_c(\cdot\mid s,a),\Phat^t_c(\cdot\mid s,a)}\le2$. By \cref{lem:dp-re} applied to each $\pi^i_c$ with $P=\Pst_c$ and $P'=\Phat^t_c$, keeping only the pair $(s,a)$ on the left-hand side, $q_h(s,a\mid\pi^i_c,\Phat^t_c)\,x\le2\Dh\brk{\traj{\pi^i_c}{\Pst_c},\traj{\pi^i_c}{\Phat^t_c}}$. Summing over $i<t$ and adding $x\le2$ gives the claim, by the definition of $\EP^t(c)$.
\end{proof}

\subsection{Trajectory Confidence Bound for the Estimated Dynamics}
\label{app:conf}

In this subsection and in \cref{app:ub,app:po}, unless stated otherwise, we fix a context $c$ and an episode $t\ge2$ and use the shorthand
\[
    N=N^t_c,\quad \bl=\blc{t},\quad \bp=\bpc{t},\quad \EP=\EP^t(c),\quad x(s,a)=\Dh\brk{\Pst_c(\cdot\mid s,a),\Phat^t_c(\cdot\mid s,a)},
\]
and $N^\star(s,a)=\sum_{i<t}q_h(s,a\mid\pi^i_c,\Pst_c)$ for the true counterfactual count of a pair $(s,a)\in S_h\times A$. We recall that $\El^t(c)=\sum_{i<t}\El^t(\pi^i_c,c)$. The statements of this subsection use only the definitions of the counts and of the bonuses in \cref{eq:bonus}, so they hold for both OVI-CMDP and OPO-CMDP.

\begin{claim}[Consequences of the trajectory-level tools]
\label{clm:three}
For every $h\in[H]$ and $(s,a)\in S_h\times A$,
\begin{enumerate}
    \item[(a)] $x(s,a)\brk{1+N(s,a)}\le2\EP$;
    \item[(b)] $N(s,a)\le2N^\star(s,a)+2(\EP-1)$ and $N^\star(s,a)\le2N(s,a)+2(\EP-1)$;
    \item[(c)] $\sum_{h,s,a}N(s,a)\brk{\fhat^t_c(s,a)-\fst_c(s,a)}^2\le3\El^t(c)+2H(\EP-1)$.
\end{enumerate}
\end{claim}

\begin{proof}
Part (a) is \cref{cor:pointwise-re}. Part (b) follows from the second claim of \cref{cor:valuecom-re}, applied to each $\pi^i_c$ in both directions and summed over $i<t$. For part (c), note that $\sum_{h,s,a}q_h(s,a\mid\pi^i_c,\Phat^t_c)(\fhat^t_c-\fst_c)^2(s,a)$ is the value of $\pi^i_c$ under $\Phat^t_c$ for the loss $(\fhat^t_c-\fst_c)^2\in[0,1]$. By the first claim of \cref{cor:valuecom-re} it is at most $3\El^t(\pi^i_c,c)+2H\Dh\brk{\traj{\pi^i_c}{\Pst_c},\traj{\pi^i_c}{\Phat^t_c}}$, and we sum over $i<t$.
\end{proof}

The optimistic $Q$-function is clipped at zero. To handle the clipping we consider trajectories that are stopped when they first visit a given set of pairs.

\begin{definition}[Stopped processes]
\label{def:stopped}
Let $\Zcal\subseteq S\times A$. For a trajectory $\tau$ let $\rho_\Zcal(\tau)=\min\{h\in[H]:(s_h,a_h)\in\Zcal\}$, with $\rho_\Zcal(\tau)=H+1$ if there is no such $h$. For dynamics $P$, the \emph{stopped kernel} $P^\Zcal$ is the history-dependent kernel with $P^\Zcal(\cdot\mid\tau_h)=P(\cdot\mid s_h,a_h)$ if $\rho_\Zcal>h$, and $P^\Zcal(\cdot\mid\tau_h)$ a point mass on a fixed state of $S_{h+1}$ otherwise. We denote by $\traj{\pi}{P,\Zcal}$ the trajectory distribution of $\pi$ with the kernel $P^\Zcal$, and by
\[
    q^\Zcal_h(s,a\mid\pi,P)=\traj{\pi}{P}\brks{(s_h,a_h)=(s,a),\ \rho_\Zcal\ge h}
\]
the probability of reaching $(s,a)$ before or at the stopping time. For a loss function $\ell:S\times A\to[0,1]$, the stopped return is $R^\Zcal_\ell(\tau)=\sum_{h<\rho_\Zcal(\tau)}\ell(s_h,a_h)\in[0,H]$.
\end{definition}

Up to the stopping time, the kernels $P$ and $P^\Zcal$ generate the same process, so $q^\Zcal_h$ and the expectation of $R^\Zcal_\ell$ are the same under both. For $\Zcal=\emptyset$ all the definitions reduce to their unstopped versions.

We first prove the confidence bound for stopped processes. \Cref{lem:conf} is the case $\Zcal=\emptyset$.

\begin{lemma}[Confidence bound for stopped processes]
\label{lem:conf-full}
Let $\pi$ be a policy and $\Zcal\subseteq S\times A$, and let $\PP=\traj{\pi}{\Pst_c,\Zcal}$ and $\widehat\PP=\traj{\pi}{\Phat^t_c,\Zcal}$. Then, for both $P\in\{\Pst_c,\Phat^t_c\}$,
\begin{align}
    H\cdot\TV(\PP,\widehat\PP) &\le \sum_{h}\sum_{(s,a)\notin\Zcal}q^\Zcal_h(s,a\mid\pi,P)\,\bp(s,a)+\frac{56H^2}{\beta_P}\EP,
    \label{eq:conf-tv}
    \\
    H\cdot\Dh(\PP,\widehat\PP) &\le 4\sum_{h}\sum_{(s,a)\notin\Zcal}q^\Zcal_h(s,a\mid\pi,\Pst_c)\,\bp(s,a)+\frac{175H^2}{\beta_P}\EP.
    \label{eq:conf-h}
\end{align}
\end{lemma}

\begin{proof}
We prove \cref{eq:conf-tv} for $P=\Pst_c$ and then \cref{eq:conf-h}. The proof of \cref{eq:conf-tv} for $P=\Phat^t_c$ is identical after exchanging the roles of $\Pst_c$ and $\Phat^t_c$, since the tools that we use are symmetric in the two dynamics.

Let $\Ucal=\{(s,a)\notin\Zcal:1+N(s,a)\le\beta_P/(2H)\}$ be the set of under-explored pairs, and define the dynamics $\Ptil$ by $\Ptil(\cdot\mid s,a)=\Pst_c(\cdot\mid s,a)$ for $(s,a)\in\Ucal$ and $\Ptil(\cdot\mid s,a)=\Phat^t_c(\cdot\mid s,a)$ otherwise. It is used only in the analysis. Let $\widetilde\PP=\traj{\pi}{\Ptil,\Zcal}$ and let $\mathcal{A}_\Ucal=\{\exists h<\rho_\Zcal:(s_h,a_h)\in\Ucal\}$ be the event that the trajectory visits $\Ucal$ before it is stopped. Write
\[
    u=\sum_h\sum_{(s,a)\in\Ucal}q^\Zcal_h(s,a\mid\pi,\Pst_c),
    \qquad
    w=\sum_h\sum_{(s,a)\notin\Ucal\cup\Zcal}\frac{q^\Zcal_h(s,a\mid\pi,\Pst_c)}{1+N(s,a)}.
\]
By the definition of the bonus, $\bp=2H$ on $\Ucal$ and $\bp=\beta_P/(1+N)$ outside $\Ucal\cup\Zcal$, hence
\begin{equation}
    2Hu+\beta_Pw=\sum_h\sum_{(s,a)\notin\Zcal}q^\Zcal_h(s,a\mid\pi,\Pst_c)\,\bp(s,a).
    \label{eq:uw}
\end{equation}

\emph{Step 1: $\widetilde\PP$ versus $\widehat\PP$.} The stopped kernels of $\Ptil$ and $\Phat^t_c$ differ only after a visit to $\Ucal$ that precedes the stopping time. Every trajectory outside $\mathcal{A}_\Ucal$ therefore has the same probability under $\widetilde\PP$ and $\widehat\PP$, so $\widetilde\PP(\mathcal{A}_\Ucal)=\widehat\PP(\mathcal{A}_\Ucal)$ and
\begin{equation}
    \TV(\widetilde\PP,\widehat\PP)\le\widetilde\PP(\mathcal{A}_\Ucal)\le2\PP(\mathcal{A}_\Ucal)+2\Dh(\PP,\widetilde\PP)\le2u+2\Dh(\PP,\widetilde\PP),
    \label{eq:step1}
\end{equation}
where the second inequality is \cref{lem:com-re} for events and the third is a union bound.

\emph{Step 2: $\PP$ versus $\widetilde\PP$.} The stopped kernels of $\Pst_c$ and $\Ptil$ differ only at histories that are not stopped and whose last pair is outside $\Ucal\cup\Zcal$. By \cref{lem:subadd-re} and \cref{clm:three}(a),
\begin{equation}
    \Dh(\PP,\widetilde\PP)\le7\sum_h\sum_{(s,a)\notin\Ucal\cup\Zcal}q^\Zcal_h(s,a\mid\pi,\Pst_c)\,x(s,a)\le14\,\EP\,w.
    \label{eq:step2}
\end{equation}

\emph{The total variation bound.} By the triangle inequality, $\TV\le D_H$, \cref{eq:step1}, and $\Dh\le\sqrt2D_H$,
\begin{align*}
    H\cdot\TV(\PP,\widehat\PP)
    &\le H\cdot D_H(\PP,\widetilde\PP)+2Hu+2H\,\Dh(\PP,\widetilde\PP)
    \le 2Hu+(1+2\sqrt2)H\cdot D_H(\PP,\widetilde\PP)
    \\
    &\le 2Hu+4H\sqrt{14\,\EP\,w}
    \le 2Hu+\beta_Pw+\frac{56H^2}{\beta_P}\EP,
\end{align*}
where the last two steps use \cref{eq:step2} and the AM-GM inequality. \Cref{eq:conf-tv} follows from \cref{eq:uw}.

\emph{The Hellinger bound.} Since $D_H$ is a metric and $\Dh\le2\TV$, \cref{eq:step1} gives
\[
    \Dh(\PP,\widehat\PP)\le2\Dh(\PP,\widetilde\PP)+2\Dh(\widetilde\PP,\widehat\PP)\le8u+10\,\Dh(\PP,\widetilde\PP)\le8u+10\sqrt2\,D_H(\PP,\widetilde\PP).
\]
By \cref{eq:step2} and the AM-GM inequality, $10\sqrt2H\sqrt{14\,\EP\,w}\le4\beta_Pw+\frac{175H^2}{\beta_P}\EP$, and \cref{eq:conf-h} follows from \cref{eq:uw}.
\end{proof}

\begin{lemma}[Restatement of \cref{lem:conf}]
\label{lem:conf-re}
Fix a context $c$, an episode $t\ge2$ and a policy $\pi$, and let $\PP=\traj{\pi}{\Pst_c}$ and $\widehat{\PP}=\traj{\pi}{\Phat^t_c}$. Then, for both $P\in\{\Pst_c,\Phat^t_c\}$,
\begin{align*}
    H\cdot\TV(\PP,\widehat\PP) &\le \sum_{h,s,a}q_h(s,a\mid\pi,P)\,\bpc{t}(s,a) + \frac{56H^2}{\beta_P}\EP^t(c),
    \\
    H\cdot\Dh(\PP,\widehat\PP) &\le 4\sum_{h,s,a}q_h(s,a\mid\pi,\Pst_c)\,\bpc{t}(s,a) + \frac{175H^2}{\beta_P}\EP^t(c).
\end{align*}
\end{lemma}

\begin{proof}
For $\Zcal=\emptyset$ no trajectory is stopped, so $\traj{\pi}{P,\emptyset}=\traj{\pi}{P}$ and $q^\emptyset_h(\cdot\mid\pi,P)=q_h(\cdot\mid\pi,P)$ for all dynamics $P$. The two inequalities are therefore \cref{eq:conf-tv,eq:conf-h} with $\Zcal=\emptyset$.
\end{proof}

\section{Regret Analysis of OVI-CMDP}
\label{app:ub}

This section proves \cref{thm:ovi}. The statements are ordered as the proof uses them: optimism and approximation, the sum of the bonuses, and the regret bound. We keep the convention and the shorthand of \cref{app:conf}: unless stated otherwise, a context $c$ and an episode $t\ge2$ are fixed. We also write $\lhat=\fhat^t_c-\bl-\bp$, and recall that $\Delta^t_\ell(c)=\brk{H+3\El^t(c)+2H\EP}/(4\beta_\ell)$. Except for \cref{lem:opt-re,lem:approx-re,thm:ovi-re}, the statements of this section hold for both OVI-CMDP and OPO-CMDP, since they only use the definitions of the counts and of the bonuses.

\subsection{Optimism and Approximation}

The next lemma is used to control the clipping of $\Qhat$ at zero in the approximation term.

\begin{lemma}[Restatement of \cref{lem:clip}]
\label{lem:clip-re}
Let $\pi$ be a policy, $P$ a dynamics, and $z_h:S_h\times A\to[0,1]$. Suppose that $Y_h:S_h\to[0,1]$ satisfy $Y_{H+1}\equiv0$ and $Y_h(s)\le\E_{a\sim\pi(\cdot\mid s)}\brks{z_h(s,a)+PY_{h+1}(s,a)}$ for all $h$ and $s$. Then
\[
    Y_1(s_1)\le 3\,\E_{\pi,P}\Big[\min\Big\{1,\sum_{h=1}^{H}z_h(s_h,a_h)\Big\}\Big].
\]
\end{lemma}

\begin{proof}
Let $(s_h,a_h)_{h}$ be generated by $\pi$ and $P$, and let $\mathcal{G}_h$ be the $\sigma$-algebra generated by $(s_1,a_1,\ldots,s_{h-1},a_{h-1},s_h)$. Define $Z_h=\sum_{h'<h}z_{h'}(s_{h'},a_{h'})$ and $X_h=Y_h(s_h)+Z_h$ for $h\in[H+1]$. By the assumption on $Y$, $\E[X_{h+1}\mid\mathcal{G}_h]\ge X_h$, so $(X_h)_h$ is a submartingale. Let $\rho=\min\brk{\{h\in[H]:Z_h\ge1\}\cup\{H+1\}}$, which is a stopping time. By optional stopping, $Y_1(s_1)=X_1\le\E[X_\rho]$, and it remains to show that $X_\rho\le3\min\{1,Z_{H+1}\}$ pointwise.

If $\rho\le H$, then $Z_{H+1}\ge Z_\rho\ge1$, while $Z_{\rho-1}<1$, $z_{\rho-1}\le1$ and $Y_\rho\le1$ give $X_\rho<3$. If $\rho=H+1$, then $X_\rho=Z_{H+1}$ since $Y_{H+1}\equiv0$, and $Z_{H+1}=Z_H+z_H<2$; hence $X_\rho=\min\{1,Z_{H+1}\}$ if $Z_{H+1}\le1$ and $X_\rho<2\min\{1,Z_{H+1}\}$ otherwise.
\end{proof}

The next lemma bounds the error of the estimated losses along a stopped trajectory.

\begin{lemma}[Loss estimation error]
\label{lem:loss-err}
For every $h\in[H]$ and $(s,a)\in S_h\times A$,
\begin{equation}
    \abs{\fhat^t_c(s,a)-\fst_c(s,a)}\le\bl(s,a)+\frac{1+N(s,a)}{4\beta_\ell}\brk{\fhat^t_c(s,a)-\fst_c(s,a)}^2.
    \label{eq:loss-amgm}
\end{equation}
Consequently, for every policy $\pi$, set $\Zcal\subseteq S\times A$ and $P\in\{\Pst_c,\Phat^t_c\}$,
\begin{equation}
    \E_{\pi,P}\Big[\sum_{h<\rho_\Zcal}\abs{\fhat^t_c-\fst_c}(s_h,a_h)\Big]\le\E_{\pi,P}\Big[\sum_{h<\rho_\Zcal}\bl(s_h,a_h)\Big]+\Delta^t_\ell(c).
    \label{eq:loss-err}
\end{equation}
\end{lemma}

\begin{proof}
Recall that $\fhat^t_c,\fst_c\in[0,1]$. If $\beta_\ell/(1+N(s,a))\ge1$ then $\bl(s,a)=1$ and \cref{eq:loss-amgm} holds. Otherwise $\bl(s,a)=\beta_\ell/(1+N(s,a))$, and \cref{eq:loss-amgm} is the AM-GM inequality. For \cref{eq:loss-err}, we take the expectation of \cref{eq:loss-amgm} along the stopped trajectory. The expectation of its last term is
\[
    \frac{1}{4\beta_\ell}\sum_{h}\sum_{(s,a)\notin\Zcal}q^\Zcal_h(s,a\mid\pi,P)\brk{1+N(s,a)}\brk{\fhat^t_c(s,a)-\fst_c(s,a)}^2\le\frac{H+3\El^t(c)+2H(\EP-1)}{4\beta_\ell}\le\Delta^t_\ell(c),
\]
where the first inequality uses $\sum_{s,a}q^\Zcal_h(s,a\mid\pi,P)\le1$, $q^\Zcal_h\le1$ and \cref{clm:three}(c).
\end{proof}

\begin{lemma}[Restatement of \cref{lem:opt}]
\label{lem:opt-re}
For every context $c$ and episode $t\ge2$,
\[
    \Vhat^t_c(s_1)-V^{\pist_c}_c(s_1) \le \Delta^t_\ell(c) + \frac{56H^2}{\beta_P}\EP^t(c).
\]
\end{lemma}

\begin{proof}
Let $\Zcal=\{(s,a):\Qhat^t_{c,h}(s,a)=0\}$ and $\pi=\pist_c$. For $(s,a)\in\Zcal$ we have $\Qhat^t_{c,h}(s,a)=0$, and for $(s,a)\notin\Zcal$ the maximum in the definition of $\Qhat$ is attained by its second argument, so $\Qhat^t_{c,h}(s,a)=\lhat(s,a)+\Phat^t_c\Vhat^t_{c,h+1}(s,a)$. Since $\Vhat^t_{c,h}(s)=\min_a\Qhat^t_{c,h}(s,a)\le\E_{a\sim\pi(\cdot\mid s)}[\Qhat^t_{c,h}(s,a)]$, unrolling over the layers gives
\[
    \Vhat^t_c(s_1)\le\E_{\pi,\Phat^t_c}\Big[\sum_{h<\rho_\Zcal}\lhat(s_h,a_h)\Big]
    =\E_{\pi,\Phat^t_c}\Big[\sum_{h<\rho_\Zcal}\brk{\fhat^t_c-\fst_c-\bl}(s_h,a_h)\Big]+\E_{\pi,\Phat^t_c}\Big[\sum_{h<\rho_\Zcal}\brk{\fst_c-\bp}(s_h,a_h)\Big].
\]
By \cref{eq:loss-err}, the first expectation is at most $\Delta^t_\ell(c)$. For the second, the stopped return $R^\Zcal_{\fst_c}$ takes values in $[0,H]$, so by \cref{eq:conf-tv} with $P=\Phat^t_c$, where $\PP$ and $\widehat\PP$ are the stopped trajectory distributions of \cref{lem:conf-full},
\[
    \E_{\pi,\Phat^t_c}\brks{R^\Zcal_{\fst_c}}-\E_{\pi,\Pst_c}\brks{R^\Zcal_{\fst_c}}\le H\cdot\TV(\PP,\widehat\PP)\le\E_{\pi,\Phat^t_c}\Big[\sum_{h<\rho_\Zcal}\bp(s_h,a_h)\Big]+\frac{56H^2}{\beta_P}\EP.
\]
The bonus terms cancel. Finally $\E_{\pi,\Pst_c}[R^\Zcal_{\fst_c}]\le V^{\pist_c}_c(s_1)$ because the losses are nonnegative.
\end{proof}

We prove the approximation bound in a form that also covers OPO-CMDP.

\begin{lemma}[Approximation, general form]
\label{lem:approx-full}
Let $\pi$ be a policy and suppose that $\Vhat_h(s)=\E_{a\sim\pi(\cdot\mid s)}[\Qhat_h(s,a)]$ and $\Qhat_h(s,a)=\max\{0,\lhat(s,a)+\Phat^t_c\Vhat_{h+1}(s,a)\}$ for all $h,s,a$, with $\Vhat_{H+1}\equiv0$. Then
\[
    V^{\pi}_c(s_1)-\Vhat(s_1)\le\E_{\pi,\Pst_c}\Big[\sum_{h=1}^{H}\brk{18\,\bl+34\,\bp}(s_h,a_h)\Big]+9\Delta^t_\ell(c)+\frac{1106H^2}{\beta_P}\EP.
\]
\end{lemma}

The assumptions hold for OPO-CMDP by the definition of its policy evaluation. We verify them for OVI-CMDP in \cref{lem:approx-re}.

\begin{proof}
Let $\PP=\traj{\pi}{\Pst_c}$, $\widehat\PP=\traj{\pi}{\Phat^t_c}$, and let $V'_h=V^\pi_{\Phat^t_c,\fst_c,h}$ and $Q'_h=Q^\pi_{\Phat^t_c,\fst_c,h}$ be the value function and the $Q$-function of $\pi$ under the dynamics $\Phat^t_c$ and the true loss $\fst_c$. We write $V^{\pi}_c(s_1)-\Vhat(s_1)=\text{(I)}+\text{(II)}$ with $\text{(I)}=V^\pi_c(s_1)-V'(s_1)$ and $\text{(II)}=V'(s_1)-\Vhat(s_1)$.

\emph{Term (I).} The return of $\fst_c$ lies in $[0,H]$, so by \cref{lem:conf-re} with $P=\Pst_c$,
\[
    \text{(I)}\le H\cdot\TV(\PP,\widehat\PP)\le\E_{\pi,\Pst_c}\Big[\sum_{h}\bp(s_h,a_h)\Big]+\frac{56H^2}{\beta_P}\EP.
\]

\emph{Term (II).} For $h\in[H]$ and $(s,a)\in S_h\times A$ let
\[
    g(s,a)=\abs{\fst_c(s,a)-\fhat^t_c(s,a)}+\bl(s,a)+\bp(s,a),
\]
and for $h\in[H+1]$ and $s\in S_h$ let
\[
    W_h(s)=\max\brc{0,\ V'_h(s)-\Vhat_h(s)}.
\]
The function $W_h$ is the positive part of the gap between the two value functions at layer $h$. It takes values in $[0,H]$, it satisfies $W_{H+1}\equiv0$, and $\text{(II)}=V'(s_1)-\Vhat(s_1)\le W_1(s_1)$. For every $(s,a)\in S_h\times A$, since $\Qhat_h\ge0$, $Q'_h\le H$ and $\Qhat_h\ge\lhat+\Phat^t_c\Vhat_{h+1}$,
\[
    Q'_h(s,a)-\Qhat_h(s,a)\le\min\brc{H,\ g(s,a)+\Phat^t_cW_{h+1}(s,a)}\le\min\{H,g(s,a)\}+\Phat^t_cW_{h+1}(s,a).
\]
Taking the expectation over $a\sim\pi(\cdot\mid s)$ shows that $Y_h=W_h/H$ and $z_h=\min\{1,g/H\}$ satisfy the assumptions of \cref{lem:clip-re} with the dynamics $\Phat^t_c$. Let
\[
    R(\tau)=\min\Big\{H,\ \sum_{h=1}^{H}g(s_h,a_h)\Big\}\in[0,H]
\]
be the clipped sum of $g$ along a trajectory $\tau$. By \cref{lem:clip-re}, and then by \cref{lem:com-re} with $R_{\max}=H$,
\[
    \text{(II)}\le W_1(s_1)\le3\,\E_{\pi,\Phat^t_c}[R]\le9\,\E_{\pi,\Pst_c}[R]+6H\,\Dh(\PP,\widehat\PP).
\]
We bound $\E_{\pi,\Pst_c}[R]\le\E_{\pi,\Pst_c}[\sum_hg(s_h,a_h)]$, apply \cref{eq:loss-err} with $\Zcal=\emptyset$ and $P=\Pst_c$ to the loss error, and apply \cref{eq:conf-h} to the last term:
\[
    \text{(II)}\le\E_{\pi,\Pst_c}\Big[\sum_h\brk{18\,\bl+9\,\bp+24\,\bp}(s_h,a_h)\Big]+9\Delta^t_\ell(c)+\frac{1050H^2}{\beta_P}\EP.
\]
Adding the bound on (I) completes the proof.
\end{proof}

\begin{lemma}[Restatement of \cref{lem:approx}]
\label{lem:approx-re}
For every context $c$ and episode $t\ge2$,
\[
    V^{\pi^t_c}_c(s_1)-\Vhat^t_c(s_1) \le \E_{\pi^t_c,\Pst_c}\Big[\sum_{h=1}^{H}\brk{18\,\blc{t}+34\,\bpc{t}}(s_h,a_h)\Big] + 9\Delta^t_\ell(c) + \frac{1106H^2}{\beta_P}\EP^t(c).
\]
\end{lemma}

\begin{proof}
The policy $\pi^t_c$ is greedy with respect to $\Qhat^t_c$, so $\Vhat^t_{c,h}(s)=\min_{a}\Qhat^t_{c,h}(s,a)=\E_{a\sim\pi^t_c(\cdot\mid s)}[\Qhat^t_{c,h}(s,a)]$, and $\Qhat^t_{c,h}(s,a)=\max\{0,\lhat(s,a)+\Phat^t_c\Vhat^t_{c,h+1}(s,a)\}$ by the definition of $\Qhat$ in \cref{alg:ovi}. The assumptions of \cref{lem:approx-full} therefore hold with $\pi=\pi^t_c$ and $\Vhat=\Vhat^t_c$, and its conclusion is the claim.
\end{proof}

\subsection{Sum of the Bonuses}

The proof of the next lemma follows the structure of the bonus bound of \citet[Section 4.2]{levy2026near}. It fixes a context, keeps the episodes in which the dynamics of this context are well approximated, and compares the counterfactual counts with the true counts. The comparison uses \cref{clm:three}(b), which has no dependence on $H$, in place of the per-step change of measure.

\begin{lemma}[Restatement of \cref{lem:bonus}]
\label{lem:bonus-re}
Let $\gamma=\frac14\min\{\beta_\ell,\beta_P/(2H)\}$. For every context $c$ and $\beta\in\{\beta_\ell,\beta_P\}$ with the corresponding bonus $b^t_c\in\{\blc{t},\bpc{t}\}$,
\[
    \sum_{t=2}^{T}\ind\brks{\EP^t(c)\le1+\gamma}\,\E_{\pi^t_c,\Pst_c}\Big[\sum_{h=1}^{H}b^t_c(s_h,a_h)\Big] \le 8\beta\abs{S}\abs{A}\log(T+1).
\]
\end{lemma}

\begin{proof}
Fix $c$ and an episode $t\ge2$ with $\EP^t(c)\le1+\gamma$, and a pair $(s,a)\in S_h\times A$. We claim that $\bl\le4\beta_\ell/(1+N^\star)$ and $\bp\le4\beta_P/(1+N^\star)$ at $(s,a)$. If $1+N^\star(s,a)\le4\gamma$, then by the choice of $\gamma$ we have $1+N^\star\le\beta_\ell$ and $1+N^\star\le\beta_P/(2H)$, so $\bl\le1\le\beta_\ell/(1+N^\star)$ and $\bp\le2H\le\beta_P/(1+N^\star)$. Otherwise, \cref{clm:three}(b) gives $N^\star\le2N+2\gamma$, and since $2\gamma<\frac12(1+N^\star)$,
\[
    1+N\ge\frac12\brk{1+N^\star-2\gamma}\ge\frac14\brk{1+N^\star},
\]
which implies the claim by the definition of the bonuses. Therefore, for $b^t_c\in\{\blc{t},\bpc{t}\}$ with the corresponding $\beta$,
\[
    \sum_{t=2}^{T}\ind\brks{\EP^t(c)\le1+\gamma}\sum_{h,s,a}q_h(s,a\mid\pi^t_c,\Pst_c)\,b^t_c(s,a)\le4\beta\sum_{h,s,a}\sum_{t=1}^{T}\frac{q_h(s,a\mid\pi^t_c,\Pst_c)}{1+\sum_{i<t}q_h(s,a\mid\pi^i_c,\Pst_c)}\le8\beta\abs{S}\abs{A}\log(T+1),
\]
where the last inequality is \cref{lem:logsum} applied to each pair.
\end{proof}

\subsection{The Regret Bound}

\begin{theorem}[Restatement of \cref{thm:ovi}]
\label{thm:ovi-re}
Let $\delta\in(0,1)$, $\LF=68H\log(8T^3\abs{\Fcal}/\delta)$ and $\LP=2\log(4T\abs{\Pcal}/\delta)$.
Run OVI-CMDP (\cref{alg:ovi}) with the parameters
\[
    \beta_\ell=\sqrt{\frac{T(\LF+H\LP)}{\abs{S}\abs{A}\log(T+1)}},
    \qquad
    \beta_P=H\sqrt{\frac{T(1+\LP)}{\abs{S}\abs{A}\log(T+1)}}.
\]
Then, with probability at least $1-\delta$,
\[
    R_T \le O\Big(H\sqrt{T\abs{S}\abs{A}\log(T+1)\log(T\abs{\Pcal}/\delta)} + \sqrt{TH\abs{S}\abs{A}\log(T+1)\log(T\abs{\Fcal}\abs{\Pcal}/\delta)}\Big).
\]
\end{theorem}

\begin{proof}
The policy $\pi^t$ is determined by the history before episode $t$, so \cref{cor:lsr}, \cref{lem:mle-re} and \cref{lem:azuma} apply. We condition on the event that \cref{cor:lsr} and \cref{lem:mle-re} hold with $\delta/4$ each, which implies that for all $t\ge2$,
\begin{equation}
    \E_c\brks{\El^t(c)}\le\LF,\qquad\E_c\brks{\EP^t(c)}\le1+\LP,\qquad\E_c\brks{\Delta^t_\ell(c)}\le\frac{3H+3\LF+2H\LP}{4\beta_\ell}.
    \label{eq:good}
\end{equation}
Fix $t\ge2$ and a context $c$, and let $\mathcal{A}^t_c=\{\EP^t(c)>1+\gamma\}$ with $\gamma$ as in \cref{lem:bonus-re}. This event plays the role of the event of \citet{levy2026near} that the dynamics of $c$ are poorly approximated. If $\mathcal{A}^t_c$ holds we bound the regret of the episode by $H$. Otherwise, by \cref{lem:opt-re,lem:approx-re},
\[
    V^{\pi^t_c}_c(s_1)-V^{\pist_c}_c(s_1)\le\E_{\pi^t_c,\Pst_c}\Big[\sum_h\brk{18\,\blc{t}+34\,\bpc{t}}(s_h,a_h)\Big]+10\Delta^t_\ell(c)+\frac{1162H^2}{\beta_P}\EP^t(c).
\]
By Markov's inequality, $\E_c[\ind[\mathcal{A}^t_c]]\le\LP/\gamma\le\LP\brk{4/\beta_\ell+8H/\beta_P}$. Summing over $t$, bounding the first episode by $H$, taking the expectation over $c$, and using \cref{lem:bonus-re,eq:good},
\begin{align*}
    \Rbar_T
    &\le H+TH\LP\brk{\frac{4}{\beta_\ell}+\frac{8H}{\beta_P}}+\brk{144\beta_\ell+272\beta_P}\abs{S}\abs{A}\log(T+1)
    \\
    &\quad+\frac{10T(3H+3\LF+2H\LP)}{4\beta_\ell}+\frac{1162TH^2(1+\LP)}{\beta_P}
    \\
    &\le H+\brk{144\beta_\ell+272\beta_P}\abs{S}\abs{A}\log(T+1)+\frac{18T(\LF+H\LP)}{\beta_\ell}+\frac{1170TH^2(1+\LP)}{\beta_P},
\end{align*}
where the second inequality uses $H\le\LF$. Substituting $\beta_\ell$ and $\beta_P$,
\[
    \Rbar_T\le H+162\sqrt{T\abs{S}\abs{A}\log(T+1)(\LF+H\LP)}+1442H\sqrt{T\abs{S}\abs{A}\log(T+1)(1+\LP)}.
\]
By \cref{lem:azuma}, with probability at least $1-\delta/4$, $R_T\le\Rbar_T+2H\sqrt{2T\log(8/\delta)}$. A union bound over the three events and the definitions of $\LF,\LP$ give the theorem.
\end{proof}

\section{Regret Analysis of OPO-CMDP}
\label{app:po}

This section proves \cref{thm:po}. We use the notation of \cref{app:ub}. In OPO-CMDP, $\Vhat^t_{c,h}(s)=\langle\pi^t_c(\cdot\mid s),\Qhat^t_{c,h}(s,\cdot)\rangle$ and $\Qhat^t_{c,h}(s,a)=\max\{0,\lhat(s,a)+\Phat^t_c\Vhat^t_{c,h+1}(s,a)\}$ with $\lhat=\fhat^t_c-\bl-\bp$. Indeed, with the tuning parameters $2\beta_\ell$ and $\beta_P/H$ of \cref{thm:po}, the bonus of \citet[Algorithm 1 and Equation (2)]{levy2026near} is $\min\{1,\beta_\ell/(1+N)\}+2H\min\{1,\beta_P/(2H(1+N))\}=\bl+\bp$. We use the regret decomposition of \citet[Section 4.1]{levy2026near} and keep its labels. For every context $c$ and episode $t$,
\begin{equation}
    V^{\pi^t_c}_c(s_1)-V^{\pist_c}_c(s_1)
    = \underbrace{V^{\pi^t_c}_c(s_1)-\Vhat^t_c(s_1)}_{\text{(i)}_t}
    +\underbrace{\Vhat^t_c(s_1)-V^{\pist_c}_c(s_1)}_{\text{(ii)}_t},
    \label{eq:po-decomp}
\end{equation}
where $\text{(i)}_t$ is the approximation term and $\text{(ii)}_t$ is the optimism term. By the extended value difference lemma \citep[Lemma 1]{shani2020optimistic}, the optimism term splits further into
\begin{equation}
    \text{(ii)}_t
    = \underbrace{\sum_{h=1}^{H}\E_{\pist_c,\Pst_c}\brks{\langle\Qhat^t_{c,h}(s_h,\cdot),\pi^t_c(\cdot\mid s_h)-\pist_c(\cdot\mid s_h)\rangle}}_{\text{(iii)}_t}
    +\underbrace{\sum_{h=1}^{H}\E_{\pist_c,\Pst_c}\brks{\xi^t_{c,h}(s_h,a_h)}}_{\text{(iv)}_t},
    \label{eq:po-split}
\end{equation}
where $\xi^t_{c,h}=\Qhat^t_{c,h}-\fst_c-\Pst_c\Vhat^t_{c,h+1}$. Hence the regret of the episode is $\text{(i)}_t+\text{(iii)}_t+\text{(iv)}_t$. The term $\text{(i)}_t$ is covered by \cref{lem:approx-full}, and $\text{(iii)}_t$ is the regret of OMD. The next lemma bounds $\text{(iv)}_t$.

\begin{lemma}[Bound on term (iv)]
\label{lem:po-iv}
For every context $c$ and episode $t\ge2$, $\ \text{(iv)}_t\le\Delta^t_\ell(c)+\dfrac{H^3}{2\beta_P}\EP^t(c)$.
\end{lemma}

\begin{proof}
Fix $h$ and $(s,a)\in S_h\times A$. We show that
\begin{equation}
    \xi^t_{c,h}(s,a)\le\frac{1+N(s,a)}{4\beta_\ell}\brk{\fhat^t_c(s,a)-\fst_c(s,a)}^2+\frac{H^2}{2\beta_P}\EP.
    \label{eq:xi}
\end{equation}
If $\Qhat^t_{c,h}(s,a)=0$ then $\xi^t_{c,h}(s,a)\le0$ and \cref{eq:xi} holds. Otherwise $\Qhat^t_{c,h}(s,a)=\lhat(s,a)+\Phat^t_c\Vhat^t_{c,h+1}(s,a)$, and since $\Vhat^t_{c,h+1}\in[0,H]$ and $\TV\le D_H$,
\begin{align*}
    \xi^t_{c,h}(s,a)&=\brk{\fhat^t_c-\fst_c-\bl}(s,a)+\brk{\Phat^t_c-\Pst_c}\Vhat^t_{c,h+1}(s,a)-\bp(s,a)
    \\
    &\le\brk{\abs{\fhat^t_c-\fst_c}-\bl}(s,a)+H\sqrt{x(s,a)}-\bp(s,a).
\end{align*}
The first difference is at most the first term of \cref{eq:xi} by \cref{eq:loss-amgm}. For the second, if $1+N(s,a)\le\beta_P/(2H)$ then $\bp(s,a)=2H\ge H\sqrt{x(s,a)}$ because $x\le2$. Otherwise $\bp(s,a)=\beta_P/(1+N(s,a))$, and by \cref{clm:three}(a) and the AM-GM inequality,
\[
    H\sqrt{x(s,a)}\le H\sqrt{\frac{2\EP}{1+N(s,a)}}\le\frac{\beta_P}{1+N(s,a)}+\frac{H^2}{2\beta_P}\EP.
\]
This proves \cref{eq:xi}. Summing \cref{eq:xi} over the $H$ steps with the weights $q_h(s,a\mid\pist_c,\Pst_c)$, and bounding the first term as in the proof of \cref{lem:loss-err}, gives the lemma.
\end{proof}

The second term of \cref{eq:xi} is paid at each of the $H$ steps. This is the only place where the proof loses a factor of $\sqrt H$ relative to \cref{thm:ovi}.

\begin{theorem}[Restatement of \cref{thm:po}]
\label{thm:po-re}
Let $\delta\in(0,1)$, let $\LF,\LP$ and $\beta_\ell$ be as in \cref{thm:ovi}, and let
\[
    \beta_P=H^{3/2}\sqrt{\frac{T(1+\LP)}{\abs{S}\abs{A}\log(T+1)}}.
\]
Run OPO-CMDP \citep[Algorithm 1]{levy2026near} with the learning rate $\eta=\sqrt{2\log\abs{A}/(H^2T)}$ and with the tuning parameters $2\beta_\ell$ and $\beta_P/H$, for which its bonus is the sum of the two bonuses of \cref{eq:bonus}.
Then, with probability at least $1-\delta$,
\[
    R_T \le O\Big(H^{3/2}\sqrt{T\abs{S}\abs{A}\log(T+1)\log(T\abs{\Pcal}/\delta)} + \sqrt{TH\abs{S}\abs{A}\log(T+1)\log(T\abs{\Fcal}\abs{\Pcal}/\delta)}\Big).
\]
\end{theorem}

\begin{proof}
The policies of OPO-CMDP are determined by the history, so we condition on the same events as in the proof of \cref{thm:ovi-re}, and \cref{eq:good} holds. We bound the regret of the first episode by $H$, and sum \cref{eq:po-decomp,eq:po-split} over $t\ge2$.

\emph{Term (iii).} The optimistic $Q$-functions take values in $[0,H]$, so by \citet[Lemma A.2]{levy2026near}, for $\eta=\sqrt{2\log\abs{A}/(H^2T)}$ we have $\sum_{t=1}^{T}\E_c[\text{(iii)}_t]\le\sqrt{2H^4T\log\abs{A}}$. Since $\text{(iii)}_1\ge-H^2$, the sum over $t\ge2$ is at most $H^2\sqrt{2T\log\abs{A}}+H^2$.

\emph{Term (i).} Let $\mathcal{A}^t_c=\{\EP^t(c)>1+\gamma\}$ as in the proof of \cref{thm:ovi-re}. On $\mathcal{A}^t_c$ we use $\text{(i)}_t\le H$, and otherwise \cref{lem:approx-full}, which applies to OPO-CMDP. With \cref{lem:bonus-re} and Markov's inequality,
\[
    \sum_{t=2}^{T}\E_c[\text{(i)}_t]\le TH\LP\brk{\frac{4}{\beta_\ell}+\frac{8H}{\beta_P}}+\brk{144\beta_\ell+272\beta_P}\abs{S}\abs{A}\log(T+1)+\sum_{t=2}^{T}\E_c\brks{9\Delta^t_\ell(c)+\frac{1106H^2}{\beta_P}\EP^t(c)}.
\]

\emph{Term (iv).} By \cref{lem:po-iv}, $\sum_{t=2}^{T}\E_c[\text{(iv)}_t]\le\sum_{t=2}^{T}\E_c\brks{\Delta^t_\ell(c)+\frac{H^3}{2\beta_P}\EP^t(c)}$.

Combining the three terms with \cref{eq:good}, exactly as in the proof of \cref{thm:ovi-re},
\begin{align*}
    \Rbar_T\le{}& H+H^2+H^2\sqrt{2T\log\abs{A}}+\brk{144\beta_\ell+272\beta_P}\abs{S}\abs{A}\log(T+1)
    \\
    & +\frac{18T(\LF+H\LP)}{\beta_\ell}+\frac{1114TH^2(1+\LP)}{\beta_P}+\frac{TH^3(1+\LP)}{2\beta_P}.
\end{align*}
Substituting $\beta_\ell$ and $\beta_P=H^{3/2}\sqrt{T(1+\LP)/(\abs{S}\abs{A}\log(T+1))}$,
\[
    \Rbar_T\le H+H^2+H^2\sqrt{2T\log\abs{A}}+162\sqrt{T\abs{S}\abs{A}\log(T+1)(\LF+H\LP)}+1387H^{3/2}\sqrt{T\abs{S}\abs{A}\log(T+1)(1+\LP)}.
\]
Every layer contains at least one state, so $\abs{S}\ge H+1$, and $\log\abs{A}\le\abs{A}$.
Hence $H+H^2+H^2\sqrt{2T\log\abs{A}}\le4H^{3/2}\sqrt{T\abs{S}\abs{A}}$, which is of the order of the last term.
The theorem follows from \cref{lem:azuma} and a union bound.
\end{proof}

\section{Lower Bound Proof}
\label{app:lb}

This section proves \cref{thm:lb,cor:tight}.
The proof uses two families of hard instances.
Every instance consists of a loss phase and a dynamics phase, and the two families share the dynamics phase and differ in the loss phase.
The proof has four steps, and the subsections follow them in order.
First, we construct the first family (\cref{app:lb-construction}).
Second, we show that on this family the regret of an episode is the sum of the regrets of its two phases, and lower bound each phase by a needle argument (\cref{app:probe}).
This gives \cref{prop:probe}, whose loss term scales with $\sqrt{\abs{A}}$.
Third, we construct the second family, whose loss phase is analyzed by a coupling argument (\cref{app:block}).
This gives \cref{prop:block}, whose loss term scales with $\sqrt{H}$.
Fourth, the theorem chooses between the two families according to its parameters, and the corollary follows from it and from \cref{thm:ovi} (\cref{app:lb-proof}).
The propositions have separate size parameters for the two phases, and the theorem sets all of them through a single parameter $W$.
\Cref{app:product} treats product classes.

Throughout this section, $H\ge8$, $\abs{A}\ge2$, $H_\ell=\lfloor H/2\rfloor$ and $H_P=H-H_\ell$. Since $H\ge8$, both $H_\ell$ and $H_P$ are at least $4$.

\subsection{The First Family: Construction}
\label{app:lb-construction}

In this subsection and in \cref{app:probe}, $1\le W_\ell,W_P\le\abs{A}^{\lfloor H/8\rfloor}$, $N_\Fcal\ge W_\ell\abs{A}$ and $N_\Pcal\ge W_P\abs{A}$ are integers.
The integers $W_\ell$ and $W_P$ are the numbers of bandit states in the two phases, and $N_\Fcal$ and $N_\Pcal$ bound the sizes of the two classes.

\begin{figure}[!ht]
\centering
\begin{tikzpicture}[x=0.96cm,y=1cm,>=stealth,
    st/.style={draw,rounded corners=2.5pt,inner sep=1.5pt,minimum height=5.6mm,minimum width=8mm,font=\scriptsize,fill=white},
    ann/.style={font=\scriptsize,inner sep=1pt,align=center},
    mv/.style={->,semithick},
    alt/.style={->,densely dashed,gray},
    good/.style={->,very thick,blue!75!black}]
  \node[st] (s1) at (0,0.2) {$s_1$};
  \draw[fill=gray!15] (0.55,0.2) -- (1.5,1.4) -- (1.5,-1.0) -- cycle;
  \node[ann] at (1.15,0.2) {tree};
  \draw[semithick] (s1) -- (0.55,0.2);
  \node[st] (u1) at (2.6,1.2) {$u_1$};
  \node[st] (um) at (2.6,0.2) {$u_m$};
  \node[st] (uW) at (2.6,-0.8) {$u_{W_\ell}$};
  \node[ann] at (2.6,0.76) {$\vdots$};
  \node[ann] at (2.6,-0.24) {$\vdots$};
  \draw[mv] (1.5,1.2) -- (u1);
  \draw[mv] (1.5,0.2) -- (um);
  \draw[mv] (1.5,-0.8) -- (uW);
  \node[st] (n1) at (5.0,0.2) {$n_{d_\ell+2}$};
  \node[ann] (nd) at (6.1,0.2) {$\cdots$};
  \node[st] (nH) at (7.0,0.2) {$n_{H_\ell}$};
  \node[st] (r) at (8.2,0.2) {$r$};
  \draw[alt] (u1) -- (n1);
  \draw[alt] (uW) -- (n1);
  \draw[good] (um) -- (n1);
  \draw[mv] (n1) -- (nd);
  \draw[mv] (nd) -- (nH);
  \draw[mv] (nH) -- (r);
  \node[ann,blue!75!black] at (3.75,0.47) {$\tfrac12-\epsilon_\ell$};
  \node[ann] at (4.0,1.05) {$\tfrac12$};
  \node[ann] at (4.0,-0.65) {$\tfrac12$};
  \node[ann] at (2.6,1.9) {bandit states};
  \node[ann] at (6.0,-0.45) {neutral chain, loss $0$};
  \draw[fill=gray!15] (8.75,0.2) -- (9.7,1.4) -- (9.7,-1.0) -- cycle;
  \node[ann] at (9.35,0.2) {tree};
  \draw[semithick] (r) -- (8.75,0.2);
  \node[st] (w1) at (10.8,1.2) {$w_1$};
  \node[st] (wm) at (10.8,0.2) {$w_m$};
  \node[st] (wW) at (10.8,-0.8) {$w_{W_P}$};
  \node[ann] at (10.8,0.76) {$\vdots$};
  \node[ann] at (10.8,-0.24) {$\vdots$};
  \draw[mv] (9.7,1.2) -- (w1);
  \draw[mv] (9.7,0.2) -- (wm);
  \draw[mv] (9.7,-0.8) -- (wW);
  \node[st] (g1) at (13.2,1.2) {$g_{d_P+2}$};
  \node[ann] (gd) at (14.3,1.2) {$\cdots$};
  \node[st] (gH) at (15.2,1.2) {$g_{H_P}$};
  \node[st] (b1) at (13.2,-0.8) {$b_{d_P+2}$};
  \node[ann] (bd) at (14.3,-0.8) {$\cdots$};
  \node[st] (bH) at (15.2,-0.8) {$b_{H_P}$};
  \node[st] (sT) at (16.5,0.2) {$s_{H+1}$};
  \draw[alt] (w1) -- (g1);
  \draw[alt] (w1) -- (b1);
  \draw[alt] (wW) -- (g1);
  \draw[alt] (wW) -- (b1);
  \draw[good] (wm) -- (g1);
  \draw[good] (wm) -- (b1);
  \draw[mv] (g1) -- (gd);
  \draw[mv] (gd) -- (gH);
  \draw[mv] (b1) -- (bd);
  \draw[mv] (bd) -- (bH);
  \draw[mv] (gH) -- (sT);
  \draw[mv] (bH) -- (sT);
  \node[ann,blue!75!black,anchor=west,fill=white] at (12.0,0.45) {$\tfrac12+\epsilon_P$};
  \node[ann,blue!75!black,anchor=west,fill=white] at (12.0,-0.05) {$\tfrac12-\epsilon_P$};
  \node[ann] at (10.8,1.9) {bandit states};
  \node[ann] at (14.2,1.75) {loss $0$ in each of the $\bar H$ steps};
  \node[ann] at (14.2,-1.35) {loss $1$ in each of the $\bar H$ steps};
  \draw[decorate,decoration={brace,amplitude=4pt}] (-0.42,2.3) -- (7.75,2.3) node[ann,midway,above=5pt] {loss phase, layers $1,\ldots,H_\ell$: known dynamics, one hidden good arm};
  \draw[decorate,decoration={brace,amplitude=4pt}] (8.0,2.3) -- (17.0,2.3) node[ann,midway,above=5pt] {dynamics phase, layers $H_\ell+1,\ldots,H+1$: known losses, one hidden good arm};
  \draw[good] (-0.35,-1.75) -- (0.45,-1.75);
  \node[ann,anchor=west] at (0.55,-1.75) {the good arm of the context};
  \draw[alt] (4.6,-1.75) -- (5.4,-1.75);
  \node[ann,anchor=west] at (5.5,-1.75) {the other arms};
  \draw[mv] (8.0,-1.75) -- (8.8,-1.75);
  \node[ann,anchor=west] at (8.9,-1.75) {every action};
\end{tikzpicture}
\caption{The first family, for a fixed context. An episode moves from left to right through the two phases, which meet at the state $r$. In each phase a tree with known deterministic transitions leads to one layer of bandit states, and a pair of a bandit state and an action is an arm. Loss phase: the loss of every arm has mean $\frac12$, except for the good arm, whose mean is smaller by the gap $\epsilon_\ell$. Every arm then leads to the neutral chain. Dynamics phase: every arm leads to the absorbing chain $g$ or to the absorbing chain $b$ with probability $\frac12$ each, except for the good arm, which is biased towards $g$ by the gap $\epsilon_P$. Each chain has $\bar H\ge H/4$ states. The good arms are unknown and depend on the context. For readability, only the good arm is drawn at the states $u_m$ and $w_m$.}
\label{fig:family}
\end{figure}
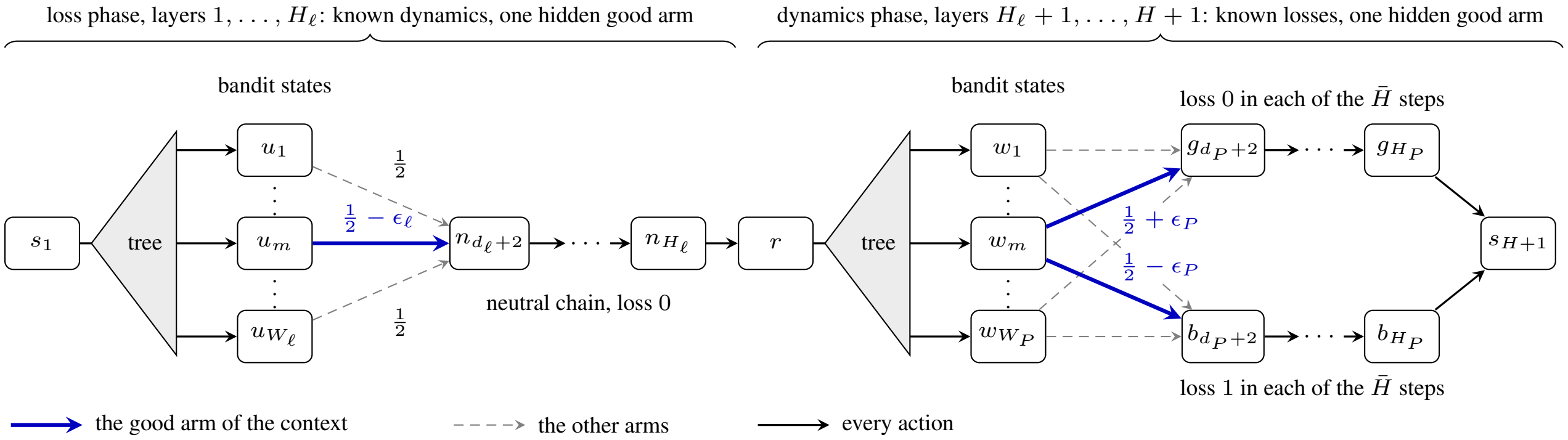

\paragraph{Overview.}
\Cref{fig:family} illustrates the first family.
It lifts the hard instance of \citet{agarwal2012contextual} for contextual bandits to CMDPs, once for the losses and once for the dynamics.
Every instance consists of a loss phase and a dynamics phase, which are played one after the other in each episode.
In each phase the learner walks down a tree with known deterministic transitions and reaches one state of a single layer of \emph{bandit states}, where it plays one action.
A pair of a bandit state and an action is an \emph{arm}.
Each phase is therefore a bandit problem with one pull per episode, and its arms are a constant fraction of the state-action pairs.

In the loss phase the dynamics are known.
All the arms have mean loss $\frac12$, except for one good arm, whose mean loss is smaller by a gap $\epsilon_\ell$.
After the pull, a neutral chain leads to a single state $r$, from which the dynamics phase starts.

In the dynamics phase the losses are known.
Every arm leads to one of two absorbing chains, each with probability $\frac12$: on the first the loss is $0$ in every remaining step, and on the second it is $1$.
One good arm leads to the first chain with a probability that is larger by a gap $\epsilon_P$.
At least $H/4$ steps remain after the pull.
An episode that misses the good arm of the dynamics phase therefore loses at least $\epsilon_PH/4$, while an episode that misses the good arm of the loss phase loses only $\epsilon_\ell$.
This is why the dynamics term is linear in $H$, while the loss term of this family does not depend on $H$.

Two more features complete the construction.
Every trajectory passes through the state $r$, so the choices of the learner in one phase do not affect the other phase, and the regrets of the two phases add up.
As in \citet{agarwal2012contextual}, the good arms change with the context.
The context has two coordinates: the first selects the good arm of the loss phase and the second selects the good arm of the dynamics phase.
Each value of a coordinate therefore defines a separate bandit problem.
The class $\Fcal$ contains one loss function for every assignment of good arms to the values of the first coordinate, and the class $\Pcal$ contains one dynamics for every assignment of good arms to the values of the second coordinate.
The number of values of each coordinate is the largest for which the class has at most $N_\Fcal$ or $N_\Pcal$ members, and this is the source of the factors $\log N_\Fcal$ and $\log N_\Pcal$ of the bound.

The formal definition follows.
It uses two gaps $\epsilon_\ell,\epsilon_P>0$, whose values are set at the end of the construction.

\paragraph{Loss phase.}
The phase occupies the layers $k\in\{1,\ldots,H_\ell\}$. Let $d_\ell=\lceil\log_{\abs{A}}W_\ell\rceil$.
\begin{itemize}
    \item \emph{Tree.} For $k\in\{1,\ldots,d_\ell\}$, layer $k$ contains $\lceil W_\ell/\abs{A}^{d_\ell+1-k}\rceil$ tree nodes, and the single node of layer $1$ is $s_1$. Layer $d_\ell+1$ contains the bandit states $u_m$, $m\in[W_\ell]$. Every action of a tree node leads deterministically to a state of the next layer, and the transitions are chosen so that every state of the next layer is reached. If $d_\ell=0$ then $W_\ell=1$ and $s_1=u_1$.
    \item \emph{Neutral chain.} For $k\in\{d_\ell+2,\ldots,H_\ell\}$ there is a neutral state $n_k$. Every action leads from every bandit state to $n_{d_\ell+2}$, from $n_k$ to $n_{k+1}$ for $k<H_\ell$, and from $n_{H_\ell}$ to the state $r$, which is the only state of layer $H_\ell+1$. If $d_\ell+1=H_\ell$ there are no neutral states, and every action leads from every bandit state to $r$. These transitions are the same in all instances.
    \item \emph{Losses.} The loss is $0$ on tree nodes and on neutral states. Let $\Ical_\ell=[W_\ell]\times A$ be the set of arms of the phase and $J_\ell=\abs{\Ical_\ell}=W_\ell\abs{A}$. The loss of an arm $(m,a)$, that is, of the action $a$ at the state $u_m$, is Bernoulli with mean $\frac12$. In an instance with good arm $y\in\Ical_\ell$, the loss of $y$ has mean $\frac12-\epsilon_\ell$.
\end{itemize}

\paragraph{Dynamics phase.}
We index the layers of this phase by $k=h-H_\ell\in\{1,\ldots,H_P+1\}$. Let $d_P=\lceil\log_{\abs{A}}W_P\rceil$ and $\bar H=H_P-d_P-1$.
\begin{itemize}
    \item \emph{Tree.} As in the loss phase, a tree with root $r$ at layer $1$ leads deterministically to the bandit states $w_m$, $m\in[W_P]$, of layer $d_P+1$. If $d_P=0$ then $r=w_1$.
    \item \emph{Absorbing chains.} For $k\in\{d_P+2,\ldots,H_P\}$ there are two states $g_k,b_k$, with $g_k\to g_{k+1}$ and $b_k\to b_{k+1}$ under every action, and layer $H_P+1$ is the terminal state $s_{H+1}$. Each of the two chains has $\bar H$ states.
    \item \emph{Reference dynamics $P_0$.} Every action leads from every bandit state to $g_{d_P+2}$ or to $b_{d_P+2}$, with probability $\frac12$ each.
    \item \emph{Perturbed dynamics.} Let $\Ical_P=[W_P]\times A$ be the set of arms of the phase and $J_P=\abs{\Ical_P}=W_P\abs{A}$. For $z=(m,a)\in\Ical_P$, $P_z$ equals $P_0$ except that $P_z(g_{d_P+2}\mid w_m,a)=\frac12+\epsilon_P$ and $P_z(b_{d_P+2}\mid w_m,a)=\frac12-\epsilon_P$.
    \item \emph{Losses.} The losses of this phase are deterministic and the same in all instances: $1$ on the states $b_k$, and $0$ on all the other states.
\end{itemize}

\paragraph{Contexts and classes.}
Let $C_\ell=\lfloor\log N_\Fcal/\log J_\ell\rfloor$ and $C_P=\lfloor\log N_\Pcal/\log J_P\rfloor$. The context is $c=(c^\ell,c^P)$, uniform over $[C_\ell]\times[C_P]$. An instance is determined by $y=(y_i)_{i\in[C_\ell]}\in\Ical_\ell^{C_\ell}$ and $z=(z_j)_{j\in[C_P]}\in\Ical_P^{C_P}$: under a context $c=(i,j)$ the good arm of the loss phase is $y_i$ and the dynamics of the second phase are $P_{z_j}$. The class $\Fcal$ contains the mean loss function of every $y$, and $\Pcal=\{P_z:z\in\Ical_P^{C_P}\}$. The gaps are $\epsilon_\ell=\frac18\sqrt{C_{\ell}J_\ell/T}$ and $\epsilon_P=\frac18\sqrt{C_PJ_P/T}$.

\begin{claim}[Sizes of the construction]
\label{clm:sizes}
The following hold.
\begin{enumerate}
    \item[(a)] $d_\ell,d_P\le\lfloor H/8\rfloor$, $d_\ell+1\le H_\ell$ and $\bar H\ge H/4$.
    \item[(b)] $J_\ell,J_P\ge2$, the dynamics phase has at most $2W_P+2H_P$ states, and $\abs{S}\le2(W_\ell+W_P)+2H$.
    \item[(c)] $C_\ell,C_P\ge1$, $\abs{\Fcal}=J_\ell^{C_\ell}\le N_\Fcal$, $\abs{\Pcal}=J_P^{C_P}\le N_\Pcal$, $C_\ell\ge\frac{\log N_\Fcal}{2\log J_\ell}$, and $C_P\ge\frac{\log N_\Pcal}{2\log J_P}$.
    \item[(d)] If $T\ge3\abs{A}\max\{W_\ell\log N_\Fcal,W_P\log N_\Pcal\}$ then $\epsilon_\ell,\epsilon_P\le\frac18$, $T\ge C_\ell$ and $T\ge C_P$.
\end{enumerate}
\end{claim}

\begin{proof}
\emph{Part (a).}
Since $W_\ell,W_P\le\abs{A}^{\lfloor H/8\rfloor}$, both depths are at most $\lfloor H/8\rfloor$.
Since $H_\ell=\lfloor H/2\rfloor\ge4$ and $\lfloor H/8\rfloor\le H_\ell/4$, we get $d_\ell+1\le H_\ell/4+1\le H_\ell$.
Since $H_P\ge H/2$ and $H\ge8$,
\[
    \bar H=H_P-d_P-1\ge\tfrac{1}{2}H-\tfrac{1}{8}H-1\ge\tfrac{1}{4}H.
\]

\emph{Part (b).}
Since $\abs{A}\ge2$, we have $J_\ell=W_\ell\abs{A}\ge2$ and $J_P=W_P\abs{A}\ge2$.
To count the states, consider a tree whose $W$ leaves are at depth $d=\lceil\log_{\abs{A}}W\rceil$.
It has $\lceil W/\abs{A}^{j}\rceil\le1+W/\abs{A}^{j}$ nodes at distance $j$ above the leaves, so it has at most $d+W$ nodes above its leaves, since $\sum_{j\ge1}\abs{A}^{-j}\le1$.
The leaves of the two trees are the bandit states.
The loss phase therefore has at most $d_\ell+W_\ell$ tree nodes, $W_\ell$ bandit states and $H_\ell-d_\ell-1$ neutral states, which is at most $2W_\ell+H_\ell$ states.
The dynamics phase has at most $d_P+W_P$ tree nodes, $W_P$ bandit states, $2\bar H=2(H_P-d_P-1)$ absorbing states and one terminal state, which is at most $2W_P+2H_P$ states.
Summing the two numbers, and using $H_\ell\le H/2$, $2H_P\le H+1$ and $H\ge8$,
\[
    \abs{S}\le2(W_\ell+W_P)+H_\ell+2H_P\le2(W_\ell+W_P)+\tfrac{3}{2}H+1\le2(W_\ell+W_P)+2H.
\]

\emph{Part (c).}
By part (b) and the assumption on $N_\Fcal$, we have $2\le J_\ell\le N_\Fcal$, so $x=\log N_\Fcal/\log J_\ell$ is at least $1$.
Since $C_\ell=\lfloor x\rfloor$, and $x/2\le\lfloor x\rfloor\le x$ for every $x\ge1$,
\[
    C_\ell\ge1,
    \qquad
    C_\ell\ge\frac{\log N_\Fcal}{2\log J_\ell},
    \qquad
    J_\ell^{C_\ell}\le J_\ell^{x}=N_\Fcal.
\]
Different choices of $y\in\Ical_\ell^{C_\ell}$ give different loss functions, so $\abs{\Fcal}=J_\ell^{C_\ell}$.
The same argument with $J_P$, $N_\Pcal$ and $z$ gives the claims on $C_P$ and $\Pcal$.

\emph{Part (d).}
Suppose that $T\ge3\abs{A}\max\{W_\ell\log N_\Fcal,W_P\log N_\Pcal\}$.
Since $J_\ell\ge2$ we have $C_\ell\le\log N_\Fcal/\log2$, so
\[
    C_\ell J_\ell\le\frac{\log N_\Fcal}{\log2}\cdot W_\ell\abs{A}\le\frac{T}{3\log2}\le T,
\]
and in the same way $C_PJ_P\le T$.
Hence $\epsilon_\ell=\frac18\sqrt{C_\ell J_\ell/T}\le\frac18$ and $\epsilon_P=\frac18\sqrt{C_PJ_P/T}\le\frac18$.
Finally $C_\ell\le C_\ell J_\ell\le T$ and $C_P\le C_PJ_P\le T$.
\end{proof}

\subsection{The First Family: Regret Lower Bound}
\label{app:probe}

In this subsection, $T\ge3\abs{A}\max\{W_\ell\log N_\Fcal,W_P\log N_\Pcal\}$ is an integer, so the conclusions of \cref{clm:sizes}(d) hold.
We first show that the regret of an episode is the sum of the regrets of its two phases.

\begin{lemma}[Additivity of the regret]
\label{lem:lb-value}
In the instance $(y,z)$, for every context $c=(i,j)$ and every policy $\pi$,
\[
    V^\pi_c(s_1)-V^{\pist_c}_c(s_1)=\epsilon_\ell\brk{1-q(y_i\mid\pi)}+\epsilon_P\bar H\brk{1-q(z_j\mid\pi)},
\]
where $q(y_i\mid\pi)$ and $q(z_j\mid\pi)$ are the probabilities that a trajectory of $\pi$ plays the arm $y_i$ in the loss phase and the arm $z_j$ in the dynamics phase.
\end{lemma}

\begin{proof}
Every trajectory visits $r$ at layer $H_\ell+1$, so the value of $\pi$ is the sum of its expected losses in the two phases. In the loss phase the only step with a nonzero loss is the pull. Its expected loss is $\frac12$, except that the good arm costs $\frac12-\epsilon_\ell$, so the expected loss of the phase is $\frac12-\epsilon_{\ell}q(y_i\mid\pi)$. In the dynamics phase under $P_0$, the trajectory reaches the chain $b$ with probability $\frac12$ and then suffers a loss of $1$ in each of the $\bar H$ absorbing steps, for an expected loss of $\frac12\bar H$ regardless of the policy. Under $P_{z_j}$ the only change is that the arm $z_j$ reduces the probability of reaching $b$ by $\epsilon_P$, so the expected loss of the phase is $\frac12\bar H-\epsilon_P\bar Hq(z_j\mid\pi)$. The transitions of the two trees are deterministic, so the optimal policy plays both good arms with probability one. Subtracting the two values gives the claim.
\end{proof}

By \cref{lem:lb-value} and \cref{clm:sizes}(a), an episode that misses the good arm of the loss phase pays $\epsilon_\ell$, while an episode that misses the good arm of the dynamics phase pays $\epsilon_P\bar H\ge\epsilon_PH/4$, because a transition affects all the remaining steps of the episode. This is the source of the linear dependence of the dynamics term on $H$.

We split the regret accordingly.
Let $c_t=(c^\ell_t,c^P_t)$ be the context of episode $t$ and let $\pi^t$ be the policy of the learner in this episode.
The loss regret and the dynamics regret are
\[
    R^\ell_T=\sum_{t=1}^{T}\epsilon_\ell\brk{1-q(y_{i}\mid\pi^t_{c_t})},
    \qquad
    R^P_T=\sum_{t=1}^{T}\epsilon_P\bar H\brk{1-q(z_{j}\mid\pi^t_{c_t})},
\]
where in the $t$-th summand $i=c^\ell_t$ and $j=c^P_t$.
By \cref{lem:lb-value}, $R_T=R^\ell_T+R^P_T$.

Each phase is a collection of needle problems, as in the proof of \citet[Theorem 5.1]{agarwal2012contextual}. For each value of $c^\ell$ the learner faces a bandit with the $J_\ell$ arms of the loss phase, and for each value of $c^P$ a bandit with the $J_P$ arms of the dynamics phase. We compare each of them with the problem in which the needle is removed, using the next lemma.

\begin{lemma}[Needle lemma]
\label{lem:needle}
Let $J'\ge2$, $\epsilon\in(0,\frac14]$ and $n\ge0$. Let $\mathbb{Q}_0,\mathbb{Q}_1,\ldots,\mathbb{Q}_{J'}$ be distributions of the same observation sequence, and let $N_1,\ldots,N_{J'}\ge0$ be functions of the observations with $\sum_{j}N_j\le n$. Let $\KL$ denote the Kullback-Leibler divergence. If $\KL(\mathbb{Q}_0\,\|\,\mathbb{Q}_j)\le4\epsilon^2\,\E_{\mathbb{Q}_0}[N_j]$ for all $j\in[J']$, then
\[
    \frac1{J'}\sum_{j=1}^{J'}\E_{\mathbb{Q}_j}[N_j]\le\frac n{J'}+\epsilon n\sqrt{\frac{2n}{J'}}.
\]
\end{lemma}

\begin{proof}
Since $N_j\in[0,n]$, Pinsker's inequality gives $\E_{\mathbb{Q}_j}[N_j]-\E_{\mathbb{Q}_0}[N_j]\le n\,\TV(\mathbb{Q}_0,\mathbb{Q}_j)\le n\sqrt{\frac12\KL(\mathbb{Q}_0\,\|\,\mathbb{Q}_j)}\le\epsilon n\sqrt{2\E_{\mathbb{Q}_0}[N_j]}$. Averaging over $j$ and using Jensen's inequality and $\sum_j\E_{\mathbb{Q}_0}[N_j]\le n$ completes the proof.
\end{proof}

We apply \cref{lem:needle} to pairs of environments that differ only in the distribution of a Bernoulli outcome that is observed when a specific pair is played. For such environments and any learning algorithm, the divergence decomposition \citep[Lemma 15.1]{lattimore2020bandit} gives $\KL(\mathbb{Q}_0\,\|\,\mathbb{Q}_j)=\E_{\mathbb{Q}_0}[N_j]\cdot\KL\brk{\Ber(\frac12)\,\|\,\Ber(\frac12\pm\epsilon)}$, where $N_j$ is the number of times the pair is played, and $\KL\brk{\Ber(\frac12)\,\|\,\Ber(\frac12\pm\epsilon)}=-\frac12\log(1-4\epsilon^2)\le4\epsilon^2$ for $\epsilon\le\frac14$.

Fix a learning algorithm. We draw $y$ and $z$ uniformly at random, independently of everything else, and lower bound the expected regret with respect to this prior; the bound then holds for some instance. The sequence of contexts $\mathbf{c}=(c^\ell_t,c^P_t)_{t\in[T]}$ is i.i.d.\ uniform over $[C_\ell]\times[C_P]$, and its distribution does not depend on $(y,z)$ or on the algorithm. We condition on $\mathbf{c}$, so that the counts $T^\ell_i=\abs{\{t:c^\ell_t=i\}}$ and $T^P_j=\abs{\{t:c^P_t=j\}}$ are fixed. Since $R_T=R^\ell_T+R^P_T$, it suffices to lower bound $\E[R^\ell_T]$ and $\E[R^P_T]$.

\begin{lemma}[The two phases]
\label{lem:lb-phases}
$\E[R^\ell_T]\ge\frac{1}{32}\sqrt{TC_{\ell}J_\ell}$ and $\E[R^P_T]\ge\frac{\bar H}{32}\sqrt{TC_PJ_P}\ge\frac{H}{128}\sqrt{TC_PJ_P}$.
\end{lemma}

\begin{proof}
\emph{The loss phase.}
Fix $i\in[C_\ell]$ and all the coordinates of $(y,z)$ except $y_i$. For $y'\in\Ical_\ell$ let $N_{y'}$ be the number of episodes with $c^\ell_t=i$ in which the learner plays the arm $y'$. Every episode plays exactly one arm of the loss phase, so $\sum_{y'}N_{y'}=T^\ell_i$. Let $\mathbb{Q}_{y'}$ be the distribution of the observations when $y_i=y'$, and $\mathbb{Q}_0$ the distribution when all the arms have mean loss $\frac12$ under the contexts with $c^\ell=i$. These environments differ only in the loss distribution of the arm $y'$ under these contexts, so \cref{lem:needle} applies with $J'=J_\ell$, $\epsilon=\epsilon_\ell$ and $n=T^\ell_i$. Hence the expected number of episodes with $c^\ell_t=i$ in which the learner does not play $y_i$, averaged over $y_i$, is at least $T^\ell_i(1-\frac1{J_\ell})-\epsilon_\ell\sqrt{2/J_\ell}\,(T^\ell_i)^{3/2}$.

We now take the expectation over $\mathbf{c}$. $T^\ell_i$ is binomial with mean $\bar n=T/C_\ell\ge1$, so $\E[(T^\ell_i)^2]\le2\bar n^2$ and, by the Cauchy-Schwarz inequality, $\E[(T^\ell_i)^{3/2}]\le\sqrt{\E[T^\ell_i]\E[(T^\ell_i)^2]}\le\sqrt2\,\bar n^{3/2}$. Each such episode costs $\epsilon_\ell$ by \cref{lem:lb-value}. Summing over $i\in[C_\ell]$,
\[
    \E[R^\ell_T]\ge\epsilon_{\ell}T\brk{1-\frac1{J_\ell}-2\epsilon_\ell\sqrt{\frac{T}{C_{\ell}J_\ell}}}\ge\frac{\epsilon_{\ell}T}{4},
\]
since $J_\ell\ge2$ and $2\epsilon_\ell\sqrt{T/(C_{\ell}J_\ell)}=\frac14$. Substituting $\epsilon_\ell$ gives the first bound.

\emph{The dynamics phase.}
The argument is the same, with $j\in[C_P]$, $z_j$, $\Ical_P$, $J_P$, $\epsilon_P$ and $T^P_j$ in place of $i$, $y_i$, $\Ical_\ell$, $J_\ell$, $\epsilon_\ell$ and $T^\ell_i$. Every episode plays exactly one arm of the dynamics phase. The reference distribution $\mathbb{Q}_0$ is the one in which the dynamics under the contexts with $c^P=j$ are $P_0$, and the environments differ only in the transition distribution of one arm under these contexts. By \cref{lem:lb-value}, every episode with $c^P_t=j$ that does not play $z_j$ costs $\epsilon_P\bar H$, so
\[
    \E[R^P_T]\ge\epsilon_P\bar HT\brk{1-\frac{1}{J_P}-2\epsilon_P\sqrt{\frac{T}{C_PJ_P}}}\ge\frac{\epsilon_P\bar HT}{4}=\frac{\bar H}{32}\sqrt{TC_PJ_P}.
\]
The last bound of the lemma follows from $\bar H\ge H/4$, which is \cref{clm:sizes}(a).
\end{proof}

Since $C_\ell\ge\log N_\Fcal/(2\log J_\ell)$ by \cref{clm:sizes}(c), the loss bound of \cref{lem:lb-phases} is of order $\sqrt{TJ_\ell\log N_\Fcal/\log J_\ell}$. This is the contextual bandit lower bound of \citet[Theorem 5.1]{agarwal2012contextual} with $J_\ell$ arms and a class of size $N_\Fcal$.

\begin{proposition}[First family]
\label{prop:probe}
Let $H\ge8$, $\abs{A}\ge2$, and let $1\le W_\ell,W_P\le\abs{A}^{\lfloor H/8\rfloor}$, $N_\Fcal\ge W_\ell\abs{A}$, $N_\Pcal\ge W_P\abs{A}$ and $T\ge3\abs{A}\max\{W_\ell\log N_\Fcal,W_P\log N_\Pcal\}$ be integers.
The family of \cref{app:lb-construction} has a state space with $\abs{S}\le2(W_\ell+W_P)+2H$ states and classes with $\abs{\Fcal}\le N_\Fcal$ and $\abs{\Pcal}\le N_\Pcal$, and for every learning algorithm it contains an instance on which
\[
    \E[R_T]\ge\frac{H}{182}\sqrt{T\,W_P\abs{A}\frac{\log N_\Pcal}{\log(W_P\abs{A})}}+\frac{1}{46}\sqrt{T\,W_\ell\abs{A}\frac{\log N_\Fcal}{\log(W_\ell\abs{A})}}.
\]
\end{proposition}

\begin{proof}
The claims on the state space and on the classes are in \cref{clm:sizes}, and the classes are realizable for every instance $(y,z)$. By \cref{lem:lb-phases} and \cref{clm:sizes}(c), with $J_\ell=W_\ell\abs{A}$ and $J_P=W_P\abs{A}$,
\[
    \E[R_T]\ge\frac H{128}\sqrt{T\,W_P\abs{A}\,\frac{\log N_\Pcal}{2\log(W_P\abs{A})}}+\frac1{32}\sqrt{T\,W_\ell\abs{A}\,\frac{\log N_\Fcal}{2\log(W_\ell\abs{A})}},
\]
which implies the bound of the proposition since $128\sqrt2<182$ and $32\sqrt2<46$.
\end{proof}

\subsection{The Second Family: A Loss Term That Grows with the Horizon}
\label{app:block}

In this subsection, $1\le M_\ell,W_P\le\abs{A}^{\lfloor H/8\rfloor}$, $N_\Pcal\ge W_P\abs{A}$, $N_\Fcal$ and $T\ge3\abs{A}\max\{HM_\ell\log N_\Fcal,W_P\log N_\Pcal\}$ are integers with $N_\Fcal\ge\sqrt{8TM_\ell}$.
The integer $M_\ell$ is the number of test chains of the loss phase.

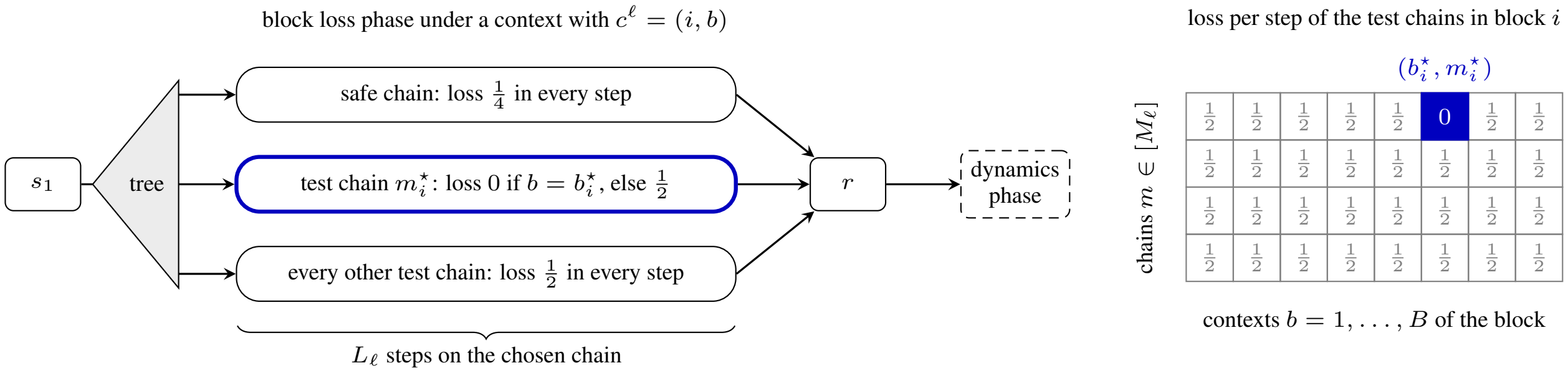
\begin{figure}[!ht]
\centering
\begin{tikzpicture}[x=0.96cm,y=1cm,>=stealth,
    st/.style={draw,rounded corners=2.5pt,inner sep=1.5pt,minimum height=5.6mm,minimum width=8mm,font=\scriptsize,fill=white},
    chain/.style={draw,rounded corners=7pt,inner sep=2pt,minimum height=5.8mm,minimum width=5.3cm,font=\scriptsize,fill=white},
    ann/.style={font=\scriptsize,inner sep=1pt,align=center},
    mv/.style={->,semithick},
    cell/.style={draw=gray,minimum size=5mm,inner sep=0pt,font=\scriptsize,text=gray}]
  \node[st] (s1) at (0,0.9) {$s_1$};
  \draw[fill=gray!15] (0.55,0.9) -- (1.5,2.0) -- (1.5,-0.2) -- cycle;
  \node[ann] at (1.15,0.9) {tree};
  \draw[semithick] (s1) -- (0.55,0.9);
  \node[chain] (c0) at (4.9,1.85) {safe chain: loss $\tfrac14$ in every step};
  \node[chain,draw=blue!75!black,very thick] (c1) at (4.9,0.9) {test chain $m^\star_i$: loss $0$ if $b=b^\star_i$, else $\tfrac12$};
  \node[chain] (c2) at (4.9,-0.05) {every other test chain: loss $\tfrac12$ in every step};
  \node[st] (r) at (8.9,0.9) {$r$};
  \draw[mv] (1.5,1.85) -- (c0);
  \draw[mv] (1.5,0.9) -- (c1);
  \draw[mv] (1.5,-0.05) -- (c2);
  \draw[mv] (c0.east) -- (r);
  \draw[mv] (c1) -- (r);
  \draw[mv] (c2.east) -- (r);
  \node[draw,densely dashed,rounded corners=2.5pt,inner sep=3pt,font=\scriptsize,align=center] (dyn) at (10.75,0.9) {dynamics\\phase};
  \draw[mv] (r) -- (dyn);
  \draw[decorate,decoration={brace,mirror,amplitude=4pt}] (2.15,-0.6) -- (7.65,-0.6) node[ann,midway,below=5pt] {$L_\ell$ steps on the chosen chain};
  \node[ann] at (5.0,2.65) {block loss phase under a context with $c^\ell=(i,b)$};
  \foreach \x in {0,...,7} {
    \foreach \y in {0,...,3} {
      \node[cell] at (12.9+0.52*\x,0.12+0.5*\y) {$\tfrac12$};
    }
  }
  \node[cell,fill=blue!75!black,text=white,draw=blue!75!black] at (12.9+0.52*5,0.12+0.5*3) {$0$};
  \node[ann] at (14.72,2.65) {loss per step of the test chains in block $i$};
  \node[ann] at (14.72,-0.55) {contexts $b=1,\ldots,B$ of the block};
  \node[ann,rotate=90] at (12.2,0.87) {chains $m\in[M_\ell]$};
  \node[ann,blue!75!black] at (12.9+0.52*5,2.12) {$(b^\star_i,m^\star_i)$};
\end{tikzpicture}
\caption{The loss phase of the second family. Left: the phase under a context whose loss coordinate is $(i,b)$, where $i$ is the block of the context and $b$ is its index inside the block. A tree lets the learner choose the safe chain or one of the $M_\ell$ test chains. The chosen chain is followed for $L_\ell$ steps to the state $r$, from which the dynamics phase of \cref{fig:family} starts. Right: the loss per step of the test chain $m$ under the context $(i,b)$, for the $B$ contexts of the block $i$. It is $\frac12$ for all the pairs $(b,m)$ except for one hidden good pair $(b^\star_i,m^\star_i)$, for which it is $0$. Following a test chain reveals only the entry of its pair, and following the safe chain reveals nothing.}
\label{fig:block}
\end{figure}

\paragraph{Overview.}
In the first family a wrong guess in the loss phase costs $\epsilon_\ell$ once per episode, so the loss term of \cref{prop:probe} does not depend on the horizon.
The second family, which we also call the family with the block loss phase, replaces the loss phase by the \emph{block loss phase} of \cref{fig:block}.
In this phase a wrong guess costs a constant in every step.

The dynamics of the block loss phase are known and deterministic, and its losses are deterministic.
Through a tree, the learner commits to one of $M_\ell+1$ chains and follows it until the end of the phase, for $L_\ell\ge H/5$ steps.
The \emph{safe chain} costs $\frac14$ in every step.
A \emph{test chain} costs $\frac12$ in every step, with one exception.
The loss coordinate of the context is a pair $(i,b)$ of a block $i$ and an index $b$ inside the block.
Every block has $B$ contexts and hides one good pair of an index and a test chain, for which the test chain costs $0$ in every step.

The learner faces a dilemma, as in apple tasting \citep{helmbold2000apple}.
Following a test chain reveals whether its pair is the good one, but costs $L_\ell/4$ more than the safe chain when it is not.
Following the safe chain reveals nothing, and costs $L_\ell/4$ more than the good test chain whenever the context of the good pair arrives.
A learner that tests all the $BM_\ell$ pairs of a block pays about $L_\ell BM_\ell/4$ for the tests, and a learner that tests none of them pays $L_\ell/4$ each time the context of the good pair arrives.
The number $B$ of contexts in a block is chosen so that the two costs are of the same order, and then every learner pays of order $L_\ell BM_\ell$ per block (\cref{lem:block-loss}).
Since $L_\ell\ge H/5$, this cost grows linearly with the horizon, and summing it over the blocks gives a loss term that grows with $\sqrt{H}$.
The losses are deterministic, so the difficulty does not come from noise.
It comes from the number of pairs, and this is why the family needs a large loss class: the condition $N_\Fcal\ge\sqrt{8TM_\ell}$ guarantees that there is at least one block.

The formal definition follows.
We keep the dynamics phase of the construction of \cref{app:lb-construction}, with the same $d_P$, $\bar H$, $\Ical_P$, $J_P$, $C_P$, $\epsilon_P$ and class $\Pcal$, and replace the loss phase. In this subsection the symbols $d_\ell$, $L_\ell$, $S_\ell$ and $C_\ell$ refer to the block loss phase.

\paragraph{Block loss phase.}
The phase occupies the layers $k\in\{1,\ldots,H_\ell\}$. Let $d_\ell=\lceil\log_{\abs{A}}(M_\ell+1)\rceil$ and $L_\ell=H_\ell-d_\ell$.
\begin{itemize}
    \item \emph{Tree.} For $k\in\{1,\ldots,d_\ell\}$, layer $k$ contains $\lceil(M_\ell+1)/\abs{A}^{d_\ell+1-k}\rceil$ tree nodes, and the single node of layer $1$ is $s_1$. Every action of a tree node leads deterministically to a state of the next layer, and the transitions are chosen so that every state of the next layer is reached.
    \item \emph{Chains.} For $k\in\{d_\ell+1,\ldots,H_\ell\}$ and $m\in\{0,1,\ldots,M_\ell\}$ there is a state $v_{k,m}$. Every action leads from $v_{k,m}$ to $v_{k+1,m}$ for $k<H_\ell$, and from $v_{H_\ell,m}$ to the state $r$. We call chain $0$ the \emph{safe chain} and the chains $m\in[M_\ell]$ the \emph{test chains}. Every chain has $L_\ell$ states, and $S_\ell=L_\ell M_\ell$ is the number of states of the test chains.
    \item \emph{Contexts.} Let
    \[
        C_\ell=\Big\lfloor\frac{2\log N_\Fcal}{\log(8TM_\ell)}\Big\rfloor,\qquad B=\Big\lfloor\sqrt{\frac{8T}{C_{\ell}M_\ell}}\Big\rfloor.
    \]
    The context is $c=(c^\ell,c^P)$ with $c^\ell=(i,b)$, and it is uniform over $([C_\ell]\times[B])\times[C_P]$. We call $i$ the block of the context.
    \item \emph{Losses.} All the losses of the phase are deterministic. The loss is $0$ on tree nodes and $\frac14$ on every state of the safe chain. An instance is determined by $y=(b^\star_i,m^\star_i)_{i\in[C_\ell]}\in([B]\times[M_\ell])^{C_\ell}$ and $z\in\Ical_P^{C_P}$. Under a context with $c^\ell=(i,b)$, the loss on every state of the test chain $m$ is $0$ if $(b,m)=(b^\star_i,m^\star_i)$, and $\frac12$ otherwise.
\end{itemize}
The transitions of the phase are the same in all instances. The class $\Fcal$ contains the loss function of every $y$, and, as before, the dynamics of the second phase under a context with $c^P=j$ are $P_{z_j}$.

\begin{claim}[Sizes of the block construction]
\label{clm:block-sizes}
Under the assumptions of this subsection, the following hold.
\begin{enumerate}
    \item[(a)] $1\le d_\ell\le\lfloor H/8\rfloor+1$ and $L_\ell\ge H/5$.
    \item[(b)] $M_\ell\le S_\ell$, $S_\ell\ge HM_\ell/5$ and $\abs{S}\le HM_\ell+2W_P+2H$.
    \item[(c)] $1\le C_\ell<\log N_\Fcal$, $C_\ell\ge\frac{\log N_\Fcal}{\log(8TM_\ell)}$ and $\abs{\Fcal}=(BM_\ell)^{C_\ell}\le N_\Fcal$.
    \item[(d)] $B\ge19$ and $\sqrt{7T/(C_{\ell}M_\ell)}\le B\le\sqrt{8T/(C_{\ell}M_\ell)}$.
\end{enumerate}
\end{claim}

\begin{proof}
\emph{Part (a).}
Since $M_\ell+1\ge2$, we have $d_\ell=\lceil\log_{\abs{A}}(M_\ell+1)\rceil\ge1$.
Since $M_\ell\le\abs{A}^{\lfloor H/8\rfloor}$ and $\abs{A}\ge2$, we have $M_\ell+1\le\abs{A}^{\lfloor H/8\rfloor+1}$, so $d_\ell\le\lfloor H/8\rfloor+1$.
Therefore
\[
    L_\ell=H_\ell-d_\ell\ge\lfloor H/2\rfloor-\lfloor H/8\rfloor-1\ge\tfrac{1}{5}H.
\]
For $H=8$ the last inequality reads $2\ge\frac85$.
For $H\ge9$ it holds because $\lfloor H/2\rfloor-\lfloor H/8\rfloor-1\ge\frac{H-1}{2}-\frac H8-1=\frac{3H-12}{8}\ge\frac H5$.

\emph{Part (b).}
By part (a), $L_\ell\ge H/5>1$, so $S_\ell=L_\ell M_\ell$ satisfies $S_\ell\ge M_\ell$ and $S_\ell\ge HM_\ell/5$.

It remains to count the states.
As in the proof of \cref{clm:sizes}(b), the tree of the loss phase has at most $d_\ell+M_\ell+1$ nodes above its $M_\ell+1$ leaves, which are the first states of the chains.
The chains have $L_\ell(M_\ell+1)$ states.
Since $L_\ell=H_\ell-d_\ell$ and $d_\ell\ge1$, the number of states of the loss phase is at most
\[
    d_\ell+(L_\ell+1)(M_\ell+1)=H_\ell(M_\ell+1)+1-(d_\ell-1)M_\ell\le H_\ell(M_\ell+1)+1.
\]
The dynamics phase is that of \cref{app:lb-construction}, and by \cref{clm:sizes}(b) it has at most $2W_P+2H_P$ states.
Using $H_\ell\le H/2$ and $2H_P\le H+1$,
\begin{align*}
    \abs{S} &\le H_\ell(M_\ell+1)+1+2W_P+2H_P
    \\
    &\le \tfrac{1}{2}HM_\ell+2W_P+\tfrac{3}{2}H+2
    \\
    &\le HM_\ell+2W_P+2H,
\end{align*}
where the last step uses $H\ge8$.

\emph{Part (c).}
Let $x=2\log N_\Fcal/\log(8TM_\ell)$, so that $C_\ell=\lfloor x\rfloor$.
The assumption $N_\Fcal\ge\sqrt{8TM_\ell}$ gives $x\ge1$, and therefore
\[
    C_\ell\ge1
    \qquad\text{and}\qquad
    C_\ell\ge\frac x2=\frac{\log N_\Fcal}{\log(8TM_\ell)}.
\]
Moreover $\log(8TM_\ell)\ge\log8>2$, so $C_\ell\le x<\log N_\Fcal$.
For the size of the class, different choices of $y$ give different loss functions, so $\abs{\Fcal}=(BM_\ell)^{C_\ell}$.
By the definition of $B$ and by $C_\ell\ge1$,
\[
    BM_\ell\le\sqrt{\frac{8TM_\ell}{C_\ell}}\le\sqrt{8TM_\ell},
    \qquad\text{hence}\qquad
    \abs{\Fcal}\le(8TM_\ell)^{C_\ell/2}\le(8TM_\ell)^{x/2}=N_\Fcal.
\]

\emph{Part (d).}
Let $\bar B=\sqrt{8T/(C_\ell M_\ell)}$, so that $B=\lfloor\bar B\rfloor\le\bar B$, which is the upper bound on $B$.
By the assumption on $T$, by $H\ge8$ and $\abs{A}\ge2$, and by $C_\ell<\log N_\Fcal$ from part (c),
\[
    T\ge3H\abs{A}M_\ell\log N_\Fcal\ge48M_\ell\log N_\Fcal>48\,C_\ell M_\ell.
\]
Hence $\bar B>\sqrt{384}>19.5$ and $B\ge19$.
Finally, $u-1\ge\sqrt{7/8}\,u$ for every real $u\ge16$, so $B\ge\bar B-1\ge\sqrt{7/8}\,\bar B=\sqrt{7T/(C_\ell M_\ell)}$.
\end{proof}

For a block $i\in[C_\ell]$, $b\in[B]$ and a chain $m\in\{0,1,\ldots,M_\ell\}$ let
\[
    \phi(i,b,m)=
    \begin{cases}
        0 & \text{if }(b,m)=(b^\star_i,m^\star_i),\\
        \frac{L_\ell}{4}\brk{\ind[m\ne0]+\ind[b=b^\star_i]} & \text{otherwise.}
    \end{cases}
\]

\begin{lemma}[Additivity of the regret, block loss phase]
\label{lem:block-value}
In the instance $(y,z)$, for every context $c$ with $c^\ell=(i,b)$ and $c^P=j$, and every policy $\pi$,
\[
    V^\pi_c(s_1)-V^{\pist_c}_c(s_1)=\sum_{m=0}^{M_\ell}\mu_\pi(m)\,\phi(i,b,m)+\epsilon_P\bar H\brk{1-q(z_j\mid\pi)},
\]
where $\mu_\pi(m)$ is the probability that the trajectory of $\pi$ follows the chain $m$ in the loss phase, and $q(z_j\mid\pi)$ is the probability that it plays the arm $z_j$ in the dynamics phase.
\end{lemma}

\begin{proof}
Every trajectory visits $r$ at layer $H_\ell+1$, so the value of $\pi$ is the sum of its expected losses in the two phases, and the dynamics phase contributes as in \cref{lem:lb-value}. In the loss phase, the total loss of a trajectory that follows the safe chain is $L_\ell/4$, and the total loss of a trajectory that follows the test chain $m$ is $0$ if $(b,m)=(b^\star_i,m^\star_i)$ and $L_\ell/2$ otherwise. The transitions of the phase are deterministic, so a policy can follow any chain with probability one. The smallest total loss is therefore $0$ if $b=b^\star_i$ and $L_\ell/4$ otherwise, and $\phi(i,b,m)$ is the difference between the total loss of the chain $m$ and the smallest total loss.
\end{proof}

As in \cref{app:probe}, we split the regret.
Let $c_t$ be the context of episode $t$, with $c^\ell_t=(i_t,b_t)$, and let $\pi^t$ be the policy of the learner in this episode.
The loss regret is
\[
    R^\ell_T=\sum_{t=1}^{T}\sum_{m=0}^{M_\ell}\mu_{\pi^t_{c_t}}(m)\,\phi(i_t,b_t,m),
\]
and the dynamics regret $R^P_T$ is the sum over the episodes of the second term of \cref{lem:block-value}, so that $R_T=R^\ell_T+R^P_T$.

The losses of the loss phase are deterministic, so we analyze it by a coupling argument instead of a divergence bound. We couple the interaction with the interaction on an instance that has no good pair in a given block. Until the good pair is tested for the first time, the learner behaves in the same way on both instances. During this time it pays $L_\ell/4$ for every test, and $L_\ell/4$ whenever the context of the good pair arrives.

\begin{lemma}[Block loss phase]
\label{lem:block-loss}
For every learning algorithm, when $y$ and $z$ are drawn uniformly at random and independently of everything else, $\E[R^\ell_T]\ge\frac{1}{32}C_{\ell}L_\ell BM_\ell$.
\end{lemma}

\begin{proof}
Write $c^\ell_t=(i_t,b_t)$ and let $m_t$ be the chain that the trajectory of episode $t$ follows. Given the history and $c_t$, the chain $m_t$ is distributed according to $\mu_{\pi^t_{c_t}}$, so $\E[R^\ell_T]=\sum_{i\in[C_\ell]}\E[R_i]$ with $R_i=\sum_{t:i_t=i}\phi(i,b_t,m_t)$. Fix a block $i\in[C_\ell]$. We show that $\E[R_i]\ge\frac1{32}L_\ell BM_\ell$.

\emph{Coupling.} We realize the interaction as a deterministic function of independent random elements: the internal randomness of the algorithm, the random variables that are used to draw the actions from the policies and the transitions of the dynamics phase, the instance $(y,z)$, and the contexts. We fix all of them except for the pair $(b^\star_i,m^\star_i)$ and the sequence $\mathbf c^\ell=(c^\ell_t)_{t\in[T]}$, which is i.i.d.\ uniform over $[C_\ell]\times[B]$ and independent of the rest. For $(b,m)\in[B]\times[M_\ell]$ let $\mathbb Q_{b,m}$ be the interaction when $(b^\star_i,m^\star_i)=(b,m)$, and let $\mathbb Q_0$ be the interaction when block $i$ has no good pair, that is, when the loss of every test chain is $\frac12$ under every context of block $i$. Both are functions of $\mathbf c^\ell$. Let $m^0_t$ be the chain of episode $t$ in $\mathbb Q_0$, and let
\[
    \theta(b,m)=\min\brc{t\in[T]:c^\ell_t=(i,b),\ m^0_t=m}
\]
be the first episode in which the pair $(b,m)$ is tested in $\mathbb Q_0$, with $\theta(b,m)=T+1$ if there is no such episode. The only observation that differs between $\mathbb Q_0$ and $\mathbb Q_{b,m}$ is the loss of the test chain $m$ under a context with $c^\ell=(i,b)$. By induction on $t$, the two interactions coincide in all the episodes $t<\theta(b,m)$. In particular, in $\mathbb Q_{b,m}$ we have $m_t=m^0_t$ for every $t<\theta(b,m)$.

\emph{A pointwise bound.} Consider $\mathbb Q_{b,m}$ and an episode $t<\theta(b,m)$ with $i_t=i$. The trajectory follows the chain $m^0_t$, and $(b_t,m^0_t)\ne(b,m)$ by the definition of $\theta$, so $\phi(i,b_t,m^0_t)=\frac{L_\ell}{4}\brk{\ind[m^0_t\ne0]+\ind[b_t=b]}$. Since $\phi\ge0$, in $\mathbb Q_{b,m}$,
\begin{equation}
    R_i\ge\frac{L_\ell}{4}\brk{\Sigma_1(b,m)+\Sigma_2(b,m)},
    \label{eq:block-pointwise}
\end{equation}
where $\Sigma_1(b,m)=\abs{\brc{t<\theta(b,m):i_t=i,\ m^0_t\ne0}}$ and $\Sigma_2(b,m)=\abs{\brc{t<\theta(b,m):c^\ell_t=(i,b)}}$. The right-hand side depends on $\mathbf c^\ell$ only through $\mathbb Q_0$. The pair $(b^\star_i,m^\star_i)$ is uniform over $[B]\times[M_\ell]$ and independent of $\mathbf c^\ell$, so we average \cref{eq:block-pointwise} over the pairs $(b,m)$.

\emph{The first sum.} We say that a pair $(b,m)\in[B]\times[M_\ell]$ is tested by episode $t$ if $\theta(b,m)\le t$. Let $\nu_t$ be the number of pairs that are tested by episode $t$, and $\nu=\nu_T$. An episode tests at most one pair, so the tested pairs can be ordered as $e_1,\ldots,e_\nu$ with $\theta(e_1)<\cdots<\theta(e_\nu)$, and each $\theta(e_u)$ is an episode with $i_t=i$ and $m^0_t\ne0$. Hence $\Sigma_1(e_u)\ge u-1$, and $\Sigma_1(b,m)\ge\nu$ for a pair that is never tested. Since $\nu\le BM_\ell$ and $BM_\ell\ge2$,
\[
    \frac{1}{BM_\ell}\sum_{(b,m)}\Sigma_1(b,m)\ge\frac{1}{BM_\ell}\Big(\sum_{u=1}^{\nu}(u-1)+(BM_\ell-\nu)\nu\Big)=\frac{\nu(2BM_\ell-\nu-1)}{2BM_\ell}\ge\frac{\nu(BM_\ell-1)}{2BM_\ell}\ge\frac\nu4.
\]

\emph{The second sum.} Let $U_{t-1}=\brc{(b,m):\theta(b,m)\ge t}$ be the set of pairs that are not tested by episode $t-1$, so that $\abs{U_{t-1}}=BM_\ell-\nu_{t-1}$. For an episode $t$ and a pair $(b,m)$, we have $t<\theta(b,m)$ and $c^\ell_t=(i,b)$ if and only if $c^\ell_t=(i,b)$, $(b,m)\in U_{t-1}$ and $m\ne m^0_t$. Summing over the pairs,
\[
    \sum_{(b,m)}\ind\brks{t<\theta(b,m),\ c^\ell_t=(i,b)}=\ind[i_t=i]\cdot\abs{\brc{m:(b_t,m)\in U_{t-1}}}-(\nu_t-\nu_{t-1}),
\]
because the pair $(b_t,m^0_t)$ is excluded from the count exactly when episode $t$ tests a new pair. In $\mathbb Q_0$ the first $t-1$ episodes, and therefore $U_{t-1}$, are a function of $c^\ell_1,\ldots,c^\ell_{t-1}$, while $c^\ell_t$ is independent of them and uniform over $[C_\ell]\times[B]$. Hence
\[
    \E\brks{\ind[i_t=i]\cdot\abs{\brc{m:(b_t,m)\in U_{t-1}}}}=\frac{\E\abs{U_{t-1}}}{C_{\ell}B}=\frac{BM_\ell-\E[\nu_{t-1}]}{C_{\ell}B}\ge\frac{BM_\ell-\E[\nu]}{C_{\ell}B},
\]
and summing over $t\in[T]$,
\[
    \E\Big[\frac{1}{BM_\ell}\sum_{(b,m)}\Sigma_2(b,m)\Big]\ge\frac{T\brk{BM_\ell-\E[\nu]}}{C_{\ell}B^2M_\ell}-\frac{\E[\nu]}{BM_\ell}.
\]

\emph{Conclusion.} Taking the expectation of \cref{eq:block-pointwise} over $(b^\star_i,m^\star_i)$ and $\mathbf c^\ell$, and combining the two sums,
\[
    \E[R_i]\ge\frac{L_\ell}{4}\brk{\E[\nu]\Big(\frac14-\frac{1}{BM_\ell}\Big)+\frac{T}{C_{\ell}B^2M_\ell}\brk{BM_\ell-\E[\nu]}}\ge\frac{L_\ell}{4}\brk{\frac{\E[\nu]}{8}+\frac{BM_\ell-\E[\nu]}{8}}=\frac{L_\ell BM_\ell}{32},
\]
where the second inequality uses $BM_\ell\ge19$ and $B^2\le8T/(C_{\ell}M_\ell)$ from \cref{clm:block-sizes}(d), and $\nu\le BM_\ell$. The bound holds for every value of the random elements that we fixed, and the lemma follows by summing over $i\in[C_\ell]$.
\end{proof}

A learner that never follows a test chain has $\E[R_i]=\frac{L_\ell}{4}\cdot\frac{T}{C_{\ell}B}$ exactly, since the context of the good pair arrives with probability $1/(C_{\ell}B)$ in each episode. With $B^2\approx8T/(C_{\ell}M_\ell)$ this equals $\frac{1}{32}L_\ell BM_\ell$ up to the rounding of $B$, so the bound of \cref{lem:block-loss} cannot be improved for this family.

\begin{proposition}[Second family]
\label{prop:block}
Let $H\ge8$, $\abs{A}\ge2$, and let $1\le M_\ell,W_P\le\abs{A}^{\lfloor H/8\rfloor}$, $N_\Pcal\ge W_P\abs{A}$, $N_\Fcal$ and $T\ge3\abs{A}\max\{HM_\ell\log N_\Fcal,W_P\log N_\Pcal\}$ be integers with $N_\Fcal\ge\sqrt{8TM_\ell}$.
The second family has a state space with $\abs{S}\le HM_\ell+2W_P+2H$ states and classes with $\abs{\Fcal}\le N_\Fcal$ and $\abs{\Pcal}\le N_\Pcal$, and for every learning algorithm it contains an instance on which
\[
    \E[R_T]\ge\frac{H}{182}\sqrt{T\,W_P\abs{A}\frac{\log N_\Pcal}{\log(W_P\abs{A})}}+\frac{1}{28}\sqrt{TH\,S_\ell\frac{\log N_\Fcal}{\log(8TS_\ell)}},
\]
where $S_\ell\ge HM_\ell/5$ is the number of states of the test chains.
\end{proposition}

\begin{proof}
The construction satisfies the requirements of the proposition by \cref{clm:block-sizes}, and the classes are realizable for every instance $(y,z)$. Fix a learning algorithm and draw $y$ and $z$ uniformly at random, independently of everything else; the proposition then holds for some instance. Recall that $R_T=R^\ell_T+R^P_T$.

The dynamics phase, the parameters $C_P$, $J_P$ and $\epsilon_P$, and the assumption $T\ge3\abs{A}W_P\log N_\Pcal$ are those of \cref{prop:probe}, and the observations of the loss phase do not depend on $z$. The dynamics part of the proof of \cref{lem:lb-phases} therefore applies verbatim, conditioned on the sequence of contexts and with \cref{lem:block-value} in place of \cref{lem:lb-value}. As in the proof of \cref{prop:probe},
\[
    \E[R^P_T]\ge\frac{H}{128}\sqrt{TC_PJ_P}\ge\frac{H}{182}\sqrt{T\,W_P\abs{A}\frac{\log N_\Pcal}{\log(W_P\abs{A})}}.
\]
For the loss part, by \cref{lem:block-loss},
\[
    \E[R^\ell_T]\ge\frac{C_{\ell}L_\ell BM_\ell}{32}\ge\frac{L_\ell}{32}\sqrt{7TC_{\ell}M_\ell}=\frac{\sqrt7}{32}\sqrt{T\,L_\ell S_\ell\,C_\ell}\ge\frac{\sqrt7}{32\sqrt5}\sqrt{TH\,S_\ell\frac{\log N_\Fcal}{\log(8TM_\ell)}}\ge\frac1{28}\sqrt{TH\,S_\ell\frac{\log N_\Fcal}{\log(8TS_\ell)}},
\]
where we used $B\ge\sqrt{7T/(C_{\ell}M_\ell)}$, $L_\ell\ge H/5$, $C_\ell\ge\log N_\Fcal/\log(8TM_\ell)$ and $M_\ell\le S_\ell$ from \cref{clm:block-sizes}. This is the bound of the proposition.
\end{proof}

The loss term of \cref{prop:block} has the factor $\sqrt{H}$ that the loss term of \cref{prop:probe} lacks, and lacks its factor $\sqrt{\abs{A}}$.

\subsection{The Lower Bound}
\label{app:lb-proof}

We now combine the two families. The proof uses the second family when $N_\Fcal\ge\sqrt{8TW/H}$ and $H>\abs{A}$, and the first family otherwise. For $N_\Fcal\ge\sqrt{8TW/H}$, the loss term of the chosen family has a factor of $\sqrt{\max\{\abs{A},H\}}\ge\sqrt{(\abs{A}+H)/2}$, which gives $\kappa=\abs{A}+H$. For smaller loss classes only the first family is available, and $\kappa=\abs{A}$.

\begin{theorem}[Restatement of \cref{thm:lb}]
\label{thm:lb-re}
Let $H\ge8$ and $\abs{A}\ge2$, and let $W$, $N_\Fcal$, $N_\Pcal$ and $T$ be integers with $H\le W\le\abs{A}^{\lfloor H/8\rfloor}$, $N_\Fcal,N_\Pcal\ge W\abs{A}$ and $T\ge3W\abs{A}\max\{\log N_\Fcal,\log N_\Pcal\}$.
There exist a layered loop-free state space with $W\le\abs{S}\le6W$ states, a context space with the uniform distribution, a loss class $\Fcal$ with $\abs{\Fcal}\le N_\Fcal$, and a dynamics class $\Pcal$ with $\abs{\Pcal}\le N_\Pcal$, such that for every learning algorithm there is a CMDP with $\fst\in\Fcal$ and $\Pst\in\Pcal$ on which
\[
    \E[R_T] \ge \frac{1}{450}\Big(H\sqrt{T\abs{S}\abs{A}\frac{\log N_\Pcal}{\log(\abs{S}\abs{A})}} + \sqrt{T\abs{S}\,\kappa\,\frac{\log N_\Fcal}{\log(8T\abs{S}\abs{A})}}\Big),
\]
where $\kappa=\abs{A}+H$ if $N_\Fcal\ge\sqrt{8TW/H}$, and $\kappa=\abs{A}$ otherwise.
In the second case, $\log(8T\abs{S}\abs{A})$ can be replaced by $\log(\abs{S}\abs{A})$.
\end{theorem}

\begin{proof}
The dynamics phase is the same in both families, and we take $W_P=W$. For the loss phase we use the first family with $W_\ell=W$, or the second family with $M_\ell=\lfloor W/H\rfloor$ test chains. Since $W\ge H$, we have $M_\ell\ge1$ and $HM_\ell\le W$, and $N_\Fcal\ge\sqrt{8TW/H}$ implies $N_\Fcal\ge\sqrt{8TM_\ell}$. The assumptions of the theorem therefore imply those of \cref{prop:probe}, and those of \cref{prop:block} when $N_\Fcal\ge\sqrt{8TW/H}$. By the two propositions and $W\ge H$, both families have at most $4W+2H\le6W$ states. Moreover $\abs{S}\ge W$, since the dynamics phase has $W$ bandit states. Hence $\frac16\abs{S}\le W\le\abs{S}$, and the dynamics term of both propositions is at least
\[
    \frac{H}{182}\sqrt{T\,\frac{\abs{S}}{6}\abs{A}\frac{\log N_\Pcal}{\log(\abs{S}\abs{A})}}\ge\frac{H}{450}\sqrt{T\abs{S}\abs{A}\frac{\log N_\Pcal}{\log(\abs{S}\abs{A})}},
\]
because $182\sqrt6<450$. For the loss term we distinguish three cases.

\emph{Case 1: $N_\Fcal<\sqrt{8TW/H}$.} Then $\kappa=\abs{A}$, and we use the first family. Its loss term is at least
\begin{equation}
    \frac{1}{46}\sqrt{T\,\frac{\abs{S}}{6}\abs{A}\frac{\log N_\Fcal}{\log(\abs{S}\abs{A})}}=\frac{1}{46\sqrt{6}}\sqrt{T\abs{S}\abs{A}\frac{\log N_\Fcal}{\log(\abs{S}\abs{A})}}.
    \label{eq:probe-term}
\end{equation}
Since $46\sqrt{6}<450$, this is the loss term of the theorem with $\log(\abs{S}\abs{A})$ in place of $\log(8T\abs{S}\abs{A})$.

\emph{Case 2: $N_\Fcal\ge\sqrt{8TW/H}$ and $\abs{A}\ge H$.} We use the first family again. Now $\kappa=\abs{A}+H\le2\abs{A}$, so the right-hand side of \cref{eq:probe-term} is at least $\frac{1}{46\sqrt{12}}\sqrt{T\abs{S}\,\kappa\log N_\Fcal/\log(\abs{S}\abs{A})}$, and $46\sqrt{12}<450$.

\emph{Case 3: $N_\Fcal\ge\sqrt{8TW/H}$ and $\abs{A}<H$.} We use the second family. Since $W/H\ge1$ we have $M_\ell\ge W/(2H)$, so the number of states of its test chains satisfies $S_\ell\ge HM_\ell/5\ge W/10\ge\abs{S}/60$, and $S_\ell\le\abs{S}$. Since $\kappa=\abs{A}+H<2H$, its loss term is at least
\[
    \frac{1}{28}\sqrt{TH\,\frac{\abs{S}}{60}\frac{\log N_\Fcal}{\log(8T\abs{S})}}\ge\frac{1}{28\sqrt{120}}\sqrt{T\abs{S}\,\kappa\frac{\log N_\Fcal}{\log(8T\abs{S})}},
\]
and $28\sqrt{120}<450$.

In all three cases the logarithm in the denominator is at most $\log(8T\abs{S}\abs{A})$. Adding the dynamics term gives the theorem.
\end{proof}

The next corollary combines \cref{thm:lb-re} with the upper bound of \cref{thm:ovi}.

\begin{corollary}[Restatement of \cref{cor:tight}]
\label{cor:tight-re}
Let $H$, $\abs{A}$, $W$, $N_\Fcal$, $N_\Pcal$ and $T$ be as in \cref{thm:lb}, and suppose that $N_\Fcal\le N_\Pcal^{H}$.
Let $\mathfrak{M}$ be the set of all problems that consist of a CMDP with horizon $H$, $\abs{A}$ actions and at most $6W$ states, a distribution over its contexts, and realizable classes with $\abs{\Fcal}\le N_\Fcal$ and $\abs{\Pcal}\le N_\Pcal$.
Every learning algorithm has
\[
    \E[R_T]\ge\frac{H}{450}\sqrt{TW\abs{A}\frac{\log N_\Pcal}{\log(W\abs{A})}}
\]
on some member of $\mathfrak{M}$, and OVI-CMDP with $\delta=1/T$ has
\[
    \E[R_T]\le O\Big(H\sqrt{TW\abs{A}\log(T+1)\log(TN_\Pcal)}\Big)
\]
on every member of $\mathfrak{M}$.
The two bounds differ by a factor of $O\ibrk{\log^{3/2}(T+1)}$.
\end{corollary}

\begin{proof}
\emph{The lower bound.}
By \cref{thm:lb-re} there is a problem with $W\le\abs{S}\le6W$ states, $\abs{\Fcal}\le N_\Fcal$ and $\abs{\Pcal}\le N_\Pcal$, which is therefore a member of $\mathfrak{M}$, such that every learning algorithm has
\[
    \E[R_T]\ge\frac{H}{450}\sqrt{T\abs{S}\abs{A}\frac{\log N_\Pcal}{\log(\abs{S}\abs{A})}}
\]
on one of its instances.
The function $u\mapsto u/\log(u\abs{A})$ is nondecreasing for $u\abs{A}\ge e$, and $W\abs{A}\ge16$, so $\abs{S}/\log(\abs{S}\abs{A})\ge W/\log(W\abs{A})$.

\emph{The upper bound.}
Fix a member of $\mathfrak{M}$ and run OVI-CMDP with $\delta=1/T$.
Since $\abs{\Pcal}\le N_\Pcal$ and $\abs{\Fcal}\le N_\Fcal\le N_\Pcal^{H}$,
\[
    \log(T\abs{\Pcal}/\delta)\le2\log(TN_\Pcal)
    \qquad\text{and}\qquad
    \log(T\abs{\Fcal}\abs{\Pcal}/\delta)\le2\log T+(H+1)\log N_\Pcal\le4H\log(TN_\Pcal).
\]
Since also $\abs{S}\le6W$, \cref{thm:ovi} gives, with probability at least $1-1/T$,
\[
    R_T\le O\Big(H\sqrt{TW\abs{A}\log(T+1)\log(TN_\Pcal)}\Big).
\]
The regret of every episode lies in $[0,H]$, so $R_T\le TH$ always, and the complementary event adds at most $TH\cdot\frac1T=H$ to the expectation.

\emph{The ratio.}
The ratio between the two bounds is of order $\sqrt{\log(T+1)\log(TN_\Pcal)\log(W\abs{A})/\log N_\Pcal}$.
The assumptions of \cref{thm:lb} give $N_\Pcal\ge W\abs{A}\ge16$ and $T\ge3W\abs{A}\log N_\Pcal>W\abs{A}$.
Hence $\log N_\Pcal>1$, so $\log(TN_\Pcal)/\log N_\Pcal\le1+\log T\le2\log(T+1)$, and $\log(W\abs{A})\le\log(T+1)$.
The ratio is therefore $O\ibrk{\log^{3/2}(T+1)}$.
\end{proof}

\subsection{Product Classes}
\label{app:product}

The bound of \citet{levy2023optimism} holds on the family of \cref{app:lb-construction} when its loss phase is replaced by their construction: chains of states, one of which is drawn uniformly at random in each episode, with an independent contextual bandit in every state. Their proof applies the contextual bandit lower bound of \citet{agarwal2012contextual} to every state. To add the dynamics term on the same instance we need the bound with respect to a fixed prior over the loss functions, so we prove the loss part with \cref{lem:needle}. In the \emph{product loss phase}, layer $1$ is $\{s_1\}$ with loss $0$, and layer $h\in\{2,\ldots,H_\ell\}$ consists of the bandit states $u_{h,m}$, $m\in[M_\ell]$, for an arbitrary integer $M_\ell\ge1$. For every action $a$: $P(u_{2,m}\mid s_1,a)=1/M_\ell$; $P(u_{h+1,m}\mid u_{h,m},a)=1$ for $h<H_\ell$; and $P(r\mid u_{H_\ell,m},a)=1$. Let $S_\ell=(H_\ell-1)M_\ell\ge HM_\ell/4$ and $C_\ell=\lfloor\log N_\Gcal/\log \abs{A}\rfloor$ for an integer $N_\Gcal\ge \abs{A}$. Under a context with $c^\ell=i$, the loss of $a$ at a bandit state $u$ is Bernoulli with mean $\frac12-\epsilon_\ell\ind[a=y_i(u)]$, with $y_i(u)\in A$ and $\epsilon_\ell=\frac18\sqrt{C_{\ell}M_\ell \abs{A}/T}$. The base class is $\Gcal=\{(c,a)\mapsto\frac12-\epsilon_\ell\ind[a=y(c^\ell)]:y\in A^{C_\ell}\}$, so $\abs{\Gcal}=\abs{A}^{C_\ell}\le N_\Gcal$, and $\Fcal$ assigns an element of $\Gcal$ to every bandit state.

\begin{proposition}[Product classes]
\label{prop:product}
Let $W_P$ and $N_\Pcal$ be as in \cref{app:lb-construction}, and consider the family of \cref{app:lb-construction} with the product loss phase. If $T\ge\max\{6M_\ell \abs{A}\log N_\Gcal,3W_P\abs{A}\log N_\Pcal\}$, then for every learning algorithm there is an instance on which
\[
    \E[R_T]\ge\frac{H}{182}\sqrt{T\,W_P\abs{A}\frac{\log N_\Pcal}{\log(W_P\abs{A})}}+\frac{1}{64\sqrt2}\sqrt{TH\,S_\ell\abs{A}\frac{\log N_\Gcal}{\log\abs{A}}}.
\]
\end{proposition}

\begin{proof}
Every trajectory still visits $r$ at layer $H_\ell+1$, and the state distribution of the loss phase does not depend on the policy, so the regret of a policy $\pi$ under a context $c=(i,j)$ is $\epsilon_\ell\sum_{h=2}^{H_\ell}\traj{\pi}{\Pst_c}\brks{a_h\ne y_i(s_h)}$ plus the dynamics part of \cref{lem:lb-value}. The dynamics part is bounded as in \cref{lem:lb-phases}, whose proof is unchanged. For the loss part we condition also on the chains $m_t\in[M_\ell]$ that are drawn in each episode, which are i.i.d.\ uniform and independent of the instance and of the algorithm. Fix $i\in[C_\ell]$ and a bandit state $u=u_{h,m}$. The learner plays exactly one action at $u$ in each of the $T_{i,m}=\abs{\{t:c^\ell_t=i,m_t=m\}}$ episodes that visit it under $c^\ell=i$, so \cref{lem:needle} applies with $J'=\abs{A}$, $\epsilon=\epsilon_\ell$ and $n=T_{i,m}$, where $\mathbb{Q}_0$ is the environment in which all actions at $u$ have mean loss $\frac12$ under these contexts. $T_{i,m}$ is binomial with mean $T/(C_{\ell}M_\ell)\ge1$, and as in the proof of \cref{lem:lb-phases}, summing over the $C_\ell(H_\ell-1)M_\ell$ pairs $(i,u)$ gives
\[
    \E[R^\ell_T]\ge\epsilon_\ell(H_\ell-1)T\brk{1-\frac{1}{\abs{A}}-2\epsilon_\ell\sqrt{\frac{T}{C_{\ell}M_\ell \abs{A}}}}\ge\frac{\epsilon_\ell(H_\ell-1)T}{4}=\frac{H_\ell-1}{32}\sqrt{TC_{\ell}M_\ell \abs{A}}.
\]
The proposition follows from $H_\ell-1\ge H/4$, $S_\ell=(H_\ell-1)M_\ell$ and $C_\ell\ge\frac{\log N_\Gcal}{2\log \abs{A}}$.
\end{proof}

For the product class $\Fcal=\Gcal^{S_\ell}$ we have $\log\abs{\Fcal}=S_\ell\log\abs{\Gcal}$. As a function of the cardinality of the class, the loss term of \cref{prop:product} is therefore of order $\sqrt{TH\abs{A}\log\abs{\Fcal}/\log\abs{A}}$, which is of smaller order than the loss term of \cref{thm:lb} since $H\le\abs{S}$.

\section{Auxiliary Lemmas}
\label{app:aux}

\begin{lemma}[Lemma C.1 in \citealp{levy2024eluder}]
\label{lem:logsum}
Let $u_1,\ldots,u_T\in[0,1]$ and $n_t=1+\sum_{i=1}^{t-1}u_i$. Then $\sum_{t=1}^{T}u_t/n_t\le2\log(T+1)$.
\end{lemma}

\begin{lemma}[High-probability regret, Corollary B.7 in \citealp{levy2026near}]
\label{lem:azuma}
Suppose that for every $t$ the policy $\pi^t$ is determined by the history before episode $t$. Then for any $\delta\in(0,1)$, with probability at least $1-\delta/4$,
\[
    R_T\le\Rbar_T+2H\sqrt{2T\log(8/\delta)}.
\]
\end{lemma}

The proof of \cref{lem:azuma} in \citet{levy2026near} applies Azuma's inequality to the martingale differences $V^{\pi^t_{c_t}}_{c_t}(s_1)-V^{\pist_{c_t}}_{c_t}(s_1)-\E_c\brks{V^{\pi^t_c}_c(s_1)-V^{\pist_c}_c(s_1)}$, which are at most $H$ in absolute value; their proof uses the weaker bound $2H$. It uses only that the contexts are i.i.d.\ and that the policies are determined by the history, so it holds for OVI-CMDP as well.

\end{document}